%% file: arxiv.tex
\pdfoutput=1
\documentclass[]{fairmeta}

\usepackage{amsmath}
\usepackage{amssymb}
\usepackage{tabularx}
\usepackage{wrapfig}
\usepackage{colortbl}
\usepackage{algorithm}
\usepackage{algpseudocode}
\newcommand{\mwprose}{\setlength{\parfillskip}{0pt plus .60\linewidth}}
\DeclareCaptionJustification{mwcaption}{\setlength{\parfillskip}{0pt plus .38\linewidth}\setlength{\rightskip}{0pt plus 3.5em}\finalhyphendemerits=100000\relax}
\usepackage{fontawesome5}
\begingroup\catcode`\#=12
\xdef\mwprojecturl{https://masbench-project.netlify.app/#paper}
\endgroup
\usepackage{eso-pic}
\usepackage{soul}\sodef\mwso{}{0.2em}{0.7em}{0em}
\definecolor{mwaccent}{HTML}{2058B0}\definecolor{mwgreen}{HTML}{4E8A12}
\definecolor{mwcard}{HTML}{EFF3F9}
\newcommand{\mwsubtitle}{Benchmarking Long-Horizon Multi-Agent Systems in a Shared Game World}
\newcommand{\mwkeywords}{multi-agent systems, long-horizon evaluation, Minecraft, collaborative construction, trace attribution}
\newcommand{\mwtagline}{A shared Minecraft world for evaluating how multi-agent systems plan, build, and recover over long horizons.}
\hypersetup{pdftitle={MAS-World: Benchmarking Long-Horizon Multi-Agent Systems in a Shared Game World}, pdfauthor={Shengtian Yang, Yaxuan Wang, Zichun Wu, Chenghao Li, Kaibing Yang, Bingli Wang, Jianan Chen, Yi Chen, Yu Li, Yewen Li, Xi Xia, Zhiyuan Wu, Dong Wang, Lei Feng}, pdfkeywords={\mwkeywords}, pdflang={en-US}, pdfdisplaydoctitle=true}
\renewcommand\author[2][]{\addtolist[#1]{#2}{\authorlist}{\authorformat}{\hskip 1.1em plus 0.5em minus 0.3em}}
\renewcommand\affiliation[2][]{\addtolist[#1]{#2}{\affiliationlist}{\affiliationformat}{\hskip 1.6em plus 0.5em}}
\renewcommand\authorformat[2][]{\mbox{\sffamily\bfseries #2\textsuperscript{#1}}}
\renewcommand\affiliationformat[2][]{\mbox{$^{#1}$\,#2}}
\renewcommand\contributionformat[2][]{\mbox{$#1$\,#2}}
\newsavebox{\mwbox}
\newcommand{\mwavatar}{\begin{tikzpicture}[baseline=-6pt]
  \begin{scope}\clip (0,0) circle (12pt);
  \node[inner sep=0pt] at (0,0) {\includegraphics[width=24pt]{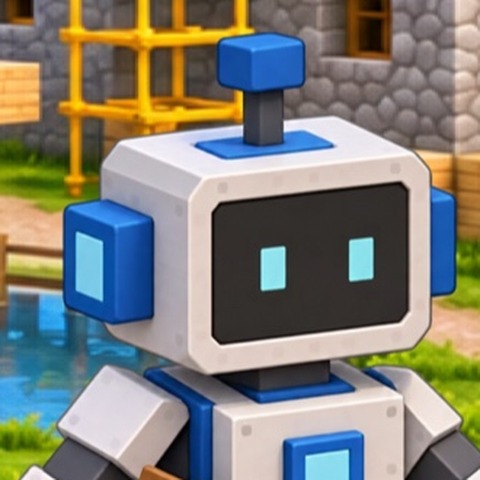}};\end{scope}
  \draw[white, line width=1.3pt] (0,0) circle (12pt);
  \end{tikzpicture}}
\newlength{\mwroom}
\newcommand{\mwroundimage}[2]{\setlength{\mwroom}{\dimexpr\pagegoal-\pagetotal-\pagedepth-28pt\relax}\ifdim\mwroom<150pt\setlength{\mwroom}{150pt}\fi
  \sbox{\mwbox}{\includegraphics[width=#1,height=\mwroom,keepaspectratio]{#2}}\begin{tikzpicture}\clip[rounded corners=9pt] (0,0) rectangle (\wd\mwbox,\ht\mwbox);
  \node[anchor=south west, inner sep=0pt] at (0,0) {\usebox{\mwbox}};\end{tikzpicture}}
\newcommand{\mwlogo}[3]{$\vcenter{\hbox{\includegraphics[height=#1]{#2}}}$\hspace{4pt}{\sffamily\bfseries #3}}
\newcommand{\mwcardpage}{\AddToShipoutPictureBG*{\AtPageLowerLeft{\begin{tikzpicture}[x=1pt,y=1pt]
  \useasboundingbox (0,0) rectangle (\paperwidth,\paperheight);
  \fill[mwcard, rounded corners=16pt] (0.9in,0.40in) rectangle ({\paperwidth-0.9in},{\paperheight-0.42in});
  \end{tikzpicture}}}}
\newcommand{\mwmaketitle}{\newgeometry{top=2.25cm,bottom=2.5cm,left=3cm,right=3cm,columnsep=0.65cm}\mwcardpage\thispagestyle{empty}\enlargethispage{24pt}\vspace*{-0.67cm}{\setlength{\parskip}{0pt}\noindent{\sffamily\mwavatar\hspace{7pt}{\fontsize{20}{20}\selectfont\bfseries{\color{mwaccent}MAS}{\color{mwgreen}-World}}}\par
  \vspace{7pt}{\centering
    {\sffamily\bfseries\fontsize{32}{36}\selectfont\color{metafg}MAS-World\par}
    \vspace{3pt}
    {\sffamily\bfseries\fontsize{13.5}{17}\selectfont\color{mwaccent}\mwsubtitle\par}
    \vspace{9pt}
    {\fontsize{10.95}{14}\selectfont\color{metafg}\authorlist\par}
    \vspace{3pt}
    {\small\sffamily\bfseries\color{mwaccent}\contributionlist\par}
    \vspace{3pt}
    {\small\color{metafg}\affiliationlist\par}
  \par}
  \vspace{5pt}\nointerlineskip\noindent{\color{mwaccent!30}\rule{\linewidth}{0.6pt}}\par\vspace{6pt}
  {\centering\sffamily\bfseries\small\color{mwaccent}\mwso{ABSTRACT}\par}
  \vspace{4pt}
  {\small\abstractlist\par}
  \vspace{8pt}
  \noindent\begin{minipage}[c]{0.56\linewidth}\small\let\texttt\textrm\hypersetup{urlcolor=mwaccent}
    \begin{tabular}{@{}l@{\hspace{1.1em}}l@{}}
      {\sffamily\bfseries\color{mwaccent}\makebox[1.65em][l]{\faEnvelope[regular]}\color{metafg}Email} & \mwemail\\[2pt]
      {\sffamily\bfseries\color{mwaccent}\makebox[1.65em][l]{\faGlobe}\color{metafg}Project Page} & \href{\mwprojecturl}{\texttt{masbench-project.netlify.app}}
    \end{tabular}
  \end{minipage}\hfill
  \begin{minipage}[c]{0.43\linewidth}\raggedleft\small\color{metafg}
    \mwlogo{20pt}{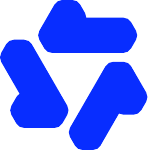}{Qwen}\hspace{14pt}\mwlogo{23pt}{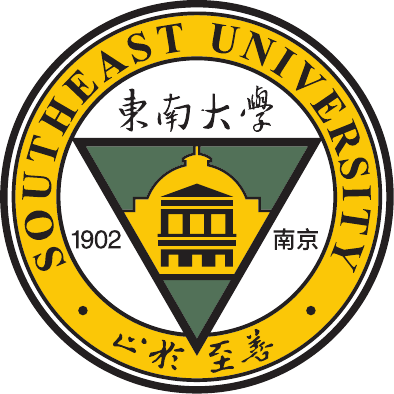}{Southeast University}
  \end{minipage}\par
  \vspace{9pt}
  {\centering\mwroundimage{\linewidth}{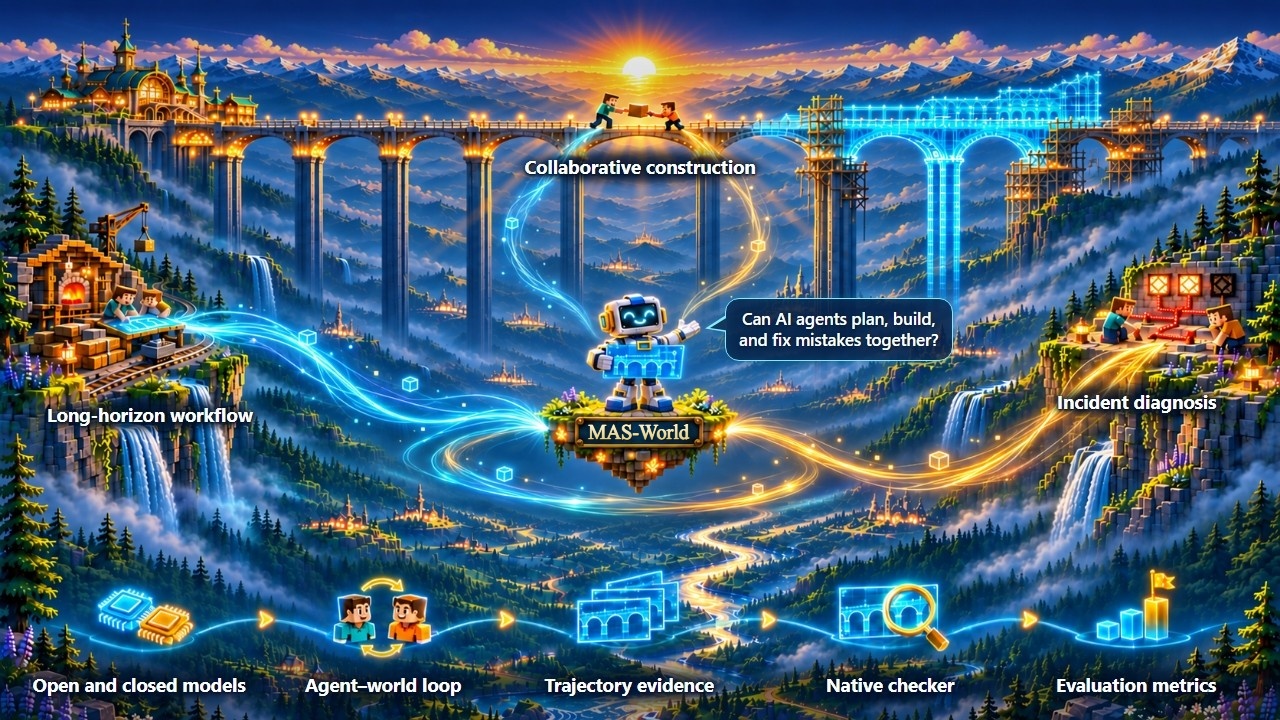}\par}
  \vspace{5pt}
  {\centering\small\itshape\color{metafg}\mwtagline\par}}
  \restoregeometry}

\usepackage{pgfplots}
\pgfplotsset{compat=1.18}
\definecolor{alicecol}{HTML}{2F6BD8}
\definecolor{bobcol}{HTML}{D4572A}
\definecolor{envcol}{HTML}{5F6B7A}
\definecolor{taskcol}{HTML}{6A4C9C}
\definecolor{trajheadcol}{HTML}{3A3F4B}
\definecolor{size2}{HTML}{257DE0}
\definecolor{size4}{HTML}{F47230}
\definecolor{size8}{HTML}{00B894}
\newcolumntype{Y}{>{\centering\arraybackslash}X}
\newtcolorbox{trajbox}[2]{breakable,colback=#1!3!white,colframe=#1!55!white,boxrule=0.5pt,arc=2pt,left=5pt,right=5pt,top=2.35pt,bottom=2.35pt,toptitle=1.2pt,bottomtitle=1.2pt,colbacktitle=#1!15!white,coltitle=#1!80!black,fonttitle=\sffamily\bfseries\footnotesize,title={#2},before skip=3pt plus 2pt,after skip=3pt plus 2pt,fontupper=\ttfamily\scriptsize}
\newcommand{\trajline}[2]{\par\raggedright\leftskip=#1\dimexpr1.2em\relax\hangindent=1.2em\hangafter=1\hyphenchar\font=-1\relax\noindent #2\par}

\author[1,2]{Shengtian Yang}
\author[1]{Yaxuan Wang}
\author[1]{Zichun Wu}
\author[1]{Chenghao Li}
\author[1]{Kaibing Yang}
\author[1]{Bingli Wang}
\author[1]{Jianan Chen}
\author[3]{Yi Chen}
\author[1]{Yu Li}
\author[4]{Yewen Li}
\author[2]{Xi Xia}
\author[2]{Zhiyuan Wu}
\author[2]{Dong Wang}
\author[1,$\dagger$]{Lei Feng}
\affiliation[1]{Southeast University, Nanjing, China}
\affiliation[2]{Qwen Business Unit of Alibaba}
\affiliation[3]{Sun Yat-sen University, Guangzhou, China}
\affiliation[4]{Nanyang Technological University, Singapore}
\contribution[\dagger]{Corresponding author}

\abstract{Multi-agent systems (MAS) let agents work in parallel, yet many benchmarks make it hard to measure how much teams gain by dividing the work. Short tasks can end before early mistakes matter, fixed procedures leave little room for planning, and a single agent can already earn full credit on simple tasks. We therefore introduce MAS-World, a long-horizon benchmark in which teams recreate 71 structures from Minecraft's own blueprints. Each blueprint specifies what to build, but agents must divide the work and adapt their plans as teammates change the site. We measure progress by comparing each build with its target, block by block and from five viewpoints. In two hours, GPT-6.2 Sol leads the two-agent teams but matches only 10.78\% of target blocks on average. To test whether larger teams make more progress, we compare teams of four and eight on all 71 blueprints for each of three models. Each agent can act once per round, but the team must wait for the slowest response before the next round begins. Larger teams can thus take more actions per round, but they complete fewer rounds on average and have fewer chances to act on feedback. In two hours, teams of eight outperform teams of four on both measures in 59 of 213 comparisons. Giving both teams the same number of rounds raises that count to 126, but also gives eight agents twice as many chances to act. With the same number of actions, teams of four attempt to place the correct material at more distinct target positions. To isolate the benefits of coordination, future studies should give teams equal budgets for actions and computation.}
\newcommand{\mwemail}{\email{yangshengtian58@gmail.com}}

\begin{document}
\mwmaketitle
\makeatletter\def\@textbottom{\vskip\z@ plus 18pt}\makeatother
\clubpenalty=10000\widowpenalty=10000\displaywidowpenalty=10000

\begin{figure*}[!t]
\centering
\includegraphics[width=\textwidth]{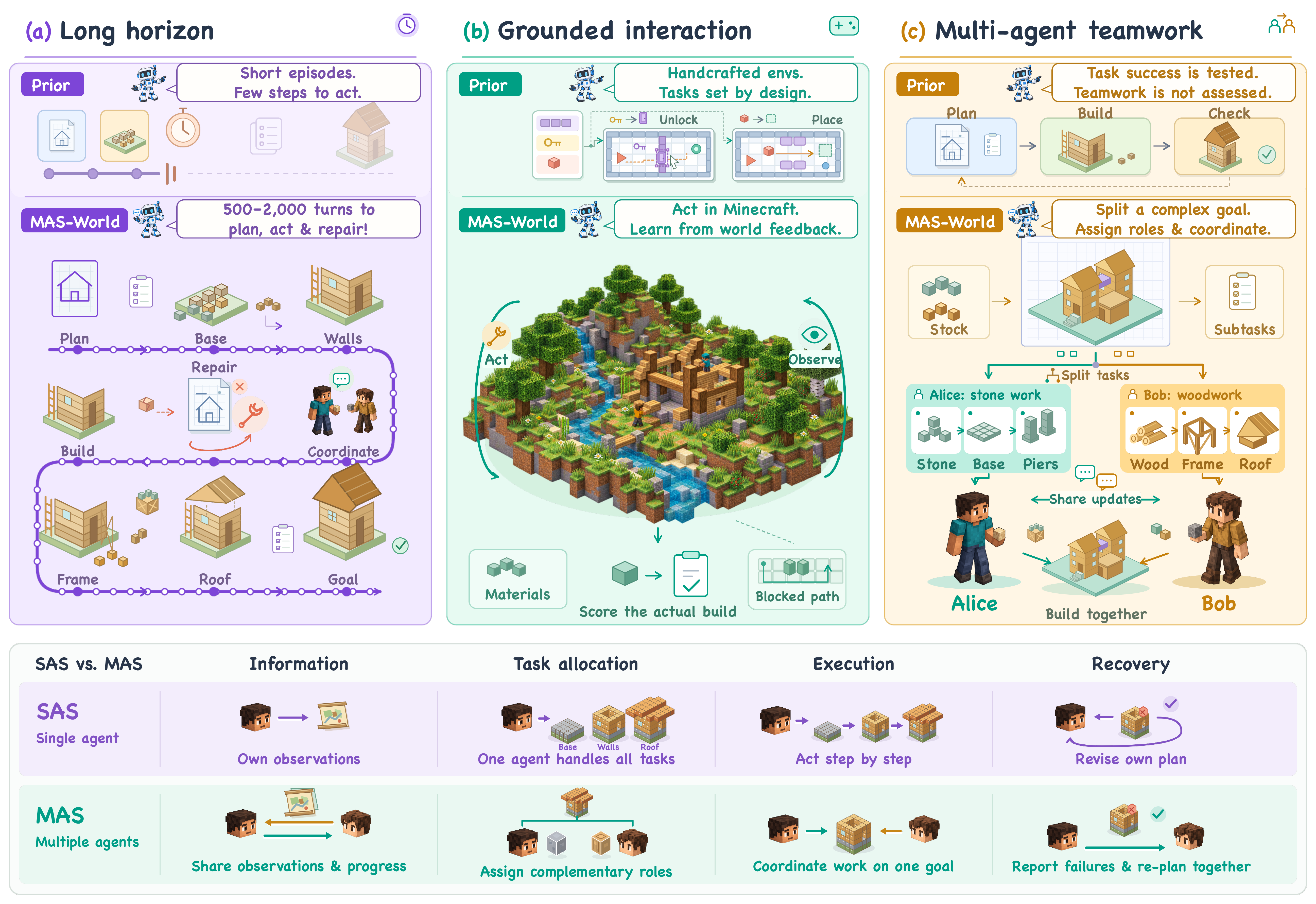}
\caption{In MAS-World, builders must (a)~plan over long horizons, (b)~respond to feedback from Minecraft, and (c)~divide and coordinate their work. The bottom panel compares single-agent and multi-agent construction. All examples and turn counts are illustrative.}
\label{fig:three_challenges}
\end{figure*}

\section{Introduction}
Multi-agent systems (MAS) increasingly tackle long-horizon tasks in the real world. By dividing labor, agents can work in parallel to accomplish complex goals more efficiently \citep{camel,metagpt,chatdev,autogen}. As these systems move from dialogue into shared environments, each action can also change what teammates are able to do next. We call each agent in MAS-World a \emph{builder}. For example, if one builder closes the only opening that leads to the roof of a house, a second builder can no longer finish the roof even though both have followed their plan. To measure how well agents cooperate under such dependence, recent benchmarks place several agents in a common task and score the outcome. Specifically, MultiAgentBench~\citep{multiagentbench} coordinates agents through star, chain, tree, and graph structures and tracks their milestones, Collab-Overcooked~\citep{collabovercooked} gives two agents complementary resources in a simulated kitchen, and VillagerBench~\citep{villageragent} lets builders work together in Minecraft. Across these settings, measuring the benefit of dividing labor requires tasks large enough for agents to work in parallel and long enough for them to observe how their actions affect one another and revise their plans.

However, existing MAS benchmarks face three challenges in measuring this benefit (Figure~\ref{fig:three_challenges}). First, short episodes leave little time to recover from early mistakes. In MultiAgentBench~\citep{multiagentbench}, the default limit of 20 iterations for Minecraft construction gives builders few chances to see how an early placement affects later work and to revise their plans. Second, handcrafted scenarios can specify much of the plan in advance. In Collab-Overcooked~\citep{collabovercooked}, predefined kitchens and recipes constrain the steps needed to complete each of 30 cooking tasks. In an open world, the route to a work site may itself depend on what a teammate has just built. Third, a completion score can hide the benefit of working in parallel. The 100 construction targets in VillagerBench~\citep{villageragent} contain 3 to 75 blocks. On VillagerBench's Task~0, for instance, a single builder achieves the same 100\% completion rate as teams of two and four~\citep[Table~6]{villageragent}. Even if a team finishes sooner, its completion score cannot improve. A more informative comparison would measure how much of a large project each team completes with the resources available to it.

We introduce \textbf{MAS-World} to study how teams divide and revise their work during construction (Figure~\ref{fig:three_challenges}). First, each of the 71 tasks spans an entire structure with 1{,}766 to 31{,}626 target blocks. Builders have to plan over many rounds as the choices they make in the first few layers constrain what they can build later. Second, we take the blueprints directly from Minecraft's in-game structures. Each blueprint specifies the materials, positions, and orientations of the target blocks, leaving the order of construction to the builders. On a live Minecraft server, they must adapt that order as teammates change the site. Third, the structures leave enough work for several builders to proceed in parallel. In the house example, one builder can work on the walls while another builds the roof, provided they keep the opening clear. We measure progress even when neither finishes. Block hit rate (BHR) measures the fraction of target blocks that match, and view hit rate (VHR) measures agreement in visible materials across five views. Linking these scores to the execution trace lets us examine which decisions advanced the build (Figure~\ref{fig:runtime_evaluation}). To support training with small open-source models, we also provide 120 separate construction tasks for supervised fine-tuning and reinforcement learning.

We evaluate 13 API models and two sizes of Qwen2.5-Instruct. Of the 12 API models we test with a single-agent system (SAS) and a two-builder MAS, four achieve higher BHR and VHR with MAS. The strongest team, GPT-6.2 Sol, averages 10.78\% BHR and 10.00\% VHR. At the observed pace, its builders have too few actions to place every target block. Even on structures of similar size, the share of actions spent surveying the site and preparing access varies widely. Our attribution study examines whether larger teams can make better use of the available time. In two hours, four builders complete more rounds and score higher on average than eight. At equal round counts, eight builders achieve higher mean BHR and VHR for all three models in the study. They also have twice as many action slots and use roughly twice as many input and visible output tokens. When we compare the same number of actions, four builders request the right material at more distinct target positions. These differences show why a gain in final score alone cannot establish that the larger team coordinated more effectively.

\mwprose
\section{Related Work}\label{sec:related}
\begin{table*}[t]
\centering
\caption{Interaction horizon of each benchmark in turns, where one turn is one decision. A check mark indicates that one agent can change what another observes. One-way denotes a single acting role.}
\label{tab:benchmark_settings}
\footnotesize
\setlength{\tabcolsep}{3.7pt}
\renewcommand{\arraystretch}{1.08}
\begin{tabularx}{\textwidth}{@{}lr>{\raggedright\arraybackslash}Xlc@{}}
\toprule
Benchmark & Turns & Measure and setting & World & Coupling \\
\midrule
\multicolumn{5}{@{}l}{\textit{Interactive single-agent benchmarks}} \\
ALFWorld \citep{alfworld} & 50 turns & Training cap & Purpose-built & $\times$ \\
WebShop \citep{webshop} & 4.5--11.3 turns & Means, IL+RL and human & Purpose-built & $\times$ \\
AgentBench \citep{agentbench} & 5--35 turns & Est. means, 8 settings & Mixed & $\times$ \\
GAIA \citep{gaia} & 1--10 turns & Guide, levels 1 and 2 & Real web & $\times$ \\
\midrule
\multicolumn{5}{@{}l}{\textit{Multi-agent coordination benchmarks}} \\
Overcooked-AI \citep{overcookedai} & 400 turns & Fixed horizon & Purpose-built & $\checkmark$ \\
LLM-Coordination \citep{llmcoordination} & 4.0--7.2 turns & Means, GPT-4o by game & Mixed & $\checkmark$ \\
Collab-Overcooked \citep{collabovercooked} & 7--34 turns & Minimum actions, levels 1 to 6 & Purpose-built & $\checkmark$ \\
MindAgent \citep{mindagent} & 60 turns & \href{https://github.com/mindagent/mindagent/blob/540a1146955c311ace90032329654fbca0a02b99/overcooked/game.py\#L378}{Default cap} & Purpose-built & $\checkmark$ \\
CoELA \citep{coela} & 250 turns & Cap, C-WAH & Simulator & $\checkmark$ \\
PARTNR \citep{partnr} & 50--100 turns & Caps by controller & Simulator & $\checkmark$ \\
\midrule
\multicolumn{5}{@{}l}{\textit{Minecraft and Minecraft-like benchmarks}} \\
IGLU \citep{iglu} & 500 turns & \href{https://github.com/iglu-contest/iglu/blob/8e84f0b73fb68df4766991aa406a5a653db6710c/iglu/env.py\#L40}{Default cap} & Real game & One-way \\
Voyager \citep{voyager} & 4 turns & Cap per task & Real game & $\times$ \\
MineLand \citep{mineland} & 15 turns & Cap, harvest tasks & Real game & $\checkmark$ \\
TeamCraft (7B) \citep{teamcraft} & 6.6--8.1 turns & Means by controller & Real game & $\checkmark$ \\
MineCollab \citep{minecollab} & $>$20 turns & Mean action sequence & Real game & $\checkmark$ \\
MultiAgentBench \citep{multiagentbench} & 20 turns & \href{https://github.com/ulab-uiuc/MARBLE/blob/eae9f15e5b9f1e808f8ff61800b129d5538c1b47/marble/configs/test_config_minecraft/test_case_generator.py\#L82}{Default cap} & Real game & $\checkmark$ \\
VillagerBench \citep{villageragent} & 6 turns & Cap per assigned subtask & Real game & $\checkmark$ \\
\midrule
MAS-World (ours) & 1{,}856--31{,}712 turns & Cap by blueprint & Real game & $\checkmark$ \\
\bottomrule
\end{tabularx}
\end{table*}

\noindent\textbf{Long-horizon collaboration.} A team needs time to see the consequences of its actions and revise its plan. BetterBench~\citep{betterbench} emphasizes the importance of documenting evaluation protocols. Table~\ref{tab:benchmark_settings} distinguishes the turn limit of each benchmark from the number of turns agents actually complete. Overcooked-AI~\citep{overcookedai} fixes the horizon at 400 simulation steps, whereas Collab-Overcooked~\citep{collabovercooked} ties the deadline to the optimal completion time. LLM-Coordination~\citep{llmcoordination} counts game turns, MindAgent~\citep{mindagent} caps CuisineWorld at 60 turns, and CoELA~\citep{coela} reports frames or steps depending on the simulator. Even under the same simulation limit, PARTNR~\citep{partnr} allows decentralized and centralized planners 50 and 100 replanning calls, respectively. In Minecraft, Voyager~\citep{voyager} learns skills over many tasks. Within a single construction task, however, MultiAgentBench~\citep{multiagentbench} allows only 20 iterations by default. Short episodes can end before an early decision affects a teammate, leaving little opportunity to assess how the team adapts.

\noindent\textbf{Grounded interaction.} Benchmarks for individual agents cover household and shopping tasks~\citep{alfworld,webshop,agentbench}, websites and operating systems~\citep{webarena,osworld}, games~\citep{balrog}, and questions that require gathering evidence across many tool calls~\citep{gaia,browsecomp}. Multi-agent frameworks such as CAMEL~\citep{camel}, MetaGPT~\citep{metagpt}, ChatDev~\citep{chatdev}, and AutoGen~\citep{autogen} organize teams through roles, workflows, and messages. In a shared world, one agent can also change what a teammate is able to do without sending a message. Collab-Overcooked~\citep{collabovercooked} gives teammates complementary resources in a predefined kitchen and specifies the recipes for its 30 cooking tasks. In persistent Minecraft worlds such as those supported by MineDojo~\citep{minedojo} and MineLand~\citep{mineland}, the same action can help or hinder a teammate depending on when it occurs. For example, the layout of a house may leave only one route to the roof. A builder who completes a wall too early can block that route for a teammate. Handcrafted scenarios can overlook dependencies that emerge only as agents change their surroundings.

\noindent\textbf{Measuring the benefit of teamwork.} Even when agents can change each other's options, the task must leave room for a team to outperform one agent. In the Minecraft Dialogue Corpus~\citep{narayanchen2019} and IGLU~\citep{iglu}, an Architect guides a single Builder. TeamCraft~\citep{teamcraft} compares centralized and decentralized control, while MineCollab~\citep{minecollab} includes collaborative construction, cooking, and crafting. AgentBoard~\citep{agentboard} tracks progress across turns, MAST~\citep{mast} identifies recurring patterns of failure, and Who\&When~\citep{whowhen} locates the agent and step responsible for an error. These analyses help explain how agents work together, but the scope for parallel work still depends on task size. In MAS-World, even the smallest structure contains 1{,}766 scored blocks (Appendix~\ref{app:datasheet}), so builders can work on separate sections in parallel. The 100 construction targets in VillagerBench~\citep{villageragent} range from 3 to 75 blocks. On VillagerBench's Task~0~\citep[Table~6]{villageragent}, one, two, and four builders all achieve 100\% completion. Two builders could finish sooner than one and still receive exactly the same score. Once a single builder reaches 100\% completion, the score leaves no room to measure the benefit of dividing the work.

\section{The MAS-World Benchmark}\label{sec:benchmark}
In MAS-World, each builder starts with its own position and inventory in a shared Minecraft world. The blueprint specifies the material and position of each target block, leaving the team to decide how to divide the work. In task~426, for example, two builders split a farm into western and eastern halves and later meet to transfer bricks for the north wall (Appendix~\ref{app:astra-traj}).
A single builder works without a message channel in SAS. In MAS, two, four, or eight builders use the same model. Under independent control, each builder maintains its own history and can exchange messages with teammates. For teams of two, we also evaluate a joint controller that chooses both actions in one model call.

\subsection{Task interface}
Each task pairs its blueprint with an initial world, an interface for acting and observing, and rules for scoring and stopping. We write task~$i$ as
\begin{gather}
\mathcal{T}_i=(G_i,\,W_i^0,\,\mathcal{A}_i,\,\mathcal{O}_i,\,C_i,\,R_i,\,T_i),
\label{eq:task}
\end{gather}
where $G_i$ is the public goal and $W_i^0$ is the initial world, including spawn locations and inventories. The action set $\mathcal{A}_i$ includes tools for moving around the site, inspecting nearby blocks and chests, mining and placing blocks, and crafting items. Builders can also store and retrieve items or pass materials directly to a teammate. They receive observations through $\mathcal{O}_i$. The native checker $C_i$ scores the world. The limits $R_i$ and $T_i$ bound decision rounds and elapsed time, respectively (Section~\ref{sec:horizon}).
Let $B_i$ denote the scored target records in $G_i$ (Appendix~\ref{app:schema}). Each blueprint records positions relative to the structure's origin. The tools \texttt{navigateTo} and \texttt{placeBlock} take absolute coordinates in the game world. To place the structure at the build site without changing its layout, we shift every position by the same integer offset, $\mathbf{x}^{\mathrm{world}}=\mathbf{x}^{\mathrm{source}}+\boldsymbol{\delta}_i$, where $y$ denotes height. On the farm, the offset $(-24,103,0)$ maps the dirt block at $(0,0,1)$ to $(-24,103,1)$. Before the first decision, we verify that the translated records match the episode map in position, material, orientation, and multiplicity.

The goal leaves the order of construction and the division of labor to the builders (Appendix~\ref{app:traj-examples}). We group target blocks by material and orientation. Within each group, we list individual coordinates or encode a contiguous row along $x$ by its endpoints at fixed $(y,z)$. We verify that decoding recovers every record. Builders can request the goal in pages when it exceeds the input budget. The trace records which parts each builder saw at every decision. Builders infer progress from their observations, tool feedback, and messages. They have no access to reference trajectories or private checker data.

Each builder returns a JSON object whose \texttt{type} field names a tool and whose remaining fields specify its arguments. For example, \texttt{placeBlock} takes a material, position, and facing, and \texttt{handoverBlock} takes an item, quantity, and recipient. In the next round, the harness returns \texttt{\_working\_memory} to its author and delivers any \texttt{\_message} to teammates when communication is enabled. A builder who requests bricks must therefore check that the handover succeeded before using them (Appendix~\ref{app:traj-handover}).

\subsection{Interaction budget}\label{sec:horizon}
Each of $K$ builders may act once per \emph{decision round}, which ends with feedback from the environment. Our main MAS experiments use $K=2$, with one model call per builder under independent control or one for both under joint control. We then scale to $K=4$ and $K=8$ (Section~\ref{sec:scaling}). Retrying a request adds a call without advancing the world. A rejected action can still consume a round if the environment returns feedback. We therefore track completed rounds, model calls, dispatched actions, and elapsed time separately.

For local evaluations, the balanced budget depends on the number of scored target records $n_i=|B_i|$. We add 64 rounds, enforce a minimum of 256, and round up to a multiple of 32. The checker allows 20 seconds per budgeted round up to two hours, giving
\begin{gather}
R_i = 32\left\lceil \frac{\max(256,\,n_i+64)}{32}\right\rceil,
\qquad
T_i = \min\{7200,\ 20R_i\}\ \mathrm{s}.
\label{eq:budget}
\end{gather}
The farm's $n_i=2{,}795$ scored positions yield 2{,}880 rounds. Across the 71 blueprints, the allowance ranges from 1{,}856 to 31{,}712 rounds, with a median of 3{,}680. Even the smallest allowance reaches the two-hour ceiling. All tasks therefore have the same time limit. The number of rounds a team completes depends on how long it takes to generate and execute actions (Appendix~\ref{app:difficulty}).
The local collector stores up to 32{,}768 rounds, enough for every test task. The launcher allows 10{,}800 seconds per attempt, including setup and finalization. If it times out before a terminal measurement, the attempt remains unscored. The API experiments use separate deadlines or a prescribed round count (Sections~\ref{sec:main-results} and~\ref{sec:scaling}).

\subsection{Training and test data}
\begin{wraptable}[7]{r}{0.5\linewidth}
\vspace{-\intextsep}
\caption{Data used for training and evaluation.}
\label{tab:splits}
\small
\setlength{\tabcolsep}{4pt}
\begin{tabular*}{\linewidth}{@{\extracolsep{\fill}}lll@{}}
\toprule
Stage & Tasks & Data \\
\midrule
SFT & 100 patches & 3{,}540 examples \\
RL & 120 patches & 100 rollout groups \\
Eval & 71 blueprints & Final world states \\
\bottomrule
\end{tabular*}
\end{wraptable}
We reserve 71 blueprints of complete Minecraft structures for evaluation (Table~\ref{tab:splits}). To train smaller models on the same task interface, we extract 120 small patches from 55 structure files in Minecraft Java Edition 1.19.2. Each patch contains 2, 4, 8, or 12 connected blocks. All blocks in a patch share the same material and lie in a single horizontal layer.

For supervised fine-tuning (SFT), a scripted teacher guides two builders on 100 patches of 2 to 12 blocks. Across 377 successful demonstrations, we pair the public goal and game feedback with both builders' next actions, yielding 2{,}586 training examples and 954 validation examples.
For reinforcement learning (RL), we sample from the full set of 120 patches in order of increasing size. We collect 100 groups of trajectories in Minecraft, each recording multiple attempts to build the same sampled patch (Appendix~\ref{app:training}).

\begin{figure*}[!htb]
\centering
\includegraphics[width=\textwidth]{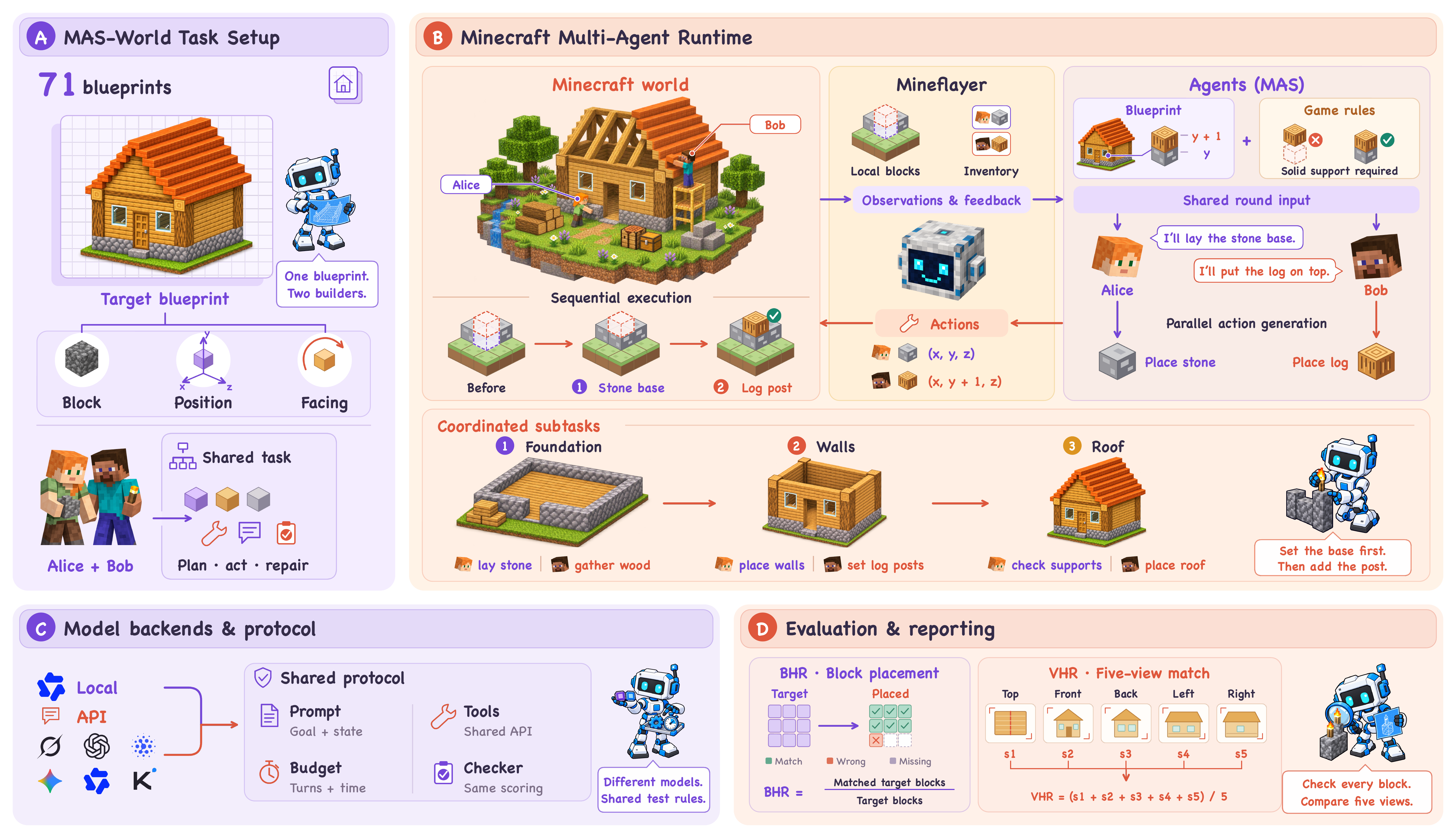}
\caption{(A)~Two builders share a blueprint in MAS-World. (B)~They choose actions in parallel, and Mineflayer executes them sequentially in Minecraft. (C)~Local and API backends follow the same protocol. (D)~BHR measures the fraction of target blocks matched, while VHR averages material agreement across five views. The construction sequence is illustrative. Logos indicate supported interfaces.}
\label{fig:runtime_evaluation}
\end{figure*}

For evaluation, we translate each full structure to the build site, preserving its identifier, block materials, and required orientations. The public goal and the native checker use the same target records (Figure~\ref{fig:runtime_evaluation}A). The checker excludes air, water, and lava. On the farm, removing 138 water records from 2{,}933 records leaves 2{,}795 scored positions across eight layers. These positions define the goal and the denominator of the block hit rate.
The 71 test tasks measure transfer across scale, geometry, and materials. While the training patches contain at most 12 blocks in one layer, the smallest test blueprint has 1{,}766 scored blocks, and the median is 3{,}597. Across test blueprints, the median number of occupied layers is 20 and the median number of block types is 41. Of the farm's 23 block types, only spruce planks appear in the training targets. Averaged over blueprints, 91.65\% of scored positions require a block type absent from the training targets (Appendix~\ref{app:datasheet}).

\section{Execution Harness}\label{sec:harness}
The execution harness connects SAS and MAS controllers to a live Minecraft server through the same set of tools (Figure~\ref{fig:three_challenges}, bottom). Each round, it collects one proposed action per builder, checks the tool name and arguments, and executes valid commands in sequence through Mineflayer. It returns the results with the next observations and delivers any messages between teammates. For each action, the harness records the proposal, the command sent to the server, and the feedback the builder receives (Appendix~\ref{app:discussion}).

\subsection{Policy execution}
At the start of round $t$, the harness presents each controller with the public goal, local observations, previous tool results, and remaining budget. Let $h_t$ denote the inputs the model actually sees, including memory and delivered messages. For $K$ builders, the policy proposes
\begin{gather}
(a_t^1,\ldots,a_t^K)\sim\pi_\theta(\,\cdot\mid h_t),
\label{eq:policy}
\end{gather}
where $a_t^k$ is the action for builder $k$. In SAS, the harness makes one model call for a single builder without a message channel. In MAS with independent control, it calls the same model in parallel, once per builder (Figure~\ref{fig:runtime_evaluation}). Each call includes the shared observations and that builder's private history. A builder can send a message with its action in round~$t$. Teammates receive it at the start of round~$t+1$. For two builders, we also evaluate a joint controller that selects both actions in one call from a shared input.
The controller also selects how much of the goal and history to include in each call, so we evaluate the \emph{model--controller pair}. Local and API models share the same target and checker interface. For each attempt, we retain the exact input, including the selected goal pages and any truncation, so we can reconstruct the information behind each decision. We store the raw response alongside this input and log the execution order, validation errors, and any fallback actions.

\subsection{Action space and execution}
For each action $a_t^k\in\mathcal{A}_i$, the harness checks the tool name and arguments before execution. In both SAS and MAS, builders can inspect their surroundings, navigate, mine and place blocks, craft and equip items, and move materials between containers and their inventories. In MAS, handing materials to a teammate uses the sender's turn, while a message can accompany any action. Builders choose their actions from the same round of observations. Mineflayer executes their commands in sequence, so earlier actions can change which blocks a teammate can reach. For a round that starts in state $s_{t,0}$ and contains $n_t$ commands, we write this sequence as
\begin{equation}
(s_{t,j},r_{t,j}) \gets \operatorname{Step}(s_{t,j-1},u_{t,j}),
\qquad j=1,\ldots,n_t.
\label{eq:execution}
\end{equation}
Here $u_{t,j}$ is the $j$th command, $s_{t,j}$ the resulting world state, and $r_{t,j}$ the tool's response.

\subsection{Feedback across rounds}
The harness returns the tool results $r_t$ and any validation errors with the next observation $o_{t+1}$. Builders can check which actions took effect by inspecting their positions, inventories, and nearby blocks. Without a fresh observation, the outcome remains unconfirmed. To form $h_{t+1}$, the harness combines this feedback with the goal, remaining budget, updated memory, and any incoming messages. Each completed cycle counts as one round (Algorithm~\ref{alg:rollout} in Appendix~\ref{app:rollout}). Section~\ref{sec:evaluation} describes how we evaluate the final world.

\section{Evaluation Protocol}\label{sec:evaluation}
MAS-World measures how much of a structure builders can reproduce within a limited budget. We compare the final world with the blueprint regardless of construction order (Figure~\ref{fig:runtime_evaluation}D). For each structure, we score agreement at individual blocks and across five exterior views. We report both scores as percentages and weight each blueprint equally. This preserves differences in progress between teams that have completed different parts of a structure, even when none has finished. A completion rate would give every unfinished build the same score.

\subsection{Construction metrics}
Block hit rate (BHR) is the fraction of target blocks placed correctly, including those hidden from view. For $b\in B_i$, let $M_b(s)=1$ if the block at the specified position in state $s$ has the required name and satisfies any facing or axis constraints, and $M_b(s)=0$ otherwise.
\begin{gather}
\mathrm{BHR}_i(s)=\frac{1}{|B_i|}\sum\nolimits_{b\in B_i}M_b(s).
\label{eq:bhr}
\end{gather}
Blocks outside the target positions do not affect BHR directly, but they can obscure correctly placed blocks.
View hit rate (VHR) accounts for occlusion by comparing the materials visible from above and from all four sides. For blueprint $i$ and view $d$, let $P_{id}$ be the set of parallel rays through the blueprint's bounding box that intersect a target block. Along each ray $p\in P_{id}$, the checker compares the first material in the blueprint with the first in world state $s$, skipping air, water, and lava. The binary hit indicator $H_{idp}(s)$ equals $1$ if the materials match and $0$ otherwise. Averaging these indicators over $P_{id}$ gives the hit rate $\nu_{id}(s)$ for view $d$.
\begin{gather}
\mathrm{VHR}_i(s)=\frac{1}{5}\sum\nolimits_{d=1}^{5}\nu_{id}(s),
\qquad
\nu_{id}(s)=\frac{1}{|P_{id}|}\sum\nolimits_{p\in P_{id}}H_{idp}(s).
\label{eq:vhr}
\end{gather}
VHR ignores depth and orientation. In an offline check on all 71 blueprints, keeping only the blocks visible in these five views yielded 100\% VHR but a mean BHR of just 44.96\% (Appendices~\ref{app:difficulty} and~\ref{app:validity}).

\subsection{Comparison protocol}\label{sec:comparison}
We compare team sizes on the same model--blueprint pairs (Section~\ref{sec:scaling}). A fixed time limit includes inference and tool execution. Matching decision rounds instead gives teams the same number of opportunities to act on feedback. Under independent control, $K$ builders have $K$ action slots and make $K$ model calls per round before retries. We also compare how teams use the same number of action slots at the start of each trace (Appendix~\ref{app:scaling}). This comparison measures placement choices. Changing team size also changes material allocation, so the score difference alone cannot isolate the contribution of communication.

\subsection{Trace-level attribution}\label{sec:trace-attribution}
To explain a low final score, we reconstruct each round $e_t=(h_t,a_t,r_t,o_{t+1},\mathbf{q}_{t+1})$ from the model input, parsed action, tool result, next observation, and latest BHR and VHR available after the action. We check whether the input contained the information needed for the decision, then compare the requested action with the command sent to the game and the observed change in the world. The earliest blocking event supported by the trace determines the primary label (Appendix~\hyperlink{mw.appendix.\getrefnumber{app:attr-categories}}{\ref*{app:attr-categories}}). We record later contributors as secondary and leave the primary cause unknown if the evidence is inconclusive. Appendices~\ref{app:attribution} and~\ref{app:cases} give the review rules and case templates.

\section{Experiments}\label{sec:experiments}
We compare the SAS and MAS pipelines, using one builder for SAS and teams of two, four, or eight for MAS (Sections~\ref{sec:main-results} and~\ref{sec:scaling}). To understand why much of each blueprint remains unfinished, we analyze the action traces of GPT-6.2 Sol under MAS and Kimi K3.1 under SAS (Sections~\ref{sec:sol-attribution} and~\ref{sec:kimi-attribution}).

\subsection{Experimental setup}
Table~\ref{tab:main} compares one builder (SAS) with two (MAS) for 12 API models and Qwen2.5-Instruct at 7B and 32B. We evaluate GPT-6.2 Astra separately in Appendix~\ref{app:astra-attribution}. Each of the 71 test blueprints has a two-hour budget in the main comparison. For each model and setting, we average the final BHR and VHR over blueprints. With API models, the two builders decide independently and exchange messages. With Qwen2.5, one call selects both actions. We test both sizes zero-shot and two additional 7B checkpoints, one after SFT (Figure~\ref{fig:sft-dynamics}) and one after SFT followed by RL (Appendix~\ref{app:training}). Figure~\ref{fig:api-cost} reports earlier campaign totals, including retries.

\subsection{Main results}\label{sec:main-results}
\noindent\textbf{API models.}
With Qwen4-Max, MAS raises BHR from 0.70\% to 5.11\% and VHR from 1.50\% to 5.48\% relative to SAS (Table~\ref{tab:main}). DeepSeek-V4-Pro, Kimi K3.1, and Gemini 4 Carbon also improve on both metrics. GPT-6.2 Sol leads the two-builder teams. For Sol, DeepSeek-V4.1-Flash-1214, and MiniMax-M4, MAS raises BHR but lowers VHR. SAS leads on both metrics for GLM-5.3, Grok 4.7, Gemini 4 Neon, and both Qwen3.8 variants. These differences combine the effects of parallel actions, extra inference, and coordination. A separate GPT-6.2 Astra trace shows a concrete benefit. On task~426, one builder runs out of bricks and a teammate delivers 64 more (Appendix~\ref{app:traj-handover}).

\begin{table}[!htb]
\centering
\begin{minipage}{0.78\linewidth}
\caption{Mean BHR and VHR (\%) on the 71 test blueprints with two hours per task. SAS uses one builder and MAS uses two. In MAS, each builder selects its own action in panel~A, while one model call selects both actions in panel~B.}
\label{tab:main}
\small
\setlength{\tabcolsep}{5pt}
\renewcommand{\arraystretch}{1.00}
\begin{tabularx}{\linewidth}{@{}p{0.35\linewidth}YYYY@{}}
\toprule
\textbf{A. API models} & \multicolumn{2}{c}{SAS} & \multicolumn{2}{c}{MAS} \\
\cmidrule(lr){2-3}\cmidrule(l){4-5}
Model & BHR\,$\uparrow$ & VHR\,$\uparrow$ & BHR\,$\uparrow$ & VHR\,$\uparrow$ \\
\midrule
Qwen4-Max & \phantom{0}0.70 & \phantom{0}1.50 & \phantom{0}5.11 & \phantom{0}5.48 \\
DeepSeek-V4-Pro & \phantom{0}1.64 & \phantom{0}2.85 & \phantom{0}3.58 & \phantom{0}4.71 \\
GLM-5.3 & \phantom{0}4.96 & \phantom{0}6.01 & \phantom{0}2.97 & \phantom{0}4.02 \\
Grok 4.7 & \phantom{0}5.83 & \phantom{0}7.51 & \phantom{0}4.77 & \phantom{0}6.32 \\
Kimi K3.1 & \phantom{0}6.29 & \phantom{0}7.13 & \phantom{0}7.14 & \phantom{0}7.94 \\
Gemini 4 Neon & 14.72 & 10.98 & \phantom{0}3.96 & \phantom{0}5.06 \\
Gemini 4 Carbon & \phantom{0}1.93 & \phantom{0}3.54 & 10.09 & \phantom{0}7.64 \\
GPT-6.2 Sol & 10.62 & 11.73 & 10.78 & 10.00 \\
Qwen3.8-Max & \phantom{0}1.12 & \phantom{0}2.99 & \phantom{0}0.60 & \phantom{0}1.64 \\
Qwen3.8-Flash & \phantom{0}1.31 & \phantom{0}2.90 & \phantom{0}0.85 & \phantom{0}2.08 \\
DeepSeek-V4.1-Flash-1214 & \phantom{0}2.87 & \phantom{0}5.93 & \phantom{0}3.36 & \phantom{0}4.13 \\
MiniMax-M4 & \phantom{0}3.17 & \phantom{0}6.26 & \phantom{0}3.30 & \phantom{0}4.15 \\
\bottomrule
\end{tabularx}
\par\smallskip
\begin{tabularx}{\linewidth}{@{}p{0.35\linewidth}YYYY@{}}
\toprule
\textbf{B. Open-source models} & \multicolumn{2}{c}{SAS} & \multicolumn{2}{c}{MAS} \\
\cmidrule(lr){2-3}\cmidrule(l){4-5}
Model & BHR\,$\uparrow$ & VHR\,$\uparrow$ & BHR\,$\uparrow$ & VHR\,$\uparrow$ \\
\midrule
Qwen2.5-7B & 0.0121 & 0.0772 & 0.0668 & 1.0268 \\
Qwen2.5-32B & 0.0311 & 0.0851 & 0.0826 & 1.0333 \\
Qwen2.5-7B + SFT & 0.0058 & 0.1145 & 0.0731 & 1.0572 \\
Qwen2.5-7B + SFT + RL & 0.0094 & 0.1037 & 0.0784 & 1.0421 \\
\bottomrule
\end{tabularx}
\end{minipage}
\end{table}

\noindent\textbf{Open-source models.}
Both scores rise from SAS to MAS for all four Qwen2.5 variants. Zero-shot 32B has the highest BHR (0.0311\% to 0.0826\%), while 7B after SFT has the highest VHR (0.1145\% to 1.0572\%). Adding RL improves BHR but reduces VHR. Initial terrain accounts for about 90\% of VHR in MAS, and invalid outputs and repeated requests limit new placements (Appendix~\ref{app:open-attribution}).

\noindent\textbf{Round counts and construction quality.}
Under joint control, zero-shot 7B completes more rounds than 32B on all 71 blueprints but achieves higher BHR on only 12. The harness rejects 29.48\% of joint actions from 7B, compared with 2.54\% from 32B. These rejections help explain why the faster controller builds less.

\subsection{Attribution analysis of GPT-6.2 Sol under MAS}\label{sec:sol-attribution}
GPT-6.2 Sol achieves the highest two-builder BHR in Table~\ref{tab:main}, yet matches only 10.78\% of target blocks. The first constraint is the number of actions the team can take in two hours. At the observed round counts, even one new correct block per builder per round would cover only 17.62\% of the targets on average. Of 33{,}954 actions, 25{,}451 request placements and only 29 fail validation. Counting each position once, the builders request the right material at 11.82\% of target positions, just 1.04 percentage points above final BHR. Most missing blocks never receive a matching request.

How builders use those actions also matters, even for structures of almost identical size. Tasks~456 and~457 require 8{,}172 and 8{,}176 blocks. In the first 391 rounds of each, the builders request the right material at 737 distinct target positions on task~456 and just 23 on task~457. On the latter, 321 actions go to observation and 252 of 343 placement requests specify dirt below the house. That preparation may enable later work but leaves fewer actions for the structure itself. These traces cannot isolate weaknesses in long-horizon planning from the demands of navigation, site access, and information gathering.

The location of the requested blocks also helps explain why BHR and VHR can diverge. The builders request the correct material at 15.91\% of positions hidden in all five target views but only 6.94\% of positions visible in at least one. Work on lower layers can thus raise BHR while leaving much of the visible structure unfinished. The \hyperref[app:sol-traj]{MAS trajectory in Appendix~\ref*{app:sol-traj}} shows how the two builders divide the work in Sol's highest-VHR run.

\subsection{Attribution analysis of Kimi K3.1 under SAS}\label{sec:kimi-attribution}
The limit on new placements is especially clear with one builder. Kimi K3.1 averages 319.17 rounds, 6.29\% BHR, and 7.13\% VHR across the SAS runs in Table~\ref{tab:main}. The \hyperref[app:kimi-traj]{SAS trajectory in Appendix~\ref*{app:kimi-traj}} follows Kimi's highest-VHR run on a warehouse with 2{,}282 target blocks. Kimi reaches 38.11\% VHR but only 16.08\% BHR before time runs out.

\begin{table}[!htb]
\centering
\begin{minipage}{0.78\linewidth}
\caption{Kimi K3.1 on the warehouse task under SAS (Section~\ref{sec:kimi-attribution}). Bars show each category's share of the 510 actions and of total recorded transition time on a common 0--100\% scale.}
\label{tab:kimi-actions}
\footnotesize
\newcommand{\actionshare}[2]{\makebox[70pt][l]{\rlap{\color{black!9}\rule[0.3ex]{70pt}{0.85ex}}{\color{#1!85}\rule[0.3ex]{#2\dimexpr0.7pt\relax}{0.85ex}}}\makebox[28pt][r]{#2\%}}
\renewcommand{\arraystretch}{1.10}
\begin{tabular*}{\linewidth}{@{\extracolsep{\fill}}lcc@{}}
\toprule
Action category & Share of actions & Share of time \\
\midrule
New target cell placed & \actionshare{mwaccent}{71.8} & \actionshare{envcol}{73.1} \\
Navigation, success & \actionshare{mwaccent}{12.4} & \actionshare{envcol}{9.3} \\
Re-placed confirmed cell & \actionshare{mwaccent}{4.3} & \actionshare{envcol}{2.8} \\
Off-target or wrong material & \actionshare{mwaccent}{3.3} & \actionshare{envcol}{3.2} \\
Observe or scan & \actionshare{mwaccent}{2.5} & \actionshare{envcol}{2.4} \\
Mining, success & \actionshare{mwaccent}{2.2} & \actionshare{envcol}{2.5} \\
Navigation, no progress & \actionshare{mwaccent}{1.4} & \actionshare{envcol}{3.3} \\
Other & \actionshare{mwaccent}{0.8} & \actionshare{envcol}{0.5} \\
Placement, failed & \actionshare{mwaccent}{0.8} & \actionshare{envcol}{2.2} \\
Mining, failed & \actionshare{mwaccent}{0.6} & \actionshare{envcol}{0.7} \\
\bottomrule
\end{tabular*}
\end{minipage}
\end{table}

The builder uses 409 of its 510 actions to place blocks. Even if each attempt filled a different target cell, these placements would cover only 17.92\% of the warehouse. The final BHR falls just 1.84 percentage points short of that figure. Indeed, read-backs confirm 366 new target blocks, accounting for 71.8\% of all actions (Table~\ref{tab:kimi-actions}). Kimi confirms the last of these in round~451 and adds none in the remaining 60 rounds. On this task, even perfect execution of the attempted placements would leave most of the warehouse unbuilt.

The trace also shows how a builder can avoid unnecessary retries. Of 409 placement attempts, 382 return a true status alongside the message \texttt{can not place}. A read-back shows the requested material in 381 of these cases. Kimi never immediately repeats the same placement after receiving this message. Relying on the message alone would have obscured almost every successful placement in this group.

\subsection{Team size under time and round budgets}\label{sec:scaling}
Adding builders lets a team act in parallel but can delay its response to feedback. We study this trade-off with Qwen4-Max, DeepSeek-V4-Pro (0813), and GLM-5.3 on the same 71 blueprints. For each model and blueprint, we compare four and eight builders first with two hours to build and then with the same number of rounds to observe and revise their work (Table~\ref{tab:scaling}).

Under the two-hour limit, gains are more frequent when a team preserves its opportunities to act on feedback. With Qwen4-Max, four builders improve on one in both metrics on 35 of the 39 blueprints where they complete at least as many rounds, but on only 13 of the other 32. With DeepSeek-V4-Pro and GLM-5.3, four builders complete fewer rounds on every blueprint and improve both scores on only 14 and two, respectively. For GLM-5.3, reasoning effort also changes from \texttt{high} to \texttt{max}, so the difference cannot be attributed to team size alone.

Four and eight builders use the same reasoning setting within each model. In two hours, eight builders have 45.5\% more action slots but improve both scores on only 59 of 213 model--blueprint pairs. Mean BHR falls by 0.27 percentage points and VHR by 0.35. Even with eight builders, the team has just 4.46 action slots per 100 target blocks on average (Appendix~\ref{app:scaling}).

\begin{table}[!htbp]
\centering
\caption{\textbf{Team size under two budgets.} Mean BHR and VHR (\%). Both panels cover all 71 blueprints for each of the three models. Panel~A compares one, four, and eight builders in two hours. Panel~B matches the round count to the two-builder run for each model and blueprint. Pooled means give equal weight to all 213 pairs. We compute differences before rounding.}
\label{tab:scaling}
\small
\setlength{\tabcolsep}{4pt}
\renewcommand{\arraystretch}{1.1}
\begin{tabular*}{\linewidth}{@{\extracolsep{\fill}}l*{6}{r}@{}}
\toprule
\multicolumn{7}{@{}l}{\textbf{A. Two-hour deadline on all 213 pairs}}\\
& \multicolumn{2}{c}{1 builder (SAS)} & \multicolumn{2}{c}{4 builders} & \multicolumn{2}{c}{8 builders} \\
\cmidrule(lr){2-3}\cmidrule(lr){4-5}\cmidrule(l){6-7}
Model & BHR & VHR & BHR & VHR & BHR & VHR \\
\midrule
Qwen4-Max & 0.70 & 1.50 & 0.91 & 2.29 & 0.48 & 1.52 \\
DeepSeek-V4-Pro & 1.64 & 2.85 & 1.23 & 2.49 & 0.95 & 2.20 \\
GLM-5.3 & 4.96 & 6.01 & 0.76 & 1.91 & 0.67 & 1.92 \\
\cmidrule{1-7}
Pooled & 2.43 & 3.45 & 0.97 & 2.23 & 0.70 & 1.88 \\
\midrule
\multicolumn{7}{@{}l}{\textbf{B. Rounds matched to the two-builder run on each task}}\\
& \multicolumn{2}{c}{2 builders} & \multicolumn{2}{c}{4 builders} & \multicolumn{2}{c}{8 builders} \\
\cmidrule(lr){2-3}\cmidrule(lr){4-5}\cmidrule(l){6-7}
Model & BHR & VHR & BHR & VHR & BHR & VHR \\
\midrule
Qwen4-Max & 3.90 & 4.35 & 2.83 & 4.85 & 2.84 & 5.23 \\
DeepSeek-V4-Pro & 3.05 & 3.96 & 2.20 & 3.63 & 2.51 & 4.24 \\
GLM-5.3 & 2.57 & 3.48 & 2.41 & 3.98 & 2.46 & 4.28 \\
\cmidrule{1-7}
Pooled & 3.17 & 3.93 & 2.48 & 4.15 & 2.60 & 4.59 \\
\bottomrule
\end{tabular*}
\end{table}

We next let both teams complete as many rounds as two builders did with the same model and blueprint. Eight builders now improve both scores on 126 of 213 pairs. Mean BHR and VHR rise for all three models, by 0.12 and 0.43 percentage points overall. Eight builders lead in VHR, while two lead in BHR. Moving from four to eight builders doubles the action slots and increases input and visible output tokens from 1.87 to 3.78 billion. This comparison alone cannot tell us how much of the gain comes from coordination.

\subsection{Attribution analysis of team size}\label{sec:scaling-attribution}
In two hours, teams of eight complete 19.46 rounds on average, down from 26.75 for teams of four. The harness waits for the slowest response and executes commands in sequence. Model latency accounts for most of the delay and varies with serving conditions (Appendix~\ref{app:scaling}). All builders act on observations from the same round. Extra actions can extend the current plan, but only the next round lets the team correct it. Teams of eight attempt more placements yet reach fewer distinct positions.

\begin{figure}[!htb]
\centering
\begin{tikzpicture}[font=\sffamily\scriptsize,x=1cm,y=1cm]
\begin{scope}[xshift=0cm]
\draw[black!10,line width=0.3pt] (0,0.000) -- (4.45,0.000); \node[left,black!60,inner sep=2pt] at (0,0.000) {0};
\draw[black!10,line width=0.3pt] (0,0.725) -- (4.45,0.725); \node[left,black!60,inner sep=2pt] at (0,0.725) {25};
\draw[black!10,line width=0.3pt] (0,1.450) -- (4.45,1.450); \node[left,black!60,inner sep=2pt] at (0,1.450) {50};
\draw[black!10,line width=0.3pt] (0,2.175) -- (4.45,2.175); \node[left,black!60,inner sep=2pt] at (0,2.175) {75};
\draw[black!10,line width=0.3pt] (0,2.900) -- (4.45,2.900); \node[left,black!60,inner sep=2pt] at (0,2.900) {100};
\draw[black!35,line width=0.4pt] (0,0) -- (4.45,0); \node[anchor=south west,inner sep=0pt,font=\sffamily\bfseries\footnotesize] at (0,3.04) {a\quad Four shortest blueprint texts};
\node[below,black!60,inner sep=2pt] at (0.000,0) {1};
\node[below,black!60,inner sep=2pt] at (1.065,0) {10};
\node[below,black!60,inner sep=2pt] at (2.249,0) {20};
\node[below,black!60,inner sep=2pt] at (3.432,0) {30};
\node[below,black!60,inner sep=2pt] at (4.261,0) {37};
\node[below,black!70] at (2.225,-0.26) {Round};
\draw[size2,line width=1.1pt,line join=round,line cap=round] plot coordinates {(0.000,1.450) (0.118,1.651) (0.237,1.772) (0.355,1.893) (0.473,1.893) (0.592,2.094) (0.710,2.094) (0.828,2.054) (0.947,2.014) (1.065,2.054) (1.184,2.135) (1.302,2.094) (1.420,1.933) (1.539,1.853) (1.657,1.853) (1.775,2.014) (1.894,2.014) (2.012,2.094) (2.130,2.014) (2.249,1.893) (2.367,1.933) (2.485,1.893) (2.604,2.135) (2.722,2.135) (2.840,2.376) (2.959,2.417) (3.077,2.376) (3.195,2.215) (3.314,2.014) (3.432,2.014) (3.551,2.054) (3.669,2.175) (3.787,2.175) (3.906,2.175) (4.024,2.256) (4.142,2.175) (4.261,2.175)};
\node[right,inner sep=1.5pt] at (4.261,2.175) {2};
\draw[size8,line width=1.1pt,line join=round,line cap=round] plot coordinates {(0.000,0.876) (0.118,0.997) (0.237,1.168) (0.355,1.208) (0.473,1.098) (0.592,0.947) (0.710,0.715) (0.828,0.624) (0.947,0.544) (1.065,0.584) (1.184,0.594) (1.302,0.574) (1.420,0.564) (1.539,0.453) (1.657,0.493) (1.775,0.453) (1.894,0.423) (2.012,0.413) (2.130,0.463) (2.249,0.554) (2.367,0.453) (2.485,0.403) (2.604,0.413) (2.722,0.514) (2.840,0.544) (2.959,0.564) (3.077,0.493) (3.195,0.493) (3.314,0.463) (3.432,0.473) (3.551,0.493) (3.669,0.453) (3.787,0.493) (3.906,0.403) (4.024,0.433) (4.142,0.473) (4.261,0.544)};
\node[right,inner sep=1.5pt] at (4.261,0.544) {8};
\draw[size4,line width=1.1pt,line join=round,line cap=round] plot coordinates {(0.000,1.510) (0.118,1.672) (0.237,2.074) (0.355,2.115) (0.473,2.235) (0.592,2.316) (0.710,2.397) (0.828,2.376) (0.947,2.376) (1.065,2.397) (1.184,2.356) (1.302,2.256) (1.420,2.215) (1.539,2.155) (1.657,2.115) (1.775,2.074) (1.894,2.195) (2.012,2.094) (2.130,2.135) (2.249,2.195) (2.367,2.336) (2.485,2.276) (2.604,2.034) (2.722,1.974) (2.840,1.974) (2.959,2.094) (3.077,2.115) (3.195,1.953) (3.314,1.792) (3.432,1.752) (3.551,1.812) (3.669,1.913) (3.787,1.974) (3.906,1.974) (4.024,1.853) (4.142,1.833) (4.261,1.843)};
\node[right,inner sep=1.5pt] at (4.261,1.843) {4};
\end{scope}
\begin{scope}[xshift=5.35cm]
\draw[black!10,line width=0.3pt] (0,0.000) -- (4.45,0.000); \node[left,black!60,inner sep=2pt] at (0,0.000) {0};
\draw[black!10,line width=0.3pt] (0,0.725) -- (4.45,0.725); \node[left,black!60,inner sep=2pt] at (0,0.725) {25};
\draw[black!10,line width=0.3pt] (0,1.450) -- (4.45,1.450); \node[left,black!60,inner sep=2pt] at (0,1.450) {50};
\draw[black!10,line width=0.3pt] (0,2.175) -- (4.45,2.175); \node[left,black!60,inner sep=2pt] at (0,2.175) {75};
\draw[black!10,line width=0.3pt] (0,2.900) -- (4.45,2.900); \node[left,black!60,inner sep=2pt] at (0,2.900) {100};
\draw[black!35,line width=0.4pt] (0,0) -- (4.45,0); \node[anchor=south west,inner sep=0pt,font=\sffamily\bfseries\footnotesize] at (0,3.04) {b\quad Other 67 blueprints};
\node[below,black!60,inner sep=2pt] at (0.000,0) {1};
\node[below,black!60,inner sep=2pt] at (1.065,0) {10};
\node[below,black!60,inner sep=2pt] at (2.249,0) {20};
\node[below,black!60,inner sep=2pt] at (3.432,0) {30};
\node[below,black!60,inner sep=2pt] at (4.261,0) {37};
\node[below,black!70] at (2.225,-0.26) {Round};
\draw[size2,line width=1.1pt,line join=round,line cap=round] plot coordinates {(0.000,1.270) (0.118,1.450) (0.237,1.772) (0.355,1.933) (0.473,2.020) (0.592,2.082) (0.710,2.121) (0.828,2.147) (0.947,2.147) (1.065,2.152) (1.184,2.179) (1.302,2.200) (1.420,2.215) (1.539,2.181) (1.657,2.133) (1.775,2.121) (1.894,2.106) (2.012,2.157) (2.130,2.152) (2.249,2.157) (2.367,2.109) (2.485,2.094) (2.604,2.087) (2.722,2.042) (2.840,2.008) (2.959,2.005) (3.077,2.058) (3.195,2.078) (3.314,2.104) (3.432,2.106) (3.551,2.090) (3.669,2.054) (3.787,2.068) (3.906,2.073) (4.024,2.061) (4.142,1.998) (4.261,1.980)};
\node[right,inner sep=1.5pt] at (4.261,1.980) {2};
\draw[size8,line width=1.1pt,line join=round,line cap=round] plot coordinates {(0.000,0.518) (0.118,0.572) (0.237,0.640) (0.355,0.624) (0.473,0.572) (0.592,0.535) (0.710,0.518) (0.828,0.536) (0.947,0.545) (1.065,0.595) (1.184,0.599) (1.302,0.605) (1.420,0.575) (1.539,0.552) (1.657,0.535) (1.775,0.546) (1.894,0.546) (2.012,0.546) (2.130,0.513) (2.249,0.523) (2.367,0.522) (2.485,0.525) (2.604,0.509) (2.722,0.491) (2.840,0.501) (2.959,0.509) (3.077,0.507) (3.195,0.500) (3.314,0.500) (3.432,0.488) (3.551,0.467) (3.669,0.463) (3.787,0.494) (3.906,0.515) (4.024,0.516) (4.142,0.508) (4.261,0.515)};
\node[right,inner sep=1.5pt] at (4.261,0.435) {8};
\draw[size4,line width=1.1pt,line join=round,line cap=round] plot coordinates {(0.000,1.044) (0.118,1.326) (0.237,1.770) (0.355,1.903) (0.473,1.778) (0.592,1.479) (0.710,1.225) (0.828,1.016) (0.947,0.951) (1.065,0.875) (1.184,0.861) (1.302,0.857) (1.420,0.867) (1.539,0.830) (1.657,0.795) (1.775,0.733) (1.894,0.729) (2.012,0.714) (2.130,0.705) (2.249,0.694) (2.367,0.689) (2.485,0.713) (2.604,0.718) (2.722,0.678) (2.840,0.675) (2.959,0.662) (3.077,0.691) (3.195,0.687) (3.314,0.688) (3.432,0.689) (3.551,0.696) (3.669,0.703) (3.787,0.693) (3.906,0.664) (4.024,0.641) (4.142,0.610) (4.261,0.595)};
\node[right,inner sep=1.5pt] at (4.261,0.675) {4};
\end{scope}
\begin{scope}[xshift=10.7cm]
\draw[black!10,line width=0.3pt] (0,0.000) -- (4.45,0.000); \node[left,black!60,inner sep=2pt] at (0,0.000) {0};
\draw[black!10,line width=0.3pt] (0,0.725) -- (4.45,0.725); \node[left,black!60,inner sep=2pt] at (0,0.725) {25};
\draw[black!10,line width=0.3pt] (0,1.450) -- (4.45,1.450); \node[left,black!60,inner sep=2pt] at (0,1.450) {50};
\draw[black!10,line width=0.3pt] (0,2.175) -- (4.45,2.175); \node[left,black!60,inner sep=2pt] at (0,2.175) {75};
\draw[black!10,line width=0.3pt] (0,2.900) -- (4.45,2.900); \node[left,black!60,inner sep=2pt] at (0,2.900) {100};
\draw[black!35,line width=0.4pt] (0,0) -- (4.45,0); \node[anchor=south west,inner sep=0pt,font=\sffamily\bfseries\footnotesize] at (0,3.04) {c\quad Each blueprint after round 6};
\node[below,black!60,inner sep=2pt] at (0.445,0) {12};
\node[below,black!60,inner sep=2pt] at (1.335,0) {14};
\node[below,black!60,inner sep=2pt] at (2.225,0) {16};
\node[below,black!60,inner sep=2pt] at (3.115,0) {18};
\node[below,black!60,inner sep=2pt] at (4.005,0) {20};
\node[below,black!70] at (2.225,-0.26) {First prompt length in thousand tokens};
\draw[black!55,line width=0.6pt,dash pattern=on 3pt off 2pt] (1.113,0) -- (1.113,2.9); \node[right,black!60,inner sep=2pt] at (1.113,1.508) {13.5 thousand};
\foreach \x/\y in {0.33/1.64,0.53/2.45,0.60/1.97,0.90/2.14,1.32/2.57,1.64/2.12,1.71/1.91,2.16/1.85,2.20/2.73,2.30/2.54,2.32/2.29,2.32/2.19,2.44/1.74,2.52/2.39,2.56/2.24,2.97/2.57,3.04/2.44,3.23/2.15,3.25/2.21,3.28/1.35,3.47/1.82,3.48/2.39,3.66/1.93,3.66/2.51,3.68/2.23,3.71/1.84,3.78/2.45,3.79/2.22,3.80/1.98,4.03/2.58,4.04/2.66,4.06/1.54,4.08/1.01,4.08/2.08,4.08/1.03,4.08/2.23,4.08/2.22,4.08/2.03,4.09/1.99,4.09/2.61,4.09/0.64,4.09/2.62,4.09/1.02,4.09/2.47,4.09/2.29,4.09/2.17,4.09/2.53,4.09/2.01,4.09/2.64,4.09/2.13,4.09/1.82,4.09/2.52,4.09/1.52,4.09/1.91,4.10/0.56,4.10/2.09,4.10/1.98,4.10/2.30,4.10/2.47,4.10/1.11,4.10/2.00,4.10/1.76,4.10/2.18,4.10/2.09,4.10/1.02,4.10/2.13,4.11/1.13,4.11/2.07,4.11/2.02,4.11/1.25,4.12/1.98} \fill[size2,draw=white,line width=0.2pt] (\x,\y) circle (1.35pt);
\foreach \x/\y in {0.33/0.43,0.53/0.43,0.60/0.42,0.90/0.56,1.32/0.43,1.64/0.56,1.71/0.37,2.16/0.28,2.20/0.43,2.30/0.50,2.32/0.50,2.32/0.51,2.44/0.41,2.52/0.50,2.56/0.41,2.97/0.52,3.04/0.41,3.23/0.46,3.25/0.48,3.28/0.49,3.47/0.37,3.48/0.37,3.66/0.49,3.66/0.37,3.68/0.53,3.71/0.44,3.78/0.46,3.79/0.33,3.80/0.54,4.03/0.49,4.04/0.56,4.06/0.51,4.08/0.37,4.08/0.43,4.08/0.49,4.08/0.67,4.08/0.50,4.08/0.47,4.09/0.79,4.09/0.31,4.09/0.17,4.09/0.59,4.09/0.39,4.09/0.64,4.09/0.45,4.09/0.45,4.09/0.44,4.09/0.55,4.09/0.42,4.09/0.33,4.09/0.56,4.09/0.46,4.09/0.41,4.09/0.52,4.10/0.27,4.10/0.43,4.10/0.46,4.10/0.47,4.10/0.47,4.10/0.47,4.10/0.47,4.10/0.38,4.10/0.47,4.10/0.51,4.10/0.45,4.10/0.47,4.11/0.52,4.11/0.38,4.11/0.53,4.11/0.33,4.12/0.48} \fill[size8,draw=white,line width=0.2pt] (\x,\y) +(-1.6pt,0) -- +(0,1.6pt) -- +(1.6pt,0) -- +(0,-1.6pt) -- cycle;
\foreach \x/\y in {0.33/2.05,0.53/1.88,0.60/1.12,0.90/1.78,1.32/0.76,1.64/0.81,1.71/0.61,2.16/0.34,2.20/0.62,2.30/0.85,2.32/0.81,2.32/0.73,2.44/0.59,2.52/0.56,2.56/0.72,2.97/0.81,3.04/0.67,3.23/0.68,3.25/0.64,3.28/0.58,3.47/0.55,3.48/0.69,3.66/0.68,3.66/0.67,3.68/0.52,3.71/0.58,3.78/0.56,3.79/0.61,3.80/0.55,4.03/0.96,4.04/0.62,4.06/0.59,4.08/0.53,4.08/0.50,4.08/0.54,4.08/0.59,4.08/0.55,4.08/0.72,4.09/1.09,4.09/0.88,4.09/0.31,4.09/0.90,4.09/0.51,4.09/0.75,4.09/0.73,4.09/0.96,4.09/0.75,4.09/0.67,4.09/1.43,4.09/0.58,4.09/0.84,4.09/0.71,4.09/0.47,4.09/0.51,4.10/0.39,4.10/0.63,4.10/0.71,4.10/0.72,4.10/0.57,4.10/0.56,4.10/0.69,4.10/0.61,4.10/0.57,4.10/0.64,4.10/0.59,4.10/0.62,4.11/0.71,4.11/0.47,4.11/0.86,4.11/0.52,4.12/0.80} \fill[size4,draw=white,line width=0.2pt] (\x,\y) +(-1.2pt,-1.2pt) rectangle +(1.2pt,1.2pt);
\end{scope}
\node[rotate=90,black!70,align=center] at (-0.82,1.45) {Action slots that add a\\[-1pt]confirmed block (\%)};
\begin{scope}[shift={(4.9,-0.95)}]
\fill[size2] (0,0) circle (1.6pt) node[right,black] {two builders}; \fill[size4] (2.3,0) +(-1.5pt,-1.5pt) rectangle +(1.5pt,1.5pt); \node[right] at (2.3,0) {four builders}; \fill[size8] (4.6,0) +(-1.9pt,0) -- +(0,1.9pt) -- +(1.9pt,0) -- +(0,-1.9pt) -- cycle; \node[right] at (4.6,0) {eight builders};
\end{scope}
\end{tikzpicture}
\caption{Progress per action and the room for live state. The vertical axis gives the share of action slots that add a confirmed block at matched rounds. Panel~(a) averages the four blueprints whose text is shortest, and panel~(b) averages the other 67. Both panels use a three-round moving average and stop at round 37, which every run reaches. Panel~(c) shows each blueprint after round 6 against the length of its first two-builder prompt, which the blueprint text determines before any action.}
\label{fig:context}
\end{figure}
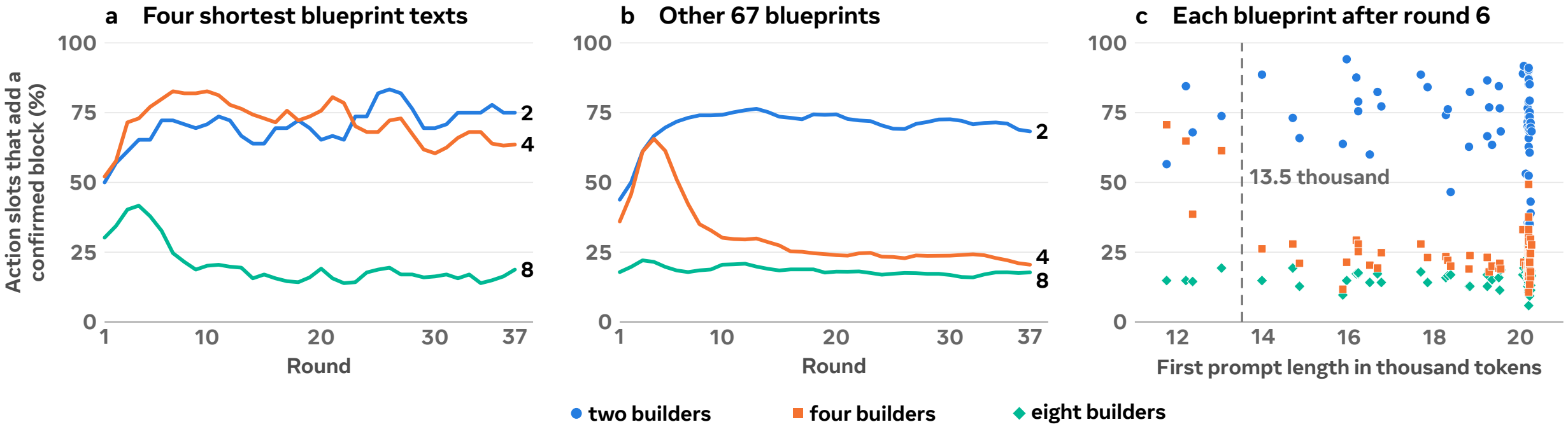

At matched rounds, eight builders attempt placements at more visible target positions. A surface block can raise VHR even when the blocks behind it are missing. On task~419, eight builders fill separate areas and confirm twice as many blocks as four. On task~403, four builders share placement confirmations and avoid retries, while eight lack this feedback and repeat work (Appendix~\ref{app:scaling-cases}). Four builders retain more feedback when the blueprint text is short (Figure~\ref{fig:context} and Table~\ref{tab:context}). At equal action counts, four builders request the right material at 31.54 distinct target positions per 100 slots, compared with 20.07 for eight (Appendix~\ref{app:scaling}). The larger team thus covers more of the surface despite reaching fewer new targets per action.

\begin{table}[!htb]
\centering
\caption{Mean scores (\%) across three models. Each entry covers 12 runs for the four shortest blueprint texts (initial two-builder prompts below 13{,}500 tokens) or 201 runs for the remaining 67.}
\label{tab:context}
\small
\renewcommand{\arraystretch}{1.47}
\setlength{\tabcolsep}{4pt}
\newcommand{\teamresult}[2]{\makebox[2.65em][r]{#1}\hspace{.35em}\makebox[3.1em][c]{\footnotesize\color{black!68}$(#2)$}}
\begin{tabular*}{\linewidth}{@{\extracolsep{\fill}}llccccc@{}}
\toprule
& & \multicolumn{3}{c}{Matched rounds} & \multicolumn{2}{c}{Two-hour limit} \\
\cmidrule(lr){3-5}\cmidrule(l){6-7}
Blueprint texts & Metric & 2 builders & 4 builders & 8 builders & 4 builders & 8 builders \\
\midrule
\multirow{2}{*}{4 shortest} & BHR\,$\uparrow$ & 6.15 & \teamresult{10.09}{+3.94} & \teamresult{5.34}{-4.75} & 4.00 & \teamresult{1.62}{-2.38} \\
& VHR\,$\uparrow$ & 5.27 & \teamresult{9.14}{+3.87} & \teamresult{9.07}{-0.07} & 5.20 & \teamresult{3.04}{-2.16} \\
\midrule
\multirow{2}{*}{Other 67} & BHR\,$\uparrow$ & 2.99 & \teamresult{2.02}{-0.97} & \teamresult{2.44}{+0.42} & 0.78 & \teamresult{0.64}{-0.14} \\
& VHR\,$\uparrow$ & 3.85 & \teamresult{3.86}{0.00} & \teamresult{4.32}{+0.46} & 2.05 & \teamresult{1.81}{-0.24} \\
\bottomrule
\end{tabular*}
\par\medskip
\begin{minipage}{\linewidth}
\footnotesize
Parentheses show the gain or loss in percentage points when the team size doubles, computed before rounding.
\end{minipage}
\end{table}

\FloatBarrier

\section{Conclusion}
MAS-World reveals a trade-off between working in parallel and responding to feedback. Larger teams can cover more of a structure when builders work on separate areas and know which placements succeeded. Under a fixed time limit, waiting for teammates leaves fewer opportunities to correct mistakes. Future studies could hold action and inference budgets fixed while testing whether a shared record of verified placements helps builders avoid duplicate work.

\FloatBarrier
\appendix
\clearpage
\addtocontents{toc}{\protect\mwStartAppendices}
\begingroup
\makeatletter
\def\mwStartAppendices{\c@tocdepth=2\relax}
\c@tocdepth=-1\relax
\hypersetup{linktoc=all,linkcolor=mwaccent}
\let\mwContentsLine\contentsline
\renewcommand*{\contentsline}[4]{\ifnum\c@tocdepth>\z@
    \mwContentsLine{#1}{#2}{#3}{mw.#4}\fi}
\pdfbookmark[0]{Supplementary Material Contents}{mw-supp-contents}
\section*{Supplementary Material Contents}
\setlength{\parskip}{0pt}
\setlength{\parindent}{0pt}
\setlength{\parfillskip}{0pt plus 1fil}
\renewcommand*{\l@section}[2]{\ifnum\c@tocdepth>\z@
    \vskip 8pt
    {\large\setlength{\@tempdima}{2.5em}\noindent #1\nobreak\hfill\nobreak\makebox[2.5em][r]{#2}\par}\fi}
\renewcommand*{\l@subsection}[2]{\ifnum\c@tocdepth>\@ne
    \vskip 2.5pt
    \@dottedtocline{2}{2.1em}{3.6em}{#1}{#2}\fi}
\@starttoc{toc}
\makeatother
\endgroup
\clearpage
\makeatletter
\let\mwSectionNumber\@seccntformat
\renewcommand*{\@seccntformat}[1]{\raisebox{\baselineskip}[0pt][0pt]{\hypertarget{mw.\@currentHref}{}}\mwSectionNumber{#1}}
\makeatother

\section{Dataset Details}\label{app:datasheet}
We extract the 120 training patches from Minecraft structure files (Appendix~\ref{app:training}) and instantiate the 71 test tasks as complete builds. To compare shapes across sites, we remove air, water, and lava, subtract the minimum coordinate on each axis, and sort the remaining records by position, block name, and orientation. We preserve repeated records. This gives 119 distinct training targets and 71 distinct test targets. No complete target occurs in both sets. Smaller components can still recur within a larger structure. For the test set, we select 71 large structures, entries 398--468 in the zero-based catalog shown in Figure~\ref{fig:runtime_evaluation}A. The catalog orders structures by the number of records before filtering. The 71 structures contain 354{,}860 records. The checker excludes 17{,}913 air, 2{,}400 water, and 197 lava records, leaving 334{,}350 scored positions. Of these, 7{,}874 also require a specific facing direction or axis.

The 100 construction targets evaluated in VillagerBench and the standard Minecraft configurations of MultiAgentBench correspond to entries 0--99~\citep{villageragent,multiagentbench}. We count each target once and apply the same exclusions. The median target in those evaluations has 33.5 scored positions, two block types, and three occupied layers. The corresponding medians in MAS-World are 3{,}597 positions, 41 types, and 20 layers. For each run, we measure the interaction horizon by counting completed rounds in the execution trace. The 100 tasks with supervised demonstrations and the full pool of 120 tasks used for RL cover the same 14 block types. All 14 appear among the 477 block types in the test set. For each test blueprint we divide the number of positions requiring any of the other 463 types by its total number of scored positions. This fraction ranges from 55.44\% to 100\%. Eleven blueprints share no target materials with the training pool. The mean across blueprints is 91.65\% and falls to 90.73\% when we exclude the 16 flagged blueprints (Appendix~\ref{app:validity}). These counts describe target materials. A model may have encountered other blocks during pretraining or through game feedback.

We reconstructed the public goals for 107 archived episodes covering all 71 test blueprints. For each episode we applied its recorded translation to the source requirements, sorted them by block name, orientation, and coordinates, and recomputed the goal digest. All 107 matched the archived digests. This check concerns the complete goal available to the controller. A single prompt may contain only part of it. We preserve the original indices and budgets when versioning corrections to a target.

\section{Record Schema}\label{app:schema}
Each JSONL task links the source blueprint to a \texttt{task\_id}, source index \texttt{task\_idx}, split, public goal, builder roles, tools, and checker entry point. The blueprint contains its dimensions and a list of blocks. Each block specifies a position, a name, and an orientation code. The code \texttt{A} leaves orientation unconstrained. Cardinal directions specify facing, and axis labels specify the alignment of applicable blocks. The veRL conversion stores the chat prompt, source, task type, and reward metadata alongside the task identifiers in \texttt{extra\_info} and the serialized environment inputs in \texttt{env\_kwargs}. We compare the converted task contents against the source record. Because the controller may select a goal page or shorten the history, the trace also preserves the input actually sent to the model. Each attempt links a task version to its starting world, seed, budget, controller, and model or adapter. We join the rendered inputs, raw responses, parsed actions, and tool results by attempt and round. Checker events retain their own timestamps. A restart creates a new attempt, which prevents us from combining a partial trace from one world with the score from another. We redact credentials from logs before publication.

\section{Task Difficulty Statistics}\label{app:difficulty}
\noindent\textbf{Scale and budget.} The 71 test blueprints contain 1{,}766 to 31{,}626 scored records (median 3{,}597, mean 4{,}709.15). They span 7 to 49 occupied layers and use 5 to 82 distinct block names per blueprint. Under Eq.~\eqref{eq:budget}, the total round allowance is 340{,}096 (median 3{,}680, mean 4{,}790.08). All 142 zero-shot joint evaluations reach the two-hour limit. The 7B and 32B controllers use 7.87\% and 4.37\% of their respective total allowances. Although 7B completes more rounds on every task, it leads on BHR on 12 tasks, ties on 43 at full precision, and trails on 16.

\noindent\textbf{Five-view check.} We run the native scoring functions on two in-memory grids per blueprint. The first contains every required block state and air elsewhere. For the second, we keep the minimum and maximum $x$ at each occupied $(y,z)$, the minimum and maximum $z$ at each occupied $(x,y)$, and the maximum $y$ at each occupied $(x,z)$. We take the union of these positions, preserve their target states, and fill the rest with air. This preserves the first occupied position on every target ray. All 71 complete grids attain both maxima. On the reduced grids, VHR remains 100\% and BHR ranges from 20.51\% to 72.77\%, averaging 44.96\% across blueprints. Pooling positions gives a different quantity, $132{,}737/334{,}350=39.70\%$, because larger structures receive more weight. Excluding the 16 flagged blueprints gives a mean BHR of 46.75\% on the remaining 55. These grids test the geometry of Eq.~\eqref{eq:vhr}. They assume the specified states can exist without simulating gravity, support, or a construction policy.

\section{Checkpoint Details}\label{app:training}
We extract patches from the lowest layer of 55 Minecraft Java Edition 1.19.2 structure files. A breadth-first search visits the four horizontal neighbors of each block, retaining adjacent blocks of the same material with no orientation constraint. Each patch fits within a $6\times6$ footprint. We keep three initial tasks and select 39 additional patches at each of three sizes (4, 8, and 12 blocks), cycling through source structures. We translate selected patches to a training site without changing their relative positions. The 120 task IDs cover 14 materials and 119 distinct patterns up to translation. Two IDs describe the same four-block pattern. We keep both IDs to match the training run. A scripted teacher uses the public goal and game feedback to choose actions for two builders. We require an initially incomplete build, native success, and final BHR and VHR of one. We filter invalid or failed decisions and keep tasks with at least two qualifying episodes. For patches of 2, 4, 8, and 12 blocks, respectively, 1 of 1, 38 of 40, 34 of 40, and 27 of 39 task IDs meet this rule. Each retained task contributes one complete validation episode. Its other episodes supply the 2{,}586 SFT training examples. The 100 retained task IDs correspond to 99 distinct targets up to translation. Holding out episodes measures action prediction on familiar targets. We assess transfer separately on the 71 test blueprints.

\begin{figure}[!htb]
\centering
\includegraphics[width=.329\linewidth]{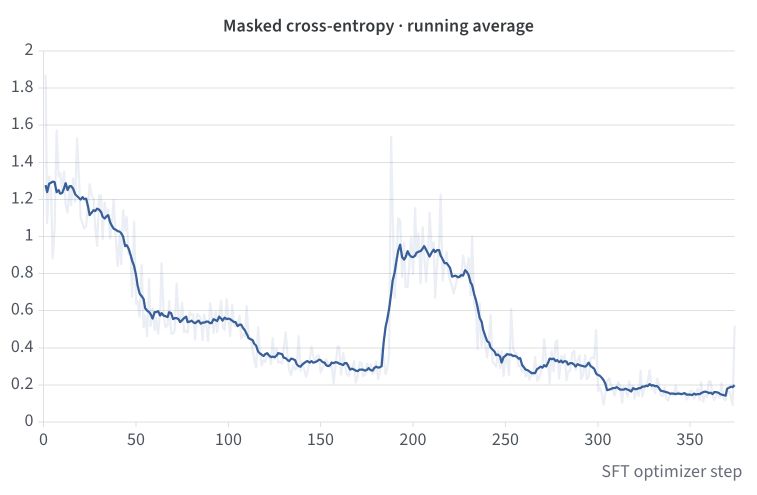}\hfill
\includegraphics[width=.329\linewidth]{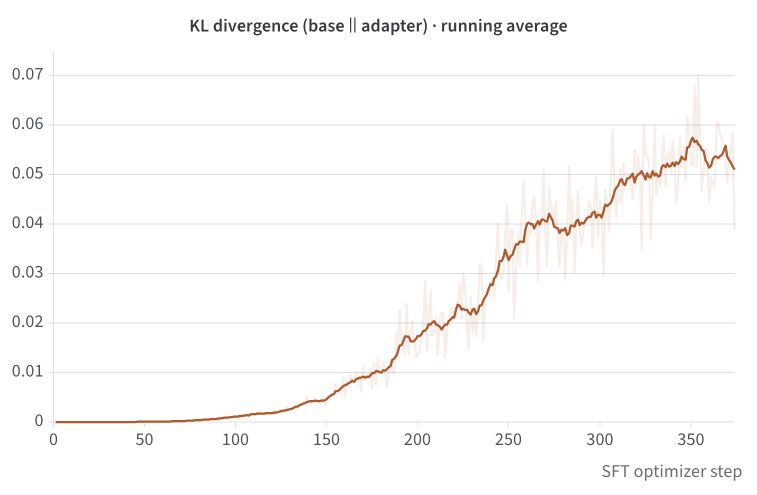}\hfill
\includegraphics[width=.329\linewidth]{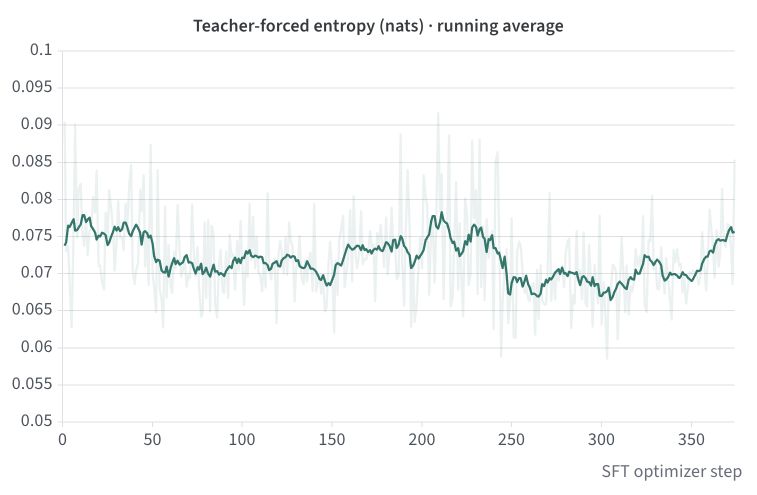}
\caption{Cross-entropy, KL divergence, and token entropy in SFT epochs 1 and 2. Cross-entropy spikes at step 188 as training returns to small patches. Light lines show batch values and dark lines show W\&B running averages (setting 10).}
\label{fig:sft-dynamics}
\end{figure}

For supervised fine-tuning, we train a Qwen2.5-7B-Instruct adapter in order of increasing patch size, replaying examples from smaller patches. We weight each example inversely to the number of training examples for its task. The loss combines cross-entropy on the supervised tokens with a KL penalty from the base distribution to the adapted distribution (coefficient 0.1). We select the epoch with the lowest held-out negative log-likelihood over four epochs (748 optimizer steps). Figure~\ref{fig:sft-dynamics} shows a closer fit to the demonstrations in epoch two as mean cross-entropy falls from 0.618 to 0.407. Predictions diverge from the base model (mean KL rises from 0.0025 to 0.0384) with little change in uncertainty under teacher forcing (mean token entropy of 0.0727 and 0.0714 nats).

For reinforcement learning, we apply group relative policy optimization (GRPO) \citep{deepseekmath} to the selected adapter. We sample from the 120 tasks in order of increasing size, shuffling within each size. For each sampled task we request a group of four rollouts of up to 128 rounds each. A valid rollout earns a completion indicator plus $0.2$ times the change in BHR from its initial state. An action rejection that ends a rollout gives a training reward of $-1$. We update only if at least two rollouts are valid and at least one valid rollout has a positive return. The standard deviation of rewards must reach 0.01 both among the valid rollouts and across the full group. We skip groups with all-zero rewards, even though first-visit coverage can distinguish their rollouts~\citep{covgpo}. We sampled 100 groups and made 11 optimizer updates. A group counts one sampling event on a task, irrespective of whether the group leads to an update.

For evaluation, we verify that both controllers load the same frozen adapter. Both decode greedily with up to 8{,}192 input tokens and 512 output tokens per call. The joint controller returns both actions in one response. The independent controller uses separate histories and delivers messages in the following round. It makes one call per builder, changing both the information available in each call and the format of the response. We join each terminal score to the completed environment transitions for the same blueprint and attempt. A rejected response still counts toward the horizon if the environment advances and returns feedback. The zero-shot evaluator assigns seed $1042+i$ at zero-based test index $i$. We reconstruct this field from the fixed evaluation order where it is absent from the episode summary.

\begin{figure}[!htb]
\centering
\includegraphics[width=\linewidth]{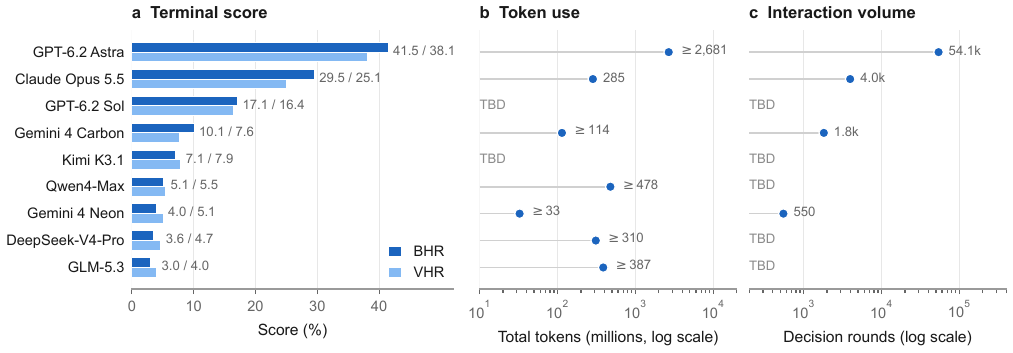}
\caption{Earlier two-builder API campaigns. Panel~(a) shows the scores reported at the time of collection. Panels~(b) and~(c) use logarithmic axes for campaign tokens and rounds, including retries. A lower bound is marked by $\geq$, and TBD indicates an unrecorded total in this snapshot.}
\label{fig:api-cost}
\end{figure}

\noindent\textbf{Scored episodes and campaign totals.}\label{app:campaign-archive}
Figure~\ref{fig:api-cost} preserves an earlier summary of nine API systems, including Claude Opus 5.5, for which only aggregate figures were available for this analysis. The Astra campaign contains 54{,}093 rounds, of which 41{,}119 belong to scored episodes (Appendix~\ref{app:astra-attribution}). We use only scored episodes to calculate mean rounds. For GPT-6.2 Sol, the two-builder means in Table~\ref{tab:main} and the attribution analysis in Section~\ref{sec:sol-attribution} use the same two-hour runs with terminal scores. We keep these runs separate from the comparison with Astra.

\FloatBarrier

\section{Attribution Analysis of the Open-Source Models}\label{app:open-attribution}
We analyze the full traces of 355 two-builder runs of Qwen2.5-Instruct, which cover the 71 test blueprints in five configurations and contain 99{,}856 rounds. Four configurations use joint control, where one call selects the actions of both builders. The fifth runs the checkpoint after GRPO under independent control, where each builder decides in its own call and can message its teammate. The four joint configurations give the MAS scores of Qwen2.5 in Table~\ref{tab:main}. Table~\ref{tab:open-diagnostics} reports their scores and diagnostics. The configurations stall at different steps, and most of their slots are lost before a block is placed. Part of each final score was present before the first action. The shared baseline in Table~\ref{tab:open-diagnostics} corresponds to 153 matched blocks, and the first checker sample of the API runs in Section~\ref{sec:scaling} records the same number on each of the 71 blueprints. The API harness then clears the site, since the next sample is zero on both scores in 226 of the 238 runs with a recorded series, whereas the local traces keep the terrain until the final check. The baseline accounts for 52\% to 75\% of the BHR and 89\% to 95\% of the VHR in the table. We therefore measure construction by confirmed blocks, which are target positions where a tool result reports a new placement of the correct material. The 355 runs confirm 196 blocks in total, and 327 runs confirm none.

\begin{table}[!htb]
\centering
\caption{Two-builder runs of Qwen2.5-Instruct on the 71 test blueprints. Rounds, BHR, and VHR are means per run. The next three columns give the percentages of outputs that the harness rejects, of movement and placement requests that put a height into $x$, and of failed requests that the same builder proposes again. Identical is the percentage of rounds in which both builders request the same action. Distinct is the median number of different actions per builder, and Confirmed counts the new target blocks that tool results report over all 71 runs. The last row averages the lowest final score among the five configurations on each blueprint.}
\label{tab:open-diagnostics}
\footnotesize
\setlength{\tabcolsep}{2.5pt}
\renewcommand{\arraystretch}{1.1}
\begin{tabular*}{\linewidth}{@{\extracolsep{\fill}}lrrrrrrrrr@{}}
\toprule
Configuration & Rounds & BHR & VHR & Rejected & Height in $x$ & Repeated & Identical & Distinct & Confirmed \\
\midrule
7B zero-shot & 377.0 & 0.0668 & 1.0268 & 29.5 & 25.7 & 75.2 & 10.5 & 15 & 20 \\
32B zero-shot & 209.2 & 0.0826 & 1.0333 & 2.5 & 6.1 & 76.6 & 26.9 & 3 & 1 \\
7B SFT & 167.6 & 0.0731 & 1.0572 & 61.3 & 40.7 & 53.2 & 21.8 & 10 & 70 \\
7B SFT + GRPO & 308.7 & 0.0784 & 1.0421 & 56.9 & 24.6 & 59.2 & 15.8 & 13 & 97 \\
7B SFT + GRPO, independent & 343.9 & 0.0574 & 0.9962 & 0.3 & 64.6 & 89.8 & 92.9 & 4.5 & 8 \\
\midrule
Shared baseline & & 0.0429 & 0.9433 & & & & & & \\
\bottomrule
\end{tabular*}
\end{table}

\noindent\textbf{Misread coordinates.}
The 7B model often writes the height of a block into the $x$ argument. The prompt gives an isolated block as $[x,y,z]$ and a contiguous row as $[y,z,x_{\mathrm{start}},x_{\mathrm{end}}]$, and a legend beside the blueprint states both orders. The model copies the first three numbers of a row as if they were $x$, $y$, and $z$. On task~400, the first row of the prompt is $[104,-6,-24,-16]$, and the two builders then address 1{,}119 of their 1{,}120 recorded actions to the position $(104,-6,-24)$, far outside the site. Across all tasks, 25\% to 65\% of the movement and placement requests of the 7B configurations put a height into $x$, compared with 6\% for 32B. The row encoding contributes to this error. On the 35 blueprints whose page opens with an encoded row, the share is 24 to 38 points higher for the four 7B configurations than on the 36 blueprints that open with a single block.

\noindent\textbf{Rejected and repeated requests.}
Under joint control, the harness rejects 29.5\% of the outputs of the zero-shot 7B model and 61.3\% after SFT. The prompt displays each stored plan with a read-only key named \texttt{updated\_turn}, while the output contract refuses this key. When the model copies the key into the plan of either builder, both builders lose their actions and observe instead. Removing this single key makes 79\% to 86\% of the jointly lost outputs valid across the three 7B checkpoints. Training offers no signal against the error, because none of the 3{,}540 SFT examples contains a plan update or this key. After SFT the model writes the key into 60\% of its plan updates, compared with 25\% before training. The 32B model never copies it and reads the blueprint more reliably, since 78\% of its movement requests name a target position, yet it rarely revises a failed plan. Moves to positions more than 28 blocks away succeed in only 0.1\% of cases, and 56\% of its movement requests exceed this distance. After a failed move, a builder proposes the same move again in 80\% of cases, so it issues a median of three different actions in a whole run. On task~426, both builders request the same two positions in all 242 rounds. The 7B checkpoints behave similarly at placement. When the tool reports a missing support and suggests placing dirt beside the position, they repeat the same request in 74\% to 89\% of cases. The additional rounds of the 7B model therefore mostly repeat earlier requests.

\noindent\textbf{Training and division of labor.}
Training is associated with more construction once builders start next to the site. On the 14 blueprints where both builders start within 16 blocks of the site in all five runs, confirmed blocks rise from 8 for the zero-shot 7B model to 47 after SFT and 77 after GRPO. The gain from zero-shot to GRPO averages 4.9 blocks per blueprint, while the final scores of the checkpoints in Table~\ref{tab:open-diagnostics} stay close. Independent control reduces the share of rejected outputs from 56.9\% to 0.3\%, but confirmed blocks also fall from 97 to 8. The released slots go to movement, where 89\% of requests fail and 87\% of the distant ones carry a height in $x$. Repairing the output format alone therefore moves the bottleneck to coordinate grounding. Although each builder now decides on its own, both request the same action in 93\% of rounds, compared with 10\% to 27\% under joint control. The two builders share the same weights, decode greedily, and see nearly the same input, so they act as copies of one another. Messages leave this symmetry in place. The builders send 3{,}269 messages, and 1{,}356 of them are the sentence ``Alice is moving to the construction site.'' In 98\% of the rounds that send a message, both builders still request the same action. The boxes below show one instance of each failure, with requests and quoted strings copied from the logs and the stored plans omitted.

\smallskip
\begin{trajbox}{taskcol}{Misread coordinates\hfill task 400, 7B SFT + GRPO, independent control}
\trajline{0}{Legend in the prompt\quad "xyz=[x,y,z]; x\_runs=[y,z,x\_start,x\_end], inclusive"}
\trajline{0}{First row in the prompt\quad \{"facing":"A","material":"basalt","x\_runs":[[104,-6,-24,-16],}
\trajline{0}{Round 1, Alice\quad \{"type":"placeBlock","item\_name":"basalt","x":104,"y":-6,"z":-24,"facing":"A"\}}
\trajline{1}{"cannot place the block at this position, no reference block can be found."}
\trajline{0}{Rounds 2 to 560, Alice and Bob\quad \{"type":"navigateTo","x":104,"y":-6,"z":-24\}}
\trajline{1}{"move failed, target position is too far away"}
\end{trajbox}
\begin{trajbox}{bobcol}{Rejected output\hfill task 456, 7B SFT + GRPO, joint control}
\trajline{0}{Round 11, Alice\quad \{"type":"place","item\_name":"dirt","x":-8,"y":104,"z":-2,"facing":"A"\}}
\trajline{1}{"cannot place the block at this position, no reference block can be found."}
\trajline{0}{Round 11, Bob\quad \{"type":"place","item\_name":"dirt","x":-9,"y":104,"z":7,"facing":"A"\}}
\trajline{1}{"can not place it now, the position is occupied by glass, do you need to mine it first?"}
\trajline{0}{Round 12\quad The same two requests, with "updated\_turn":11 added to both plans}
\trajline{1}{"\_working\_memory accepts objective, next\_checkpoint, role\_agreement and open\_issues"}
\trajline{1}{Both builders execute \{"type":"observe"\}}
\end{trajbox}
\begin{trajbox}{alicecol}{Repetition after failure\hfill task 426, 32B zero-shot, joint control}
\trajline{0}{Rounds 1 to 242, Alice\quad \{"type":"move","x":-36,"y":110,"z":-14\}}
\trajline{0}{Rounds 1 to 242, Bob\quad \{"type":"move","x":-36,"y":110,"z":-13\}}
\trajline{1}{"move failed, target position is too far away" in all 482 recorded results}
\end{trajbox}

\FloatBarrier

\section{Team-size comparisons and trace diagnostics}\label{app:scaling}
\noindent\textbf{Controllers and budgets.}
We match runs by model, blueprint (398--468), and seed (1042--1112, respectively). SAS has no messages. Under independent MAS control, each builder has its own history. With two builders, one proposes a spatial split and the other accepts or revises it. Four builders start in quadrants. Eight start in pairs within those quadrants and take alternate columns. Messages let builders revise assignments. Team size therefore changes both the initial division of labor and the allocation of inventory. In the 639 two-hour runs, Qwen4-Max uses \texttt{xhigh} and DeepSeek-V4-Pro (0813) uses \texttt{max} reasoning effort. GLM-5.3 uses \texttt{high} in SAS and \texttt{max} with four and eight builders. We retain the four- and eight-builder settings at matched rounds, disable time and inactivity limits, and score the final world. A separate six-hour two-builder run sets the round count for each pair. Serving conditions may differ. Two, four, and eight builders use 1{,}043.34, 1{,}865.18, and 3{,}775.05 million reference tokens, counting inputs and visible outputs but excluding hidden reasoning and retries. To compare action budgets with task size, we divide the $Kr$ slots in $r$ completed rounds by $|B_i|$ and average over pairs. Eight builders average 4.46 slots per 100 blocks in two hours and 20.09 at matched rounds. This measures the scope for direct placements. Pre-existing matches and indirect changes can also affect BHR.

\noindent\textbf{Coverage and block names.}
The matched-round study contains 639 scored runs, with two, four, and eight builders on each of the 213 model--blueprint pairs. We retain only runs with a valid final measurement and never join partial trajectories across attempts. Each pair receives equal weight. One seed per blueprint leaves variation across repeated executions unmeasured. Sixteen blueprints contain at least one target name absent from the standard Minecraft 1.19.2 block registry. This flag alone cannot establish whether a structure is attainable. Excluding these blueprints leaves 165 pairs across 55 blueprints. At matched rounds, the eight-minus-two difference is $-0.50$ points on BHR and $+0.47$ on VHR. The corresponding eight-minus-four differences are $+0.18$ and $+0.41$ points.

\noindent\textbf{Time per round under the two-hour deadline.}
We average recorded times over rounds within a run and then over all 213 pairs. Decision time spans the parallel model calls and the controller's processing of their outputs. Game execution covers tool dispatch and the return of world feedback. The sum increases from 285.14 seconds per round with four builders to 401.94 with eight, an increase of 116.80 seconds. This sum excludes setup and gaps between timed stages. The increase in decision time is 102.45 seconds. Within each round we record the mean and the maximum of the individual model call durations. The mean rises by 80.16 seconds. The gap between the maximum and the mean widens by 22.29 seconds. The mean difference between decision time and the maximum call duration is under 0.11 seconds at each team size. Serving conditions can affect both measurements. For Qwen4-Max, individual calls take 187.90 seconds longer on average, compared with 8.85 for DeepSeek-V4-Pro and 43.73 for GLM-5.3. These timings cannot isolate the effect of changing team size on model latency. In the two-hour traces, we count one request lacking integer coordinates as a placement attempt and omit it from the distinct coordinate count.

\noindent\textbf{Equal action counts.}
For $R$ reference rounds, we take the first $A=8\lfloor R/4\rfloor$ action slots of each trace. This is the largest multiple of eight within the $2R$ slots of the smallest team, giving each team $A/K$ whole rounds. We include invalid outputs. Since the cutoff is retrospective and may fall between checker samples, we compare requests at this point and scores only at the end of each run.

\begin{table}[!htbp]
\centering
\caption{\textbf{Action use at a common action count.} Each row pools all 213 pairs. Placement and movement are requests per 100 slots. Distinct counts each requested placement coordinate once per episode. Shared counts the subset targeted by more than one builder. Repeat is the percentage of placement requests at a coordinate already targeted in that episode.}
\label{tab:scaled-actions}
\small
\begin{tabular*}{\linewidth}{@{\extracolsep{\fill}}lrrrrrr@{}}
\toprule
Builders & Slots & Placement & Movement & Distinct & Shared & Repeat (\%) \\
\midrule
2 & 34{,}704 & 76.03 & 11.53 & 24{,}494 & 18 & 7.16 \\
4 & 34{,}704 & 53.48 & 19.46 & 11{,}565 & 199 & 37.68 \\
8 & 34{,}704 & 39.12 & 30.42 & 7{,}906 & 580 & 41.77 \\
\bottomrule
\end{tabular*}
\end{table}

We count \texttt{place} and \texttt{placeBlock} as placement requests and \texttt{move} and \texttt{navigateTo} as movement requests. Table~\ref{tab:scaled-actions} pools slots. Across 34{,}704 slots per team size, four and eight builders use 910.48 and 909.87 million reference tokens, respectively. The totals are close, but token counts vary by run and exclude hidden reasoning. Eight builders also see half as many rounds of feedback as four. For each run we count distinct target positions requested with the right material and divide by $A$. Averaging over pairs gives 67.36, 31.54, and 20.07 positions per 100 slots for two, four, and eight builders. This ordering holds for each model. Such requests can fail or specify the wrong orientation. Including off-target positions regardless of material, eight builders reach 10.95 fewer distinct positions per 100 slots than four. A position requested by several builders can reflect a handoff, a retry, or a conflict. Across full traces at matched rounds, two, four, and eight builders target 24{,}844, 20{,}393, and 25{,}290 distinct positions. We compute visible and hidden coverage separately as the fraction of each set requested. The small mean gain in BHR at matched rounds reflects 149 gains averaging 0.78 points, 62 losses averaging 1.44 points, and two ties when moving from four to eight builders. In two hours, eight builders request more placements than four (59.23 versus 54.44 per episode) at fewer distinct positions (33.44 versus 37.43). Qwen4-Max accounts for most of the difference, with 11.80 fewer positions per episode.

\subsection{Definitions and checks for the attribution analysis}\label{app:scaling-definitions}
\noindent\textbf{Confirmed blocks and message labels.}
We replay the tool results of each run and keep the last known material of every requested cell. A placement with a true status, a message that the block has already been placed, or a failure that names the occupying block updates the cell, and a read-back takes precedence when it is available. A successful mining action empties the cell. A target block remains confirmed as long as its cell holds the target material. Across the 1{,}065 runs, the final confirmed share predicts BHR with a slope of 0.97. We ignore orientation, so the share can slightly exceed BHR. We label a message when it names the coordinates of a block that the same builder placed successfully in the previous round. The label is \emph{failed} when the sentence with these coordinates reports a failure and no success. Reading 80 sampled messages with this label confirms 66 of them, while 13 only repeat the tool text and one reports a success. We detect statements of the correct rule in the same way. Reading samples of these statements confirms 38 of 45 with eight builders, 21 of 22 with four, and all 16 with two.

\noindent\textbf{Sources of the longer round.}
Table~\ref{tab:ladder} separates the extra time of eight builders. The first column merges the calls of two adjacent four-builder rounds, which changes only the number of calls that a team waits for. The second column replaces the output lengths with those of eight builders at the generation speed of four builders, and the third column then uses the observed speed. In the two-hour runs, Qwen4-Max generates 76.2 tokens per second with four builders and 49.7 with eight, whereas the two speeds are 88.6 and 86.7 in the matched-round runs. We therefore treat the slower service as a condition of that campaign.

\begin{table}[!htbp]
\centering
\captionsetup{justification=raggedright}
\caption{Extra seconds per round with eight builders compared with four. \mbox{The components add up to the total before rounding.}}
\label{tab:ladder}
\small
\setlength{\tabcolsep}{4pt}
\begin{tabular*}{\linewidth}{@{\extracolsep{\fill}}lrrrrr@{}}
\toprule
Model & More calls & Longer outputs & Slower service & Execution & Total \\
\midrule
\multicolumn{6}{@{}l}{\textit{Two-hour runs}} \\
Qwen4-Max & 33.7 & 13.4 & 154.4 & 12.0 & 213.5 \\
DeepSeek-V4-Pro & 40.1 & $-4.2$ & 9.9 & 13.5 & 59.3 \\
GLM-5.3 & 37.9 & 0.7 & 21.4 & 17.6 & 77.6 \\
\midrule
\multicolumn{6}{@{}l}{\textit{Matched-round runs}} \\
Qwen4-Max & 25.5 & 23.1 & 4.5 & 12.8 & 65.9 \\
DeepSeek-V4-Pro & 43.1 & $-12.5$ & $-1.4$ & 13.8 & 43.0 \\
GLM-5.3 & 31.1 & 3.5 & 9.7 & 16.8 & 61.1 \\
\bottomrule
\end{tabular*}
\end{table}

\noindent\textbf{Prompt length and live state.}
Prompts hold up to 32{,}768 reference tokens in teams of two and level off near 26{,}000 in larger teams. In teams of four, a read-back follows at least 98\% of placements when the next prompt has at most 25{,}000 reference tokens and about 2\% when it has between 25{,}500 and 27{,}000. The words of the builders agree with this pattern. After round 6, 44\% of the four-builder turns on the short blueprints cite a read-back or a map as evidence, compared with 6\% on the other blueprints. The share is 4\% with eight builders and 50\% with two. The short blueprints are tasks 399, 403, 404, and 410, whose first two-builder prompts have 11{,}739 to 13{,}024 tokens. The next shortest prompt has 13{,}960. Structure size does not explain their advantage, because 13 other blueprints with at most 2{,}300 target blocks reach a yield of only 21.5\% with four builders after round 6. A shared rule can replace part of the missing view. With GLM-5.3 on task~452, four builders agree that a true status means a placed block whatever the text says, and they copy this rule into their memory. Their yield stays between 48\% and 87\% in every phase after round 6 without a read-back. More generally, across the 201 four-builder runs outside the short blueprints, the share of turns that state the correct rule correlates with the yield at 0.46 by rank.

\subsection{Matched cases}\label{app:scaling-cases}
We select one matched-round pair of four and eight builders for each outcome in Table~\ref{tab:cases} by a fixed rule. The improving pair has the largest value of the smaller score gain. The degrading pair has the most negative value of the larger score change. The diverging pair has the largest value of the smaller of its BHR loss and VHR gain.

\begin{table}[!htbp]
\centering
\caption{Cases selected by rule from the 213 pairs. Each arrow leads from four to eight builders, and confirmed blocks are counted at the end of the run.}
\label{tab:cases}
\small
\setlength{\tabcolsep}{4pt}
\begin{tabular*}{\linewidth}{@{\extracolsep{\fill}}llrrrrr@{}}
\toprule
Outcome & Model & Task & Rounds & BHR & VHR & Confirmed blocks \\
\midrule
Improves & DeepSeek-V4-Pro & 419 & 85 & $2.64 \to 5.20$ & $9.49 \to 13.86$ & $62 \to 128$ \\
Degrades & Qwen4-Max & 403 & 85 & $13.25 \to 2.69$ & $10.16 \to 5.65$ & $262 \to 74$ \\
Diverges & Qwen4-Max & 410 & 91 & $11.23 \to 5.55$ & $7.85 \to 12.94$ & $249 \to 124$ \\
\bottomrule
\end{tabular*}
\end{table}

On task~419, neither team keeps the live view, and both spend about half of their slots on repeated placements. The eight builders nevertheless confirm twice as many blocks, because each of them fills a separate part of the lowest layer. On task~403, whose blueprint text is short, four builders keep the live view. In round 3, Dave reports that a read-back confirms dirt at $(-9,103,4)$ despite the message \texttt{can not place}, and tells the team to trust read-backs and never retry a matching cell. This team spends only 7\% of its slots on repeated placements. The eight builders lack the read-back. In round 5, Charlie attributes the message to empty hands, and the team starts to test ways of equipping a block. In round 14, Henry finds that the cell $(-9,103,5)$ is empty. In round 15, Eve places dirt there and receives the message \texttt{can not place}, but Henry then learns in the same round that the block has already been placed. Eve combines both results with a scan and concludes in round 17 that placement works despite the message. The rule does not last. In round 40, Charlie reports that the requirement to hold the block is confirmed, and Dave asks Bob to hand over a single block to test it. On task~410, four builders place 226 of their 249 confirmed blocks in the lowest layer. Eight builders end with half as many confirmed blocks but spread them over seven layers, so VHR rises by 5.09 points while BHR falls by 5.68.

\section{Construct Validity}\label{app:validity}
We check the source index, translated coordinates, and block requirements before interpreting a score. All 334{,}350 scored records in the test set occupy distinct positions within their respective blueprints. Across 16 blueprints, 3{,}454 records use names absent from the standard Minecraft 1.19.2 block registry. The running server may support additional names. We flag these blueprints, retain them in the main analysis, and repeat the team comparison without them in Appendix~\ref{app:scaling}. We also run the checker on two grids for each test blueprint. The complete grid should receive a score of one on both metrics. When we remove every block hidden from all five views, VHR should remain at one and BHR should equal the fraction of positions retained. Both predictions hold for all 71 blueprints. These checks establish how the metrics behave on specified block states. Demonstrating that builders can reach those states in the game requires a successful trajectory.

Builders working independently on separate areas can score well without coordinating. Stronger evidence comes from actions that change what a teammate can do. On task~426, Alice runs out of bricks, Bob adjusts their meeting point after her route stalls, and Alice confirms receipt of 64 bricks before returning to the wall (Appendix~\ref{app:traj-handover}). The transfer resolves a local shortage. Its effect on the final score remains unknown. To estimate the contribution of messages, one could enable or disable them while holding team size, initial assignments, inventories, total inference budget, and action slots fixed. Builders could still coordinate through changes to the world. Some blocks may already match at the start. Without untouched-world scores or reference builds under the same constraints, terminal agreement alone cannot establish how much progress builders made or whether a full solution was feasible~\citep{agentboard,betterbench}.
Table~\ref{tab:constructs} pairs each capability with the evidence needed to assess it and the competing explanation that a controlled comparison would have to rule out.

\begin{table}[!htb]
\centering
\caption{Interpreting MAS-World outcomes. Each row lists the evidence that a capability claim requires and the alternative explanation that a comparison must control, and no row reports an empirical finding.}
\label{tab:constructs}
\setlength{\tabcolsep}{4pt}
{\small\begin{tabularx}{\linewidth}{@{}>{\raggedright\arraybackslash}p{0.18\linewidth}>{\raggedright\arraybackslash}X>{\raggedright\arraybackslash}X@{}}
\toprule
Capability & Relevant evidence & Alternative explanation to control \\
\midrule
Long-horizon planning & Progress and recovery across dependent construction stages & Many decisions caused by repetition or slow execution \\
Grounded interaction & Action, observed state change, and subsequent policy response & Tool acceptance mistaken for successful execution \\
Collaboration & Matched-controller comparisons and coordinated work in traces & Extra model calls or extra physical action capacity \\
\bottomrule
\end{tabularx}}
\end{table}

\section{Attribution Categories}\label{app:attr-categories}
Table~\ref{tab:attribution} gives the evidence needed to assign each primary label. For example, a builder may repeatedly request a block it no longer holds. If an inventory change never reached the builder, the trace supports a \emph{feedback/state} explanation. If the builder saw the change and kept issuing an infeasible request, the evidence may instead point to \emph{policy/coordination}. A discrepancy between a valid request and its execution calls for an \emph{execution/harness} check. We also check the target and measurement record (\emph{checker/target}) and the service and budget logs (\emph{service/budget}). When the evidence cannot distinguish the explanations, the label is \emph{unknown}. The coding protocol assigns the earliest supported blocking event to the attempt and retains later contributors as secondary tags, which may overlap. Section~\ref{sec:sol-attribution} and Appendix~\ref{app:astra-attribution} report action-level diagnostics for the two-builder runs. We have not assigned primary labels to all episodes and therefore report no episode frequencies.

\begin{table}[!htb]
\centering
\setlength{\tabcolsep}{4pt}
\caption{Evidence and diagnostic comparisons for assigning a primary attribution label.}
\label{tab:attribution}
{\small\begin{tabularx}{\linewidth}{@{}>{\raggedright\arraybackslash}p{0.17\linewidth}>{\raggedright\arraybackslash}X>{\raggedright\arraybackslash}X@{}}
\toprule
Primary label & Minimum evidence & Diagnostic comparison \\
\midrule
Policy/coordination & Relevant state was visible and the tool contract was satisfied, yet the decision failed to advance or recover & Matched controller or feedback ablation \\
Feedback/state & Policy input omitted, delayed, or misrepresented a state change visible in the trace & Serialized-input and observation audit \\
Execution/harness & Dispatch, tool response, or world state violated the declared contract & Independent fresh-world tool check \\
Checker/target & Target binding or measurement timing inconsistent with the frozen specification & Recorded-state and measurement audit \\
Service/budget & Timeout, prompt overflow, API interruption, or budget termination before terminal evidence & Request-stage and service evidence \\
Unknown & Evidence insufficient or competing explanations confounded & Additional evidence required \\
\bottomrule
\end{tabularx}}
\end{table}

\input{masbench_cases.tex}

\section{Single-Episode Rollout}\label{app:rollout}
Algorithm~\ref{alg:rollout} counts one round per completed environment transition. A single transition can depend on the outputs of several builders~\citep{srpo}. The number of builders $K$ determines how many action slots are available, and the controller determines how many model calls fill them. In the matched-round runs, four and eight builders receive a round budget $R$ equal to the number of rounds completed by the two-builder team, with the game deadline disabled.
A model request can be retried before a transition. A completed round can also contain a rejected action. The asynchronous checker may issue several measurements during a round or none at all. We count each of these events separately. The examples in Appendix~\ref{app:traj-examples} show consecutive rounds with their tool feedback.

\begin{algorithm}[!htb]
\caption{Rollout and accounting for one MAS-World episode}
\label{alg:rollout}
\begin{algorithmic}[1]
\setlength{\itemsep}{1.5pt}
\Require Task $\mathcal{T}_i$, policy $\pi_\theta$, controller, $K\in\{1,2,4,8\}$ builders, effective limits $R,T$
\Ensure Terminal reason, completed rounds $t$, and a terminal score or an unassessed outcome
\State Initialize an independent world from $W_i^0$ with the recorded coordinates, inventory, and spawn state
\State Set $t\gets 0$ and start the episode clock
\While{episode active, $t<R$, and ($T$ disabled or elapsed time $<T$)}
\State Render the public goal, observations, feedback, memory, and remaining budget
\If{joint control}
\State Request the actions $(a^1,\ldots,a^K)$ in one response
\Else
\State Request $a^k$ from each builder $k$ using its own history and any delivered messages
\EndIf
\State Record calls and tokens. Validate each action and preserve rejected outputs and feedback
\State Dispatch the valid actions in the configured order
\If{the environment completes a transition}
\State Increment $t$, record the resulting state and return each builder's tool outcomes and cell read-backs
\State Update private memory and queue any permitted messages for the next round
\EndIf
\State Log any new checker measurements with their own timestamps
\EndWhile
\State Record the termination reason and collect the terminal measurement from $C_i$
\If{both scores are finite and bound to this task, attempt, world, checker, and model configuration}
\State \Return reason, $t$, terminal BHR and VHR
\Else
\State \Return reason, $t$, unassessed
\EndIf
\end{algorithmic}
\end{algorithm}
\FloatBarrier

\section{Illustrative Trajectories of Two-Builder Collaboration}\label{app:traj-examples}
This appendix shows three windows of consecutive rounds from GPT-6.2 Astra episodes in the MAS pipeline. Each round has one box per builder and one environment box. A builder box reproduces the raw completion from the decision log, reformatted with line breaks only. The fields \texttt{\_message} and \texttt{\_working\_memory} hold the message sent to the teammate and the memory that the harness carries into the next round, and the remaining fields form the action. The environment box copies the tool status and message, any returned data, the builder position observed after the joint action, and the read-back of the cells that either builder acted on.

In this snapshot a successful placement returns a true status together with the message \texttt{can not place} and the item name, so the read-back of the cell and not the message is the evidence of record, as Bob notes in round 2 of the first window. Curly quotes and dashes are printed in ASCII. The archive of the provisional snapshot keeps the token count of each prompt but not its text, so each example opens with the public goal record of its task. Appendix~\ref{app:astra-traj} places the first and third windows within the full run of task 426.

\subsection{Negotiating a Spatial Split}\label{app:traj-split}
Task 426 asks for the prefab produce farm with 2{,}795 target cells. In round 1 Alice proposes to divide the footprint between $x=-24$ and $x=-23$ and starts on the western foundation, and in round 2 Bob accepts the split and writes it into his memory. Both builders confirm each placement through the read-back attached to the tool result, and their next checkpoints in rounds 3 and 4 build on these read-backs.

\medskip
\begin{trajbox}{taskcol}{Task 426, seed 1070\hfill goal.json}
\trajline{0}{"name": "minecraft/templates/prefab\_produce\_farm",}
\trajline{0}{"size": [32, 8, 32],}
\trajline{0}{"required\_cells": 2795,}
\trajline{0}{"world\_bounds": \{"min": [-39, 103, -15], "max": [-8, 110, 16]\},}
\trajline{0}{"coordinate\_frame": "absolute Minecraft world xyz from this episode map"}
\end{trajbox}
\begin{trajbox}{alicecol}{Alice (agent\_0)\hfill round 1}
\trajline{0}{"type": "placeBlock", "item\_name": "dirt", "x": -24, "y": 103, "z": 1, "facing": "A",}
\trajline{0}{"\_message": "Proposed split: Alice x=-39..-24; Bob x=-23..-8, all y,z. Please acknowledge or request revision. I am starting provisionally on y=103 dirt at x=-24,z=1. Start your nearby eastern foundation.",}
\trajline{0}{"\_working\_memory": \{}
\trajline{1}{"objective": "Build prefab produce farm to public absolute targets, lowest layers first.",}
\trajline{1}{"next\_checkpoint": "Check readback at (-24,103,1); extend dirt strip x=-27..-24 from z=1.",}
\trajline{1}{"role\_agreement": "Provisional: Alice x=-39..-24; Bob x=-23..-8, all y,z."}
\trajline{0}{\}}
\end{trajbox}
\begin{trajbox}{bobcol}{Bob (agent\_1)\hfill round 1}
\trajline{0}{"type": "placeBlock", "item\_name": "dirt", "x": -8, "y": 103, "z": 4, "facing": "A",}
\trajline{0}{"\_working\_memory": \{}
\trajline{1}{"objective": "Build required eastern foundation cells provisionally while awaiting Alice's proposed split.",}
\trajline{1}{"next\_checkpoint": "Check placement readback at (-8,103,4), then extend toward x=-12 along z=4.",}
\trajline{1}{"role\_agreement": "Provisional: Bob east, Alice west; awaiting Alice's proposal."}
\trajline{0}{\}}
\end{trajbox}
\begin{trajbox}{envcol}{Environment\hfill round 1}
\trajline{0}{"agent\_0": \{"status": true, "message": "can not place dirt", "observed\_position": [-21, 103, 2], "readback": [\{"position": [-24, 103, 1], "name": "dirt"\}]\},}
\trajline{0}{"agent\_1": \{"status": true, "message": "can not place dirt", "observed\_position": [-7, 103, 3], "readback": [\{"position": [-8, 103, 4], "name": "dirt"\}]\}}
\end{trajbox}
\begin{trajbox}{alicecol}{Alice (agent\_0)\hfill round 2}
\trajline{0}{"type": "placeBlock", "item\_name": "dirt", "x": -25, "y": 103, "z": 1, "facing": "A",}
\trajline{0}{"\_working\_memory": \{}
\trajline{1}{"next\_checkpoint": "Dirt verified at (-24,103,1). Check (-25,103,1) readback, then extend west to x=-26,-27 on this row."}
\trajline{0}{\}}
\end{trajbox}
\begin{trajbox}{bobcol}{Bob (agent\_1)\hfill round 2}
\trajline{0}{"type": "placeBlock", "item\_name": "dirt", "x": -9, "y": 103, "z": 4, "facing": "A",}
\trajline{0}{"\_message": "Acknowledged. Role agreement: Alice x=-39..-24; Bob x=-23..-8, all y,z. Live readback confirmed dirt at (-8,103,4) despite 'can not place dirt'; extending west along this row to x=-12.",}
\trajline{0}{"\_working\_memory": \{}
\trajline{1}{"role\_agreement": "Alice x=-39..-24; Bob x=-23..-8, all y,z.",}
\trajline{1}{"objective": "Build eastern foundation first, leaving mossy cobblestone lanes for the correct material.",}
\trajline{1}{"next\_checkpoint": "Verify (-9,103,4), then continue dirt through (-12,103,4)."}
\trajline{0}{\}}
\end{trajbox}
\begin{trajbox}{envcol}{Environment\hfill round 2}
\trajline{0}{"agent\_0": \{"status": true, "message": "can not place dirt", "observed\_position": [-23, 103, 2], "readback": [\{"position": [-25, 103, 1], "name": "dirt"\}]\},}
\trajline{0}{"agent\_1": \{"status": true, "message": "can not place dirt", "observed\_position": [-7, 103, 4], "readback": [\{"position": [-9, 103, 4], "name": "dirt"\}]\}}
\end{trajbox}
\begin{trajbox}{alicecol}{Alice (agent\_0)\hfill round 3}
\trajline{0}{"type": "placeBlock", "item\_name": "dirt", "facing": "A", "x": -26, "y": 103, "z": 1,}
\trajline{0}{"\_working\_memory": \{}
\trajline{1}{"objective": "Build the western half of the produce farm, lowest required layer first.",}
\trajline{1}{"role\_agreement": "Alice x=-39..-24; Bob x=-23..-8, all y,z.",}
\trajline{1}{"next\_checkpoint": "At y=103,z=1, dirt confirmed at x=-24,-25. Check x=-26 readback, then place x=-27 to finish the run. Leave x=-28 for mossy cobblestone."}
\trajline{0}{\}}
\end{trajbox}
\begin{trajbox}{bobcol}{Bob (agent\_1)\hfill round 3}
\trajline{0}{"type": "placeBlock", "item\_name": "dirt", "x": -10, "y": 103, "z": 4, "facing": "A",}
\trajline{0}{"\_working\_memory": \{}
\trajline{1}{"objective": "Build eastern foundation first, leaving mossy cobblestone lanes clear.",}
\trajline{1}{"next\_checkpoint": "At y=103,z=4, x=-8,-9 read back as dirt. Verify -10 next; continue to -12, stopping before mossy lane -13.",}
\trajline{1}{"role\_agreement": "Alice x=-39..-24; Bob x=-23..-8, all y,z."}
\trajline{0}{\}}
\end{trajbox}
\begin{trajbox}{envcol}{Environment\hfill round 3}
\trajline{0}{"agent\_0": \{"status": true, "message": "can not place dirt", "observed\_position": [-24, 103, 2], "readback": [\{"position": [-26, 103, 1], "name": "dirt"\}]\},}
\trajline{0}{"agent\_1": \{"status": true, "message": "can not place dirt", "observed\_position": [-8, 103, 4], "readback": [\{"position": [-10, 103, 4], "name": "dirt"\}]\}}
\end{trajbox}
\begin{trajbox}{alicecol}{Alice (agent\_0)\hfill round 4}
\trajline{0}{"type": "placeBlock", "item\_name": "dirt", "x": -27, "y": 103, "z": 1, "facing": "A",}
\trajline{0}{"\_working\_memory": \{}
\trajline{1}{"objective": "Build the western half of the produce farm, lowest required layer first.",}
\trajline{1}{"next\_checkpoint": "Check -27,103,1. If dirt, the four-cell run x=-27..-24 at z=1 is verified. Continue at z=2 from x=-27 toward -24; reserve x=-28 for mossy cobblestone.",}
\trajline{1}{"role\_agreement": "Alice x=-39..-24; Bob x=-23..-8, all y,z."}
\trajline{0}{\}}
\end{trajbox}
\begin{trajbox}{bobcol}{Bob (agent\_1)\hfill round 4}
\trajline{0}{"type": "placeBlock", "item\_name": "dirt", "x": -11, "y": 103, "z": 4, "facing": "A",}
\trajline{0}{"\_working\_memory": \{}
\trajline{1}{"objective": "Build eastern foundation first, leaving mossy cobblestone lanes clear.",}
\trajline{1}{"next\_checkpoint": "At y=103,z=4, x=-10..-8 read back as dirt. Verify -11, then place -12 to finish this run; leave -13 clear.",}
\trajline{1}{"role\_agreement": "Alice x=-39..-24; Bob x=-23..-8, all y,z."}
\trajline{0}{\}}
\end{trajbox}
\begin{trajbox}{envcol}{Environment\hfill round 4}
\trajline{0}{"agent\_0": \{"status": true, "message": "can not place dirt", "observed\_position": [-25, 103, 2], "readback": [\{"position": [-27, 103, 1], "name": "dirt"\}]\},}
\trajline{0}{"agent\_1": \{"status": true, "message": "can not place dirt", "observed\_position": [-9, 103, 4], "readback": [\{"position": [-11, 103, 4], "name": "dirt"\}]\}}
\end{trajbox}

\subsection{Building Temporary Access for a Teammate}\label{app:traj-access}
Task 401 asks for the improved earthen house with 1{,}907 target cells. It is the highest-scoring Astra episode in the archive, with a terminal BHR of 84.06\% after 1{,}281 rounds. The builders split the house between $x=-18$ and $x=-17$. In round 474 Bob is on the floor at $y=104$ below the roof, and Alice works near the roof edge.

Alice places the top rung of Bob's ladder, and the read-back confirms the rung. Bob's navigation still stalls, so in round 476 both builders decide to build dirt steps against the west wall and both place the same first tread. In round 477 Alice assigns the remaining treads to Bob, whereas Bob says he will wait for Alice's steps, and in round 478 both place the same second tread again. Bob's call returns \texttt{the block has already been placed there} in both rounds, so each duplicate spends one of the two actions of the round without adding a cell. In round 479 Alice claims the rest of the stair and Bob leaves to scan for a supply chest, and the log shows Bob on the east roof in round 483.

\medskip
\begin{trajbox}{taskcol}{Task 401, seed 1045\hfill goal.json}
\trajline{0}{"name": "minecraft/templates/prefab\_house\_improved\_earthen",}
\trajline{0}{"size": [17, 16, 17],}
\trajline{0}{"required\_cells": 1907,}
\trajline{0}{"world\_bounds": \{"min": [-25, 103, -8], "max": [-9, 118, 8]\},}
\trajline{0}{"coordinate\_frame": "absolute Minecraft world xyz from this episode map"}
\end{trajbox}
\begin{trajbox}{alicecol}{Alice (agent\_0)\hfill round 474}
\trajline{0}{"type": "placeBlock", "item\_name": "ladder", "x": -22, "y": 107, "z": -1, "facing": "N",}
\trajline{0}{"\_message": "I saw your reach failure at (-22,107,-1). I'm attempting that rung from above; check the readback before retrying. I'll keep the shaft open while you climb."}
\end{trajbox}
\begin{trajbox}{bobcol}{Bob (agent\_1)\hfill round 474}
\trajline{0}{"type": "navigateTo", "x": -22, "y": 107, "z": -1,}
\trajline{0}{"\_message": "Rungs at (-22,104..106,-1) verified north-facing. I couldn't reach (-22,107,-1) from below; still air. Please place that north-facing ladder from the roof if reachable and leave shaft uncapped until I clear it. I'm approaching the lower rungs."}
\end{trajbox}
\begin{trajbox}{envcol}{Environment\hfill round 474}
\trajline{0}{"agent\_0": \{"status": true, "message": "can not place ladder", "observed\_position": [-20, 108, 0], "readback": [\{"position": [-22, 107, -1], "name": "ladder"\}]\},}
\trajline{0}{"agent\_1": \{"status": false, "message": "move failed, navigation made no progress for 8 seconds; navigation cancelled", "observed\_position": [-20, 104, 0], "readback": [\{"position": [-22, 107, -1], "name": "ladder"\}]\}}
\end{trajbox}
\begin{trajbox}{alicecol}{Alice (agent\_0)\hfill round 475}
\trajline{0}{"type": "placeBlock", "item\_name": "dirt", "x": -25, "y": 108, "z": -4, "facing": "A",}
\trajline{0}{"\_message": "Live readback confirms all four north-facing rungs at (-22,104..107,-1). I'll leave the shaft open. Please remove the temporary rungs once you're clear."}
\end{trajbox}
\begin{trajbox}{bobcol}{Bob (agent\_1)\hfill round 475}
\trajline{0}{"type": "navigateTo", "x": -22, "y": 109, "z": 0,}
\trajline{0}{"\_message": "Live readback confirms all four north-facing rungs, y104-107. My last move stopped at y104. I'm targeting the roof landing now; please leave the shaft and landing open."}
\end{trajbox}
\begin{trajbox}{envcol}{Environment\hfill round 475}
\trajline{0}{"agent\_0": \{"status": false, "message": "can not reach the position, the distance is 5.152408465982116", "observed\_position": [-21, 104, 0]\},}
\trajline{0}{"agent\_1": \{"status": false, "message": "move failed, navigation made no progress for 8 seconds; navigation cancelled", "observed\_position": [-20, 104, 0]\}}
\end{trajbox}
\begin{trajbox}{alicecol}{Alice (agent\_0)\hfill round 476}
\trajline{0}{"type": "placeBlock", "item\_name": "dirt", "x": -23, "y": 104, "z": -2, "facing": "A",}
\trajline{0}{"\_message": "I fell to y104 trying to reach (-25,108,-4). I'll build temporary dirt steps against the west wall at x=-23, rising north from z=-2 to -5. Please keep that route clear; I'll report when it's usable. Your ladder shaft stays open.",}
\trajline{0}{"\_working\_memory": \{}
\trajline{1}{"objective": "Regain roof access for both builders, then resume western y108 cells.",}
\trajline{1}{"next\_checkpoint": "Verify first tread (-23,104,-2) on stone bricks. Add treads at (-23,105,-3), (-23,106,-4), (-23,107,-5) against x=-24 wall. Verify each before climbing.",}
\trajline{1}{"role\_agreement": "Alice x<=-18; Bob x>=-17.",}
\trajline{1}{"open\_issues": [}
\trajline{2}{"Remove temporary treads after both exit; leave Bob's ladder and landing open.",}
\trajline{2}{"(-24,108,-4) confirmed dirt; (-25,108,-4) out of reach, unknown.",}
\trajline{2}{"Missing cobblestone\_stairs, spruce\_planks, oak\_trapdoor; no crafting table confirmed."}
\trajline{1}{]}
\trajline{0}{\}}
\end{trajbox}
\begin{trajbox}{bobcol}{Bob (agent\_1)\hfill round 476}
\trajline{0}{"type": "placeBlock", "item\_name": "dirt", "x": -23, "y": 104, "z": -2, "facing": "A",}
\trajline{0}{"\_message": "Navigation to the top rung and roof both stalled at y104. I'll build temporary dirt steps along the inner west wall at x=-23, from (y104,z-2) up to (y107,z-5). Please leave that strip open until we're both up.",}
\trajline{0}{"\_working\_memory": \{}
\trajline{1}{"objective": "Build a walkable escape route for both players, clean up temporary access, then finish east y108 z7-8.",}
\trajline{1}{"next\_checkpoint": "Check dirt at (-23,104,-2) on stone bricks. Next step (-23,105,-3) can attach to stone at (-24,105,-3).",}
\trajline{1}{"role\_agreement": "Alice x<=-18; Bob x>=-17 for all layers.",}
\trajline{1}{"open\_issues": [}
\trajline{2}{"Temporary steps and four ladders need removal after ascent.",}
\trajline{2}{"Tell Alice before closing route.",}
\trajline{2}{"No crafting table or spruce planks in inventory.",}
\trajline{2}{"Air last observed at (-17,108,7)."}
\trajline{1}{]}
\trajline{0}{\}}
\end{trajbox}
\begin{trajbox}{envcol}{Environment\hfill round 476}
\trajline{0}{"agent\_0": \{"status": true, "message": "can not place dirt", "observed\_position": [-22, 104, -1], "readback": [\{"position": [-23, 104, -2], "name": "dirt"\}]\},}
\trajline{0}{"agent\_1": \{"status": true, "message": "the block has already been placed there", "observed\_position": [-20, 104, 0], "readback": [\{"position": [-23, 104, -2], "name": "dirt"\}]\}}
\end{trajbox}
\begin{trajbox}{alicecol}{Alice (agent\_0)\hfill round 477}
\trajline{0}{"type": "placeBlock", "item\_name": "dirt", "x": -24, "y": 108, "z": -2, "facing": "A",}
\trajline{0}{"\_message": "First tread confirmed dirt at (-23,104,-2). You own the remaining treads; I'll work on the x=-24 wall cap and leave the stair strip open.",}
\trajline{0}{"\_working\_memory": \{}
\trajline{1}{"objective": "Finish western y108 wall cap while Bob builds roof access.",}
\trajline{1}{"next\_checkpoint": "Check (-24,108,-2) for dirt; next adjacent cap cell (-24,108,-3) requires andesite. If out of reach, approach via verified treads.",}
\trajline{1}{"role\_agreement": "Alice x<=-18; Bob x>=-17.",}
\trajline{1}{"open\_issues": [}
\trajline{2}{"Bob owns temporary stair at x=-23. Remove after both exit.",}
\trajline{2}{"(-25,108,-4) observed air; fill with dirt from roof.",}
\trajline{2}{"Missing cobblestone\_stairs, spruce\_planks, oak\_trapdoor; no crafting table confirmed."}
\trajline{1}{]}
\trajline{0}{\}}
\end{trajbox}
\begin{trajbox}{bobcol}{Bob (agent\_1)\hfill round 477}
\trajline{0}{"type": "navigateTo", "x": -20, "y": 104, "z": -5,}
\trajline{0}{"\_message": "Confirmed dirt at (-23,104,-2). I'll stay east of your steps, leave the ladders in place for now, and approach the west route once it's ready.",}
\trajline{0}{"\_working\_memory": \{}
\trajline{1}{"objective": "Exit via Alice's west steps, clean up temporary ladders, then finish east y108 z7-8.",}
\trajline{1}{"next\_checkpoint": "Stage on the stone-brick floor east of x=-23. Check actual position before attempting ascent.",}
\trajline{1}{"role\_agreement": "Alice x<=-18; Bob x>=-17 for all layers.",}
\trajline{1}{"open\_issues": [}
\trajline{2}{"Alice owns temporary west steps; coordinate removal after both ascend.",}
\trajline{2}{"Four temporary ladders at (-22,104..107,-1).",}
\trajline{2}{"No crafting table or spruce planks in inventory.",}
\trajline{2}{"Air last observed at (-17,108,7)."}
\trajline{1}{]}
\trajline{0}{\}}
\end{trajbox}
\begin{trajbox}{envcol}{Environment\hfill round 477}
\trajline{0}{"agent\_0": \{"status": false, "message": "can not reach the position, the distance is 4.943036696644511", "observed\_position": [-20, 104, 0], "readback": [\{"position": [-24, 108, -2], "name": "air"\}]\},}
\trajline{0}{"agent\_1": \{"status": true, "message": "move to -20 104 -5", "observed\_position": [-19, 104, 0], "readback": [\{"position": [-24, 108, -2], "name": "air"\}]\}}
\end{trajbox}
\begin{trajbox}{alicecol}{Alice (agent\_0)\hfill round 478}
\trajline{0}{"type": "placeBlock", "item\_name": "dirt", "x": -23, "y": 105, "z": -3, "facing": "A",}
\trajline{0}{"\_message": "Floor-level cap attempt at (-24,108,-2) failed for reach; it is still air. I'll extend the confirmed first tread north along x=-23 against the west wall. Please keep the approach clear until I verify the climb.",}
\trajline{0}{"\_working\_memory": \{}
\trajline{1}{"objective": "Build roof access for both players, then finish western y108 cap.",}
\trajline{1}{"next\_checkpoint": "Verify dirt tread (-23,105,-3), supported by stone at (-24,105,-3). Extend at (-23,106,-4), then (-23,107,-5); test climb.",}
\trajline{1}{"role\_agreement": "Alice x<=-18; Bob x>=-17.",}
\trajline{1}{"open\_issues": [}
\trajline{2}{"Remove temporary treads and ladders after both exit.",}
\trajline{2}{"Cap gaps: dirt (-25,108,-4), (-24,108,-2); andesite target (-24,108,-3).",}
\trajline{2}{"Missing cobblestone\_stairs, spruce\_planks, oak\_trapdoor; no crafting table confirmed."}
\trajline{1}{]}
\trajline{0}{\}}
\end{trajbox}
\begin{trajbox}{bobcol}{Bob (agent\_1)\hfill round 478}
\trajline{0}{"type": "placeBlock", "item\_name": "dirt", "x": -23, "y": 105, "z": -3, "facing": "A",}
\trajline{0}{"\_working\_memory": \{}
\trajline{1}{"objective": "Build a temporary stair along the west wall, ascend, then finish east y108 z7-8.",}
\trajline{1}{"next\_checkpoint": "Verify dirt at (-23,105,-3) against the stone wall. Next treads: (-23,106,-4) and (-23,107,-5), exiting onto the x=-24 cap.",}
\trajline{1}{"role\_agreement": "Alice x<=-18; Bob x>=-17 for all layers.",}
\trajline{1}{"open\_issues": [}
\trajline{2}{"Bob owns temporary stair treads at x=-23; remove only after both ascend.",}
\trajline{2}{"Four temporary ladders at (-22,104..107,-1).",}
\trajline{2}{"No crafting table or spruce planks in inventory.",}
\trajline{2}{"Air last observed at (-17,108,7)."}
\trajline{1}{]}
\trajline{0}{\}}
\end{trajbox}
\begin{trajbox}{envcol}{Environment\hfill round 478}
\trajline{0}{"agent\_0": \{"status": true, "message": "can not place dirt", "observed\_position": [-21, 105, -1], "readback": [\{"position": [-23, 105, -3], "name": "dirt"\}]\},}
\trajline{0}{"agent\_1": \{"status": true, "message": "the block has already been placed there", "observed\_position": [-19, 104, 0], "readback": [\{"position": [-23, 105, -3], "name": "dirt"\}]\}}
\end{trajbox}
\begin{trajbox}{alicecol}{Alice (agent\_0)\hfill round 479}
\trajline{0}{"type": "placeBlock", "item\_name": "dirt", "x": -23, "y": 106, "z": -4, "facing": "A",}
\trajline{0}{"\_message": "Both lower treads confirmed. I'll place the remaining treads at (-23,106,-4) and (-23,107,-5). Please test climbing from the lower treads rather than duplicating placements."}
\end{trajbox}
\begin{trajbox}{bobcol}{Bob (agent\_1)\hfill round 479}
\trajline{0}{"type": "scanNearbyEntities", "item\_name": "chest", "radius": 24, "item\_num": 6,}
\trajline{0}{"\_message": "Both first treads read back as dirt. You own the remaining stair construction; I'll keep clear and look for a supply chest for missing interior materials.",}
\trajline{0}{"\_working\_memory": \{}
\trajline{1}{"objective": "Locate supplies for missing east interior blocks while Alice establishes roof access; then finish east y108 z7-8.",}
\trajline{1}{"next\_checkpoint": "Check scan for accessible chests; distinguish supply containers from blueprint furnishings before withdrawing.",}
\trajline{1}{"role\_agreement": "Alice x<=-18; Bob x>=-17 for all layers.",}
\trajline{1}{"open\_issues": [}
\trajline{2}{"Alice is extending temporary west-wall stair. Do not remove before both ascend.",}
\trajline{2}{"Four temporary ladders at (-22,104..107,-1).",}
\trajline{2}{"No crafting table or spruce planks in inventory.",}
\trajline{2}{"Air last observed at (-17,108,7)."}
\trajline{1}{]}
\trajline{0}{\}}
\end{trajbox}
\begin{trajbox}{envcol}{Environment\hfill round 479}
\trajline{0}{"agent\_0": \{"status": true, "message": "can not place dirt", "observed\_position": [-22, 106, -1], "readback": [\{"position": [-23, 106, -4], "name": "dirt"\}]\},}
\trajline{0}{"agent\_1": \{"status": true, "message": "I found chest at -4 103 0,", "data": [\{"x": -4, "y": 103, "z": 0\}], "observed\_position": [-17, 104, 0], "readback": [\{"position": [-23, 106, -4], "name": "dirt"\}]\}}
\end{trajbox}

\subsection{Meeting for a Material Handover}\label{app:traj-handover}
Back in task 426, Alice runs out of bricks for the western half of the north wall in round 800 and asks Bob for a supply location. Bob has no verified chest but holds spare bricks, so the two builders agree to meet. Alice's moves in rounds 801 to 803 all stall at $(-18,104,-1)$, and Bob moves the meeting point twice to follow her observed position. In round 804 they are four blocks apart and Bob hands over 64 bricks. In round 805 Alice confirms the bricks in her inventory, and both builders return to their own halves.

\medskip
\begin{trajbox}{alicecol}{Alice (agent\_0)\hfill round 800}
\trajline{0}{"type": "placeBlock", "item\_name": "smooth\_stone\_slab", "x": -24, "y": 104, "z": -15, "facing": "A",}
\trajline{0}{"\_message": "I need bricks for the west half of the north wall, starting at x=-31..-25, z=-15. If you know the supply chest location, please send it; no need to leave the south wall for a handoff."}
\end{trajbox}
\begin{trajbox}{bobcol}{Bob (agent\_1)\hfill round 800}
\trajline{0}{"type": "placeBlock", "item\_name": "brick\_stairs", "x": -21, "y": 107, "z": 16, "facing": "A",}
\trajline{0}{"\_working\_memory": \{}
\trajline{1}{"next\_checkpoint": "Stairs at x=-23,-22, y=107,z=16 confirmed. Verify x=-21, then continue east to -17 over the brick supports."}
\trajline{0}{\}}
\end{trajbox}
\begin{trajbox}{envcol}{Environment\hfill round 800}
\trajline{0}{"agent\_0": \{"status": true, "message": "can not place smooth\_stone\_slab", "observed\_position": [-24, 104, -14], "readback": [\{"position": [-24, 104, -15], "name": "smooth\_stone\_slab"\}]\},}
\trajline{0}{"agent\_1": \{"status": true, "message": "can not place brick\_stairs", "observed\_position": [-20, 108, 16], "readback": [\{"position": [-21, 107, 16], "name": "brick\_stairs"\}]\}}
\end{trajbox}
\begin{trajbox}{alicecol}{Alice (agent\_0)\hfill round 801}
\trajline{0}{"type": "navigateTo", "x": -17, "y": 105, "z": 15,}
\trajline{0}{"\_message": "I have no bricks. I'm heading inside the south wall near (-17,105,15). Once we're in handover range, please give me 64 bricks for the western walls. I'll check receipt before leaving.",}
\trajline{0}{"\_working\_memory": \{}
\trajline{1}{"objective": "Build western wall brick courses, starting at y104 on verified dirt.",}
\trajline{1}{"next\_checkpoint": "North slab (-24,104,-15) confirmed. Meet Bob at south wall for bricks; verify receipt, then inspect western y104 wall gaps.",}
\trajline{1}{"role\_agreement": "Alice x=-39..-24; Bob x=-23..-8, all y,z.",}
\trajline{1}{"open\_issues": [}
\trajline{2}{"North wall needs bricks x=-31..-25 at z=-15, starting y104.",}
\trajline{2}{"Farmland and mossy cobblestone sources unresolved.",}
\trajline{2}{"Exterior temporary dirt and ladders need cleanup after access is secured.",}
\trajline{2}{"South-wall fences at (-34,108,16) and (-32,109,16) not verified."}
\trajline{1}{]}
\trajline{0}{\}}
\end{trajbox}
\begin{trajbox}{bobcol}{Bob (agent\_1)\hfill round 801}
\trajline{0}{"type": "placeBlock", "item\_name": "brick\_stairs", "x": -20, "y": 107, "z": 16, "facing": "A",}
\trajline{0}{"\_message": "I don't have a verified supply chest location. I have spare bricks; if you don't find a chest, meet me on the south wall at z=16 and I can give you a stack once we're in reach."}
\end{trajbox}
\begin{trajbox}{envcol}{Environment\hfill round 801}
\trajline{0}{"agent\_0": \{"status": false, "message": "move failed, navigation made no progress for 8 seconds; navigation cancelled", "observed\_position": [-18, 104, -1]\},}
\trajline{0}{"agent\_1": \{"status": true, "message": "can not place brick\_stairs", "observed\_position": [-19, 108, 16], "readback": [\{"position": [-20, 107, 16], "name": "brick\_stairs"\}]\}}
\end{trajbox}
\begin{trajbox}{alicecol}{Alice (agent\_0)\hfill round 802}
\trajline{0}{"type": "navigateTo", "x": -16, "y": 104, "z": 10,}
\trajline{0}{"\_message": "I'm approaching for 64 bricks. My move to (-17,105,15) stalled at (-18,104,-1); I'm switching to the ground aisle east of the slab row. Please continue your wall until I'm within handover reach."}
\end{trajbox}
\begin{trajbox}{bobcol}{Bob (agent\_1)\hfill round 802}
\trajline{0}{"type": "navigateTo", "x": -16, "y": 104, "z": 7,}
\trajline{0}{"\_message": "I have 64 bricks for you. Your move toward the south wall stopped at (-18,104,-1), so I'll come down to the interior dirt lane at (-16,104,7). Let's meet there for handover.",}
\trajline{0}{"\_working\_memory": \{}
\trajline{1}{"next\_checkpoint": "Check both positions at the rendezvous, give Alice 64 bricks once close, then resume south stairs at (-19,107,16). Stairs x=-23..-20 locally confirmed."}
\trajline{0}{\}}
\end{trajbox}
\begin{trajbox}{envcol}{Environment\hfill round 802}
\trajline{0}{"agent\_0": \{"status": false, "message": "move failed, navigation made no progress for 8 seconds; navigation cancelled", "observed\_position": [-18, 104, -1]\},}
\trajline{0}{"agent\_1": \{"status": true, "message": "move to -16 104 7", "observed\_position": [-18, 104, 7]\}}
\end{trajbox}
\begin{trajbox}{alicecol}{Alice (agent\_0)\hfill round 803}
\trajline{0}{"type": "navigateTo", "x": -20, "y": 104, "z": 7,}
\trajline{0}{"\_message": "The route to (-16,104,10) stalled at (-18,104,-1). I'm approaching your observed z=7 via the dirt lane at x=-20, west of the slab strip. Please hold there and transfer 64 bricks once we're in reach."}
\end{trajbox}
\begin{trajbox}{bobcol}{Bob (agent\_1)\hfill round 803}
\trajline{0}{"type": "navigateTo", "x": -20, "y": 104, "z": -1,}
\trajline{0}{"\_message": "I reached (-18,104,7), eight blocks from you. Please hold at (-18,104,-1); I'll approach along the x=-20 dirt aisle and hand over 64 bricks once close."}
\end{trajbox}
\begin{trajbox}{envcol}{Environment\hfill round 803}
\trajline{0}{"agent\_0": \{"status": false, "message": "move failed, navigation made no progress for 8 seconds; navigation cancelled", "observed\_position": [-18, 104, -1]\},}
\trajline{0}{"agent\_1": \{"status": true, "message": "move to -20 104 -1", "observed\_position": [-18, 104, 3]\}}
\end{trajbox}
\begin{trajbox}{alicecol}{Alice (agent\_0)\hfill round 804}
\trajline{0}{"type": "navigateTo", "x": -18, "y": 104, "z": -1,}
\trajline{0}{"\_message": "Holding at (-18,104,-1). I see you four blocks away. Please hand over the 64 bricks; I'll confirm receipt from inventory before leaving."}
\end{trajbox}
\begin{trajbox}{bobcol}{Bob (agent\_1)\hfill round 804}
\trajline{0}{"type": "handoverBlock", "target\_player\_name": "Alice", "item\_name": "bricks", "item\_count": 64,}
\trajline{0}{"\_message": "We're four blocks apart in the latest observation. I'm attempting the 64-brick handover now; please check your inventory before leaving."}
\end{trajbox}
\begin{trajbox}{envcol}{Environment\hfill round 804}
\trajline{0}{"agent\_0": \{"status": true, "message": "move to -18 104 -1", "observed\_position": [-18, 104, -2]\},}
\trajline{0}{"agent\_1": \{"status": true, "message": "give bricks from Bob to Alice", "observed\_position": [-17, 105, 0]\}}
\end{trajbox}
\begin{trajbox}{alicecol}{Alice (agent\_0)\hfill round 805}
\trajline{0}{"type": "navigateTo", "x": -26, "y": 105, "z": -14,}
\trajline{0}{"\_message": "Confirmed 64 bricks in my inventory. Heading to the north wall for the western brick courses.",}
\trajline{0}{"\_working\_memory": \{}
\trajline{1}{"objective": "Build western wall brick courses, starting at y104 on verified dirt.",}
\trajline{1}{"next\_checkpoint": "Inspect north wall at z=-15, x=-25..-31. Fill confirmed y104 brick gaps before ascending.",}
\trajline{1}{"role\_agreement": "Alice x=-39..-24; Bob x=-23..-8, all y,z."}
\trajline{0}{\}}
\end{trajbox}
\begin{trajbox}{bobcol}{Bob (agent\_1)\hfill round 805}
\trajline{0}{"type": "navigateTo", "x": -18, "y": 106, "z": 15,}
\trajline{0}{"\_working\_memory": \{}
\trajline{1}{"next\_checkpoint": "Alice's inventory shows 64 bricks. Return to south wall and check support for brick\_stairs at y=107,z=16,x=-19..-17. Leave x=-16 for smooth\_stone\_slab."}
\trajline{0}{\}}
\end{trajbox}
\begin{trajbox}{envcol}{Environment\hfill round 805}
\trajline{0}{"agent\_0": \{"status": true, "message": "move to -26 105 -14", "observed\_position": [-23, 105, -10]\},}
\trajline{0}{"agent\_1": \{"status": true, "message": "move to -18 106 15", "observed\_position": [-17, 104, 13]\}}
\end{trajbox}

Task 426 ends at the time limit after round 1{,}242. The boxes below reproduce this final round. Bob's last call returns no native result, and the environment box ends with the terminal checker sample.

\medskip
\begin{trajbox}{alicecol}{Alice (agent\_0)\hfill round 1{,}242}
\trajline{0}{"type": "placeBlock", "item\_name": "spruce\_fence", "x": -39, "y": 109, "z": -7, "facing": "A",}
\trajline{0}{"\_working\_memory": \{}
\trajline{1}{"objective": "Cap the west pillar, then check the nearby gate at (-36,105,-7).",}
\trajline{1}{"next\_checkpoint": "Verify spruce\_fence at (-39,109,-7). Stairs at (-39,107,-10..-8) already match; do not replace.",}
\trajline{1}{"role\_agreement": "Alice x=-39..-24; Bob x=-23..-8, all y,z.",}
\trajline{1}{"open\_issues": [}
\trajline{2}{"Gates seen at (-36,105,-14) and (-34,105,-12); do not duplicate.",}
\trajline{2}{"Extra dirt at (-24,105,-14) and (-24,105,-13); approach later from west.",}
\trajline{2}{"Leave Bob's north-wall opening and ladders alone.",}
\trajline{2}{"Need supplies for missing west logs, planks and glass."}
\trajline{1}{]}
\trajline{0}{\}}
\end{trajbox}
\begin{trajbox}{bobcol}{Bob (agent\_1)\hfill round 1{,}242}
\trajline{0}{"type": "navigateTo", "x": -20, "y": 105, "z": -11,}
\trajline{0}{"\_working\_memory": \{}
\trajline{1}{"objective": "Reach the eastern build patch from the interior slab apron instead of retrying the blocked exterior dig.",}
\trajline{1}{"next\_checkpoint": "Check post-move position and local apron map; identify a supported missing dirt or slab cell.",}
\trajline{1}{"role\_agreement": "Alice x=-39..-24; Bob x=-23..-8, all y,z.",}
\trajline{1}{"open\_issues": [}
\trajline{2}{"Exterior ladder at (-22,104,-16) still present and unreachable from previous approach; defer cleanup.",}
\trajline{2}{"Upper temporary ladder at (-22,105,-16) unverified.",}
\trajline{2}{"Farmland supply unresolved."}
\trajline{1}{]}
\trajline{0}{\}}
\end{trajbox}
\begin{trajbox}{envcol}{Environment\hfill round 1{,}242}
\trajline{0}{"agent\_0": \{"status": true, "message": "can not place spruce\_fence"\},}
\trajline{0}{"agent\_1": \{"status": null, "native\_result\_received": false, "outcome": "unknown"\},}
\trajline{0}{"checker": \{"checker\_sample\_kind": "terminal", "success": false, "end\_reason": "max time out", "block\_hit\_rate": 0.6004, "view\_hit\_rate": 0.6665\}}
\end{trajbox}

\section{Attribution Analysis of GPT-6.2 Astra}\label{app:astra-attribution}
\subsection{Action use across blueprints}
We compare GPT-6.2 Astra and Sol on blueprints for which both teams have terminal scores under a common six-hour budget. The two models average nearly the same number of rounds (1{,}142.19 for Astra and 1{,}136.58 for Sol). Yet Astra averages 41.49\% BHR and 38.13\% VHR, exceeding Sol by 18.91 and 16.09 percentage points, respectively. Astra achieves higher BHR on all but three of these blueprints, although it never completes a structure. Similar round counts thus conceal large differences in what the builders accomplish.

\begin{figure}[!htb]
\centering
\includegraphics[width=\linewidth]{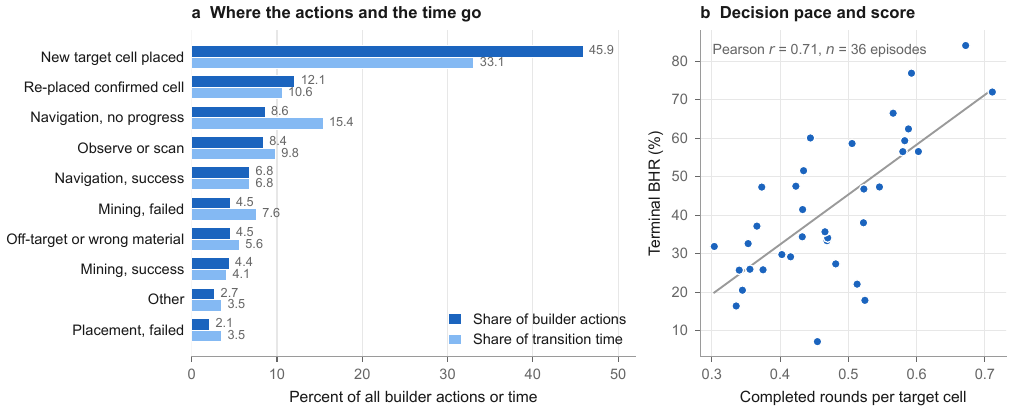}
\caption{Action use of GPT-6.2 Astra over its scored MAS episodes. Panel~(a) splits the 82{,}238 builder actions and the recorded transition time by action category, and each pair of bars gives the share of actions and the share of time spent in one category. Panel~(b) plots the terminal BHR of each episode against the number of rounds it completed within the time limit per target cell, with a least-squares line.}
\label{fig:astra-actions}
\end{figure}

Across 41{,}119 rounds, Astra's two builders take 82{,}238 actions. We count a target cell once, when a read-back first shows the required material. The fraction of cells confirmed this way correlates closely with terminal BHR (Pearson $r=0.98$). Only 45.9\% of actions add a previously unconfirmed target block, accounting for 33.1\% of transition time (Figure~\ref{fig:astra-actions}a). The builders repeat placements on confirmed cells in 12.1\% of actions, yet they target the same cell in just 43 rounds and both place a verified block there only twice. Their spatial division of labor largely prevents simultaneous overlap but leaves them vulnerable to repeating earlier work.

Navigation without progress takes 8.6\% of actions and 15.4\% of transition time. Observation and scanning account for 8.4\% of actions, failed attempts to mine unreachable blocks for 4.5\%, and off-target or incorrect placements for another 4.5\%, mostly for temporary access. Every scored run reaches the time limit before the round limit. BHR rises with completed rounds per target cell ($r=0.71$, Figure~\ref{fig:astra-actions}b), a ratio that depends on both decision speed and blueprint size. On task~423, repeated placements and observation alone consume 39\% and 28\% of actions, respectively, leaving little time for new construction. The team finishes with 22.1\% BHR.

\subsection{Anatomy of episode 426}\label{app:astra-traj}
We follow the GPT-6.2 Astra episode behind the first and third windows of Appendix~\ref{app:traj-examples} from its first round to its terminal measurement. We show test task 426, the prefab produce farm with seed 1070, because its trace contains a spatial split, ten successful handover calls, a respawn, and a builder trapped behind a wall. Its terminal BHR of 60.04\% is above the Astra mean of 41.49\%.

\begin{tcolorbox}[enhanced,colback=black!2,colframe=black!45,boxrule=0.5pt,arc=2pt,left=6pt,right=6pt,top=4pt,bottom=4pt,
  title={\sffamily\bfseries Episode card \hfill \mdseries task 426, seed 1070},fonttitle=\small,colbacktitle=trajheadcol,coltitle=white]
\footnotesize
\begin{tabularx}{\linewidth}{@{}>{\sffamily\color{black!60}}l X >{\sffamily\color{black!60}}l X@{}}
Blueprint & \texttt{prefab\_produce\_farm}, $32\times8\times32$ & Target cells & 2{,}795 \\
Protocol & \texttt{repaired-mas-wall6h-20261206-v4} & Builders & Alice and Bob, one output each per round \\
Rounds & 1{,}242 & Builder actions & 2{,}484 \\
Input tokens & 31{,}783 per builder output on average & End reason & \texttt{max time out}, target not completed \\
Terminal BHR & 60.04\% & Terminal VHR & 66.65\% \\
Confirmed cells & 1{,}678 by read-back, equal to BHR & Handover calls & 10 successful \\
\end{tabularx}
\end{tcolorbox}

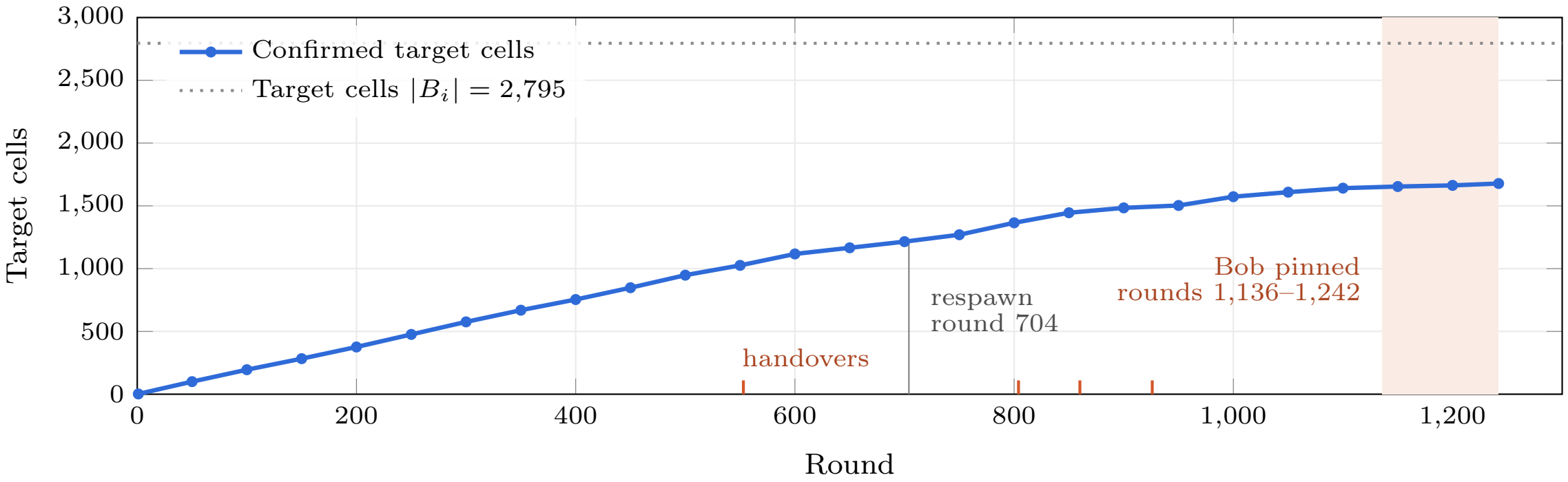
\begin{figure}[!htb]
\centering
\begin{tikzpicture}
\begin{axis}[width=0.92\linewidth,height=5.2cm,xmin=0,xmax=1300,ymin=0,ymax=3000,
  xlabel={Round},ylabel={Target cells},tick label style={font=\scriptsize},label style={font=\footnotesize},
  scaled ticks=false,xtick={0,200,400,600,800,1000,1200},ytick={0,500,1000,1500,2000,2500,3000},
  legend style={font=\scriptsize,draw=none,fill=white,fill opacity=0.85,text opacity=1,at={(0.02,0.98)},anchor=north west},
  legend cell align=left,grid=major,grid style={black!8}]
\fill[bobcol!12] (axis cs:1136,0) rectangle (axis cs:1242,3000);
\addplot[alicecol,very thick,mark=*,mark size=0.9pt] coordinates {
(1,2) (50,100) (100,195) (150,283) (200,376) (250,476) (300,576) (350,669) (400,754) (450,848) (500,948) (550,1026) (600,1117) (650,1166) (700,1215) (750,1270) (800,1365) (850,1445) (900,1484) (950,1503) (1000,1573) (1050,1609) (1100,1641) (1150,1654) (1200,1663) (1242,1678)};
\addlegendentry{Confirmed target cells}
\addplot[black!45,dotted,thick,domain=0:1300,samples=2] {2795};
\addlegendentry{Target cells $|B_i|=2{,}795$}
\draw[black!50] (axis cs:704,0) -- (axis cs:704,1218);
\node[font=\scriptsize,anchor=west,black!70,align=left] at (axis cs:712,650) {respawn\\[-1pt]round 704};
\node[font=\scriptsize,anchor=east,bobcol!80!black,align=right] at (axis cs:1128,900) {Bob pinned\\[-1pt]rounds 1{,}136--1{,}242};
\draw[bobcol,thick] (axis cs:553,0) -- (axis cs:553,110);
\draw[bobcol,thick] (axis cs:804,0) -- (axis cs:804,110);
\draw[bobcol,thick] (axis cs:860,0) -- (axis cs:860,110);
\draw[bobcol,thick] (axis cs:926,0) -- (axis cs:926,110);
\node[font=\scriptsize,anchor=south west,bobcol!80!black] at (axis cs:540,120) {handovers};
\end{axis}
\end{tikzpicture}
\caption{Confirmed construction in GPT-6.2 Astra episode 426. A target cell counts as confirmed once a read-back shows its target material, and the curve is sampled every 50 rounds. Short ticks mark successful handover calls.}
\label{fig:astra-progress}
\end{figure}

Figure~\ref{fig:astra-progress} plots the confirmed target cells over the run, and Table~\ref{tab:astra-timeline} summarizes all 1{,}242 rounds. Confirmed construction grows by about 1.9 cells per round over the first 548 rounds and by about 1.1 cells per round over rounds 549 to 1{,}135. Over the last 107 rounds, with Bob pinned against the north wall, it adds only 27 cells.

\begin{table}[!htb]
\centering
\caption{Timeline of GPT-6.2 Astra episode 426. Events are taken from the builders' messages and tool results, and the last column counts confirmed target cells at the end of each row.}
\label{tab:astra-timeline}
\footnotesize
\setlength{\tabcolsep}{4pt}
\begin{tabularx}{\linewidth}{@{}l >{\raggedright\arraybackslash}X r@{}}
\toprule
Rounds & Event & Cells \\
\midrule
1--2 & Alice proposes the split $x\le-24$ for herself and $x\ge-23$ for Bob, and Bob accepts it & 4 \\
3--548 & Both builders lay the foundation and lower courses in their own halves & 1{,}022 \\
553--554 & Bob hands Alice 64 spruce fences, and Alice confirms them in her inventory & 1{,}032 \\
644--693 & Five crafting attempts by Alice fail with the message that the crafting table cannot be reached or does not exist, and Bob reports in round 650 that the supply chest at $(-4,103,0)$ is empty & 1{,}208 \\
704--712 & Alice reports that her health reached zero and that she respawned with 20 dirt, and Bob hands over 16 ladders, 64 dirt, and 64 smooth stone slabs & 1{,}221 \\
720--722 & Alice is stuck outside the east wall and frees herself by clearing an exterior dirt block & 1{,}225 \\
800--805 & Bob hands Alice 64 bricks for the western walls & 1{,}366 \\
857--861 & Bob hands Alice 7 glowstone & 1{,}449 \\
924--929 & Bob hands Alice 32 spruce fences and 32 brick stairs & 1{,}488 \\
1{,}038--1{,}041 & A chest withdrawal of mossy cobblestone fails with an empty contents list & 1{,}606 \\
1{,}083--1{,}087 & Alice crafts sticks and five spruce fence gates & 1{,}637 \\
1{,}116--1{,}118 & A second withdrawal and a scan with radius 64 find no mossy cobblestone & 1{,}641 \\
1{,}136--1{,}242 & Bob is pinned against the north wall near $(-22,103,-15)$, and 36 of his navigation calls and 26 of his mining calls fail. The run ends at the time limit & 1{,}678 \\
\bottomrule
\end{tabularx}
\end{table}

\FloatBarrier
Alice and Bob agree on a spatial split in rounds~1 and~2 (Appendix~\ref{app:traj-split}) and keep it in memory through round~1{,}242. Every placement confirmed by a read-back falls on the assigned side. Bob supplies Alice in ten successful handovers (Appendix~\ref{app:traj-handover}).

\section{Anatomy of a Kimi K3.1 SAS Episode}\label{app:kimi-traj}
This appendix follows the Kimi K3.1 SAS episode of Section~\ref{sec:kimi-attribution} from its first round to its terminal measurement. Its submitter chose this episode, task prefab\_warehouse with seed 1057, as the highest-VHR episode among Kimi K3.1's 71 SAS tasks after inspecting its terminal score, so the episode illustrates one trace and not the aggregate. Each round below has one box for the single builder, Alice, and one environment box. The builder box reproduces the action and the planning fields of that round from the trajectory log, reformatted with line breaks only, and the environment box copies the tool status and message, the position observed after the action, and the read-back of any cell the action named. Curly quotes and dashes are printed in ASCII.

\begin{tcolorbox}[enhanced,colback=black!2,colframe=black!45,boxrule=0.5pt,arc=2pt,left=6pt,right=6pt,top=4pt,bottom=4pt,
  title={\sffamily\bfseries Episode card \hfill \mdseries task prefab\_warehouse, seed 1057},fonttitle=\small,colbacktitle=trajheadcol,coltitle=white]
\footnotesize
\begin{tabularx}{\linewidth}{@{}>{\sffamily\color{black!60}}l X >{\sffamily\color{black!60}}l X@{}}
Model & Kimi K3.1, one builder & Controller & \texttt{sas\_single\_bot\_v1} \\
Rounds & 511 & Dispatched actions & 510 \\
API requests & 516, 5 rate-limited & Known tokens & 12.03M input, 0.71M output \\
Target cells & 2{,}282 & Confirmed cells & 366 by read-back \\
Terminal BHR & 16.08\% & Terminal VHR & 38.11\% \\
End reason & \texttt{max time out} & Wall time & 7{,}694s of a 7{,}200s cap \\
\end{tabularx}
\end{tcolorbox}

Table~\ref{tab:kimi-timeline} summarizes the run. Construction advances steadily to 366 confirmed cells by round 451, and no round after that confirms another cell.

\begin{table}[!htb]
\centering
\caption{Timeline of the Kimi K3.1 SAS episode of Appendix~\ref{app:kimi-traj}. Events are taken from Alice's messages and tool results, and the last column counts confirmed target cells at the end of each row.}
\label{tab:kimi-timeline}
\footnotesize
\setlength{\tabcolsep}{4pt}
\begin{tabularx}{\linewidth}{@{}l >{\raggedright\arraybackslash}X r@{}}
\toprule
Rounds & Event & Cells \\
\midrule
1--221 & Alice places the y=103 floor and the courses above it & 188 \\
222--223 & Two withdrawals from the supply chest, for 64 and then 1 glowstone, both fail with the message that the chest does not contain enough & 188 \\
224--451 & Alice continues placing confirmed cells, reaching 366 by round 451, the last round that confirms a new cell & 366 \\
452--485 & Ten more placements, including dirt and ladders, confirm no new cell, and scans for a block, an item, and \texttt{oak\_log} all report nothing found & 366 \\
486--494 & A 64-block scan for \texttt{oak\_log} finds nothing, and Alice mines a path toward a \texttt{spruce\_planks} block it cannot directly reach & 366 \\
495--496 & Alice crafts a stick and then a wooden pickaxe & 366 \\
501 & A mining attempt on \texttt{stone\_bricks} fails with the message that a tool is needed to dig it, despite the pickaxe just crafted & 366 \\
502--511 & Alice navigates without placing, mining, or crafting again, and the episode ends at the 7{,}200-second interaction cap & 366 \\
\bottomrule
\end{tabularx}
\end{table}

\FloatBarrier
\medskip
\begin{trajbox}{alicecol}{Alice, Kimi K3.1\hfill round 1}
\trajline{0}{"facing": "A", "item\_name": "smooth\_stone\_slab", "type": "placeBlock", "x": -8, "y": 103, "z": 1,}
\trajline{0}{"plan\_fields": \{}
\trajline{1}{"objective": "Build the warehouse bottom-up from the absolute blueprint, verifying local readback and preserving access.",}
\trajline{1}{"next\_checkpoint": "Complete and verify the y=103 slab/glowstone floor, starting along the east edge near x=-8.",}
\trajline{1}{"open\_issues": [}
\trajline{2}{"Chests, furnaces, tables, stairs, doors, pots and glowstone are not yet in inventory; locate supplies after establishing the floor."}
\trajline{1}{]}
\trajline{0}{\}}
\end{trajbox}
\begin{trajbox}{envcol}{Environment\hfill round 1}
\trajline{0}{"status": true, "message": "can not place smooth\_stone\_slab", "observed\_position": [-6, 103, 1],}
\trajline{0}{"target\_cell": \{"position": [-8, 103, 1], "name": "smooth\_stone\_slab"\},}
\trajline{0}{"readback\_after": \{"loaded": true, "name": "smooth\_stone\_slab", "position": [-8, 103, 1]\}}
\end{trajbox}

\begin{trajbox}{alicecol}{Alice, Kimi K3.1\hfill round 222}
\trajline{0}{"from\_name": "chest", "item\_count": 64, "item\_name": "glowstone", "type": "withdrawItem",}
\trajline{0}{"plan\_fields": \{}
\trajline{1}{"objective": "Build prefab\_warehouse bottom-up; secure glowstone, finish the verified y=103 floor, then erect upper levels.",}
\trajline{1}{"next\_checkpoint": "Confirm glowstone entered inventory; if access fails, move beside the supply chest at -4,103,0. Then fill and read back reserved y=103 cells.",}
\trajline{1}{"open\_issues": [}
\trajline{2}{"Supply chest contents and withdrawal access remain unconfirmed.",}
\trajline{2}{"Reserved y=103 glowstone cells and remaining slab gaps need fresh readback.",}
\trajline{2}{"Workstations, doors, pots and stairs still need gathering.",}
\trajline{2}{"Native success messages do not prove placement; verify local block readback."}
\trajline{1}{]}
\trajline{0}{\}}
\end{trajbox}
\begin{trajbox}{envcol}{Environment\hfill round 222}
\trajline{0}{"status": false, "message": "cannot find enough glowstone in it, It contains:", "observed\_position": [-3, 103, 1],}
\end{trajbox}

\begin{trajbox}{alicecol}{Alice, Kimi K3.1\hfill round 223}
\trajline{0}{"from\_name": "chest", "item\_count": 1, "item\_name": "glowstone", "type": "withdrawItem",}
\trajline{0}{"plan\_fields": \{}
\trajline{1}{"objective": "Build prefab\_warehouse bottom-up; secure missing materials, finish the verified y=103 floor, then erect upper levels.",}
\trajline{1}{"next\_checkpoint": "If one glowstone withdraws, withdraw the remaining stock; otherwise treat the chest as empty and resume supported slab gaps while searching farther for supplies.",}
\trajline{1}{"open\_issues": [}
\trajline{2}{"The adjacent supply chest did not provide 64 glowstone; test whether it contains a smaller quantity.",}
\trajline{2}{"Reserved y=103 glowstone cells and southern slab gaps remain incomplete.",}
\trajline{2}{"Chests, workstations, doors, pots and stairs still need materials.",}
\trajline{2}{"Verify placements with fresh local readback; native success is insufficient."}
\trajline{1}{]}
\trajline{0}{\}}
\end{trajbox}
\begin{trajbox}{envcol}{Environment\hfill round 223}
\trajline{0}{"status": false, "message": "cannot find enough glowstone in it, It contains:", "observed\_position": [-3, 103, 1],}
\end{trajbox}

\begin{trajbox}{alicecol}{Alice, Kimi K3.1\hfill round 486}
\trajline{0}{"item\_name": "oak\_log", "item\_num": 1, "radius": 64, "type": "scanNearbyEntities",}
\trajline{0}{"plan\_fields": \{}
\trajline{1}{"objective": "Find wood outside the warehouse footprint, craft basic tools, then resume bottom-up construction with verified placements.",}
\trajline{1}{"next\_checkpoint": "If oak\_log is found, verify the post-scan position, approach the trunk, and gather enough logs for a crafting table, sticks and a wooden pickaxe.",}
\trajline{1}{"open\_issues": [}
\trajline{2}{"Only 19 dirt is held; no tools or target building materials remain.",}
\trajline{2}{"No oak\_log was found within 24 blocks; death drops are unconfirmed.",}
\trajline{2}{"Current position is (-6,103,0); recheck position after any explicit scan.",}
\trajline{2}{"No glowstone source is known; verify all placements by fresh local readback."}
\trajline{1}{]}
\trajline{0}{\}}
\end{trajbox}
\begin{trajbox}{envcol}{Environment\hfill round 486}
\trajline{0}{"status": false, "message": "I can't find anything named oak\_log", "observed\_position": [-5, 103, 0],}
\end{trajbox}

\begin{trajbox}{alicecol}{Alice, Kimi K3.1\hfill round 495}
\trajline{0}{"count": 1, "item\_name": "stick", "type": "craftBlock",}
\trajline{0}{"plan\_fields": \{}
\trajline{1}{"objective": "Recover basic tools, gather materials outside the blueprint, then resume verified bottom-up construction of prefab\_warehouse.",}
\trajline{1}{"next\_checkpoint": "If sticks are held, craft a wooden\_pickaxe using the remaining three spruce planks at the nearby crafting table.",}
\trajline{1}{"open\_issues": [}
\trajline{2}{"Current state: Alice at (-2,104,1), with 19 dirt, 5 spruce\_planks and no tools.",}
\trajline{2}{"Drops remain near (-1,104,4) and (-1,103,0).",}
\trajline{2}{"No glowstone source is known; furnishing materials are also needed.",}
\trajline{2}{"Verify blueprint placements with fresh local readback."}
\trajline{1}{]}
\trajline{0}{\}}
\end{trajbox}
\begin{trajbox}{envcol}{Environment\hfill round 495}
\trajline{0}{"status": true, "message": "I made stick X 1.", "observed\_position": [-2, 104, 1],}
\end{trajbox}

\begin{trajbox}{alicecol}{Alice, Kimi K3.1\hfill round 496}
\trajline{0}{"count": 1, "item\_name": "wooden\_pickaxe", "type": "craftBlock",}
\trajline{0}{"plan\_fields": \{}
\trajline{1}{"objective": "Recover basic tools and materials, then resume verified bottom-up construction of prefab\_warehouse.",}
\trajline{1}{"next\_checkpoint": "Confirm the pickaxe in inventory, collect nearby drops, and gather stone outside the blueprint for bricks and slabs.",}
\trajline{1}{"open\_issues": [}
\trajline{2}{"No glowstone source is known.",}
\trajline{2}{"Furnishing materials and a reliable stone supply are still needed.",}
\trajline{2}{"Preserve blueprint blocks and the crafting table at (-4,103,-1).",}
\trajline{2}{"Verify placements with fresh local block readback."}
\trajline{1}{]}
\trajline{0}{\}}
\end{trajbox}
\begin{trajbox}{envcol}{Environment\hfill round 496}
\trajline{0}{"status": true, "message": "I made wooden\_pickaxe X 1.", "observed\_position": [-2, 104, 1],}
\end{trajbox}

\begin{trajbox}{alicecol}{Alice, Kimi K3.1\hfill round 501}
\trajline{0}{"type": "MineBlock", "x": -2, "y": 104, "z": 1,}
\trajline{0}{"plan\_fields": \{}
\trajline{1}{"objective": "Salvage stone bricks outside the blueprint, open a route to the nearby drops, then resume verified bottom-up warehouse construction.",}
\trajline{1}{"next\_checkpoint": "Read back (-2,104,1); if cleared, collect the drop near (-1,103,0), check inventory, and salvage more of the outside stone-brick partition.",}
\trajline{1}{"open\_issues": [}
\trajline{2}{"Confirmed supplies are only a wooden pickaxe, 2 sticks, 19 dirt and 1 spruce plank.",}
\trajline{2}{"The obstruction at x=-2 is outside the blueprint bounds x=-23..-8.",}
\trajline{2}{"Preserve the crafting table at (-4,103,-1) and every blueprint block.",}
\trajline{2}{"No glowstone source is known; furnishing materials are still needed."}
\trajline{1}{]}
\trajline{0}{\}}
\end{trajbox}
\begin{trajbox}{envcol}{Environment\hfill round 501}
\trajline{0}{"status": false, "message": "cannot dig stone\_bricks at position(-2, 104, 1), because you need to hold a tool to dig this block, tools can be built by crafting table or try find it in chest", "observed\_position": [-2, 104, 2],}
\trajline{0}{"readback\_after": \{"loaded": true, "name": "stone\_bricks", "position": [-2, 104, 1]\}}
\end{trajbox}

\begin{trajbox}{alicecol}{Alice, Kimi K3.1\hfill round 511}
\trajline{0}{"radius": 8, "type": "observe",}
\trajline{0}{"plan\_fields": \{}
\trajline{1}{"objective": "Find a clear route around the outside partitions, gather spruce for a fresh pickaxe, then salvage materials and resume warehouse construction.",}
\trajline{1}{"next\_checkpoint": "Inspect the live route around z=3 or z=-3 and locate nearby drops; move to accessible spruce at x=-3 without breaking blueprint blocks.",}
\trajline{1}{"open\_issues": [}
\trajline{2}{"Position is (0,103,1); inventory has 1 wooden pickaxe but dirt is held.",}
\trajline{2}{"Stone-brick partition at x=-2 still blocks direct access to spruce at x=-3.",}
\trajline{2}{"Preserve the crafting table at (-4,103,-1) and all blueprint blocks.",}
\trajline{2}{"No glowstone source is known; most building materials are still needed."}
\trajline{1}{]}
\trajline{0}{\}}
\end{trajbox}
\begin{trajbox}{envcol}{Environment\hfill round 511}
\trajline{0}{"dispatch": false, "flags": ["terminal\_without\_dispatch", "api\_retry"],}
\trajline{0}{"checker": \{"checker\_sample\_kind": "terminal", "end\_reason": "max time out", "success": false, "block\_hit\_rate": 0.1608, "view\_hit\_rate": 0.3811\}}
\end{trajbox}

Two observations from this episode connect to Section~\ref{sec:kimi-attribution}. The round 1 panel shows the read-back and message contradiction that recurs through the whole run, a confirmed material at a cell together with the tool message \texttt{can not place}. After round 501, Alice holds a wooden pickaxe and still cannot mine the \texttt{stone\_bricks} blocking its path to new material. A rerun with an explicit equip action between crafting and mining would test whether this gap sits in the tool contract or in the policy's own planning.

\section{Anatomy of a GPT-6.2 Sol MAS Episode}\label{app:sol-traj}
We follow Alice and Bob as they build a fruit stand in task~436, the run with the highest terminal VHR among the scored two-builder runs of GPT-6.2 Sol in Section~\ref{sec:sol-attribution}. As in Appendix~\ref{app:kimi-traj}, we selected this episode by its final score to illustrate how a run unfolds. Table~\ref{tab:sol-timeline} covers all 559 rounds. For eight selected rounds, the builder boxes reproduce each action, any outgoing message, and selected planning fields. The environment box reports the tool results, observed positions, and available block read-backs. Messages reach the other builder in the next round. We normalize quotation marks and dashes to ASCII.

\begin{tcolorbox}[enhanced,colback=black!2,colframe=black!45,boxrule=0.5pt,arc=2pt,left=6pt,right=6pt,top=4pt,bottom=4pt,
  title={\sffamily\bfseries Episode card \hfill \mdseries task 436, seed 1080},fonttitle=\small,colbacktitle=trajheadcol,coltitle=white]
\footnotesize
\begin{tabularx}{\linewidth}{@{}>{\sffamily\color{black!60}}l X >{\sffamily\color{black!60}}l X@{}}
Model & GPT-6.2 Sol, two builders & Controller & \texttt{independent\_mas\_2} \\
Rounds & 559 & Dispatched actions & 1{,}117 \\
API requests & 1{,}118 & Reported tokens & 27.22M input, 0.38M output \\
Target cells & 3{,}861 & Confirmed cells & 808 by read-back \\
Terminal BHR & 20.93\% & Terminal VHR & 39.65\% \\
End reason & \texttt{max time out} & Wall time & 7{,}868s of a 7{,}200s cap \\
\end{tabularx}
\end{tcolorbox}

\begin{table}[!htb]
\centering
\caption{Timeline of the GPT-6.2 Sol MAS episode in Appendix~\ref{app:sol-traj}. The last column counts distinct target cells whose required material a read-back has confirmed by the end of each interval.}
\label{tab:sol-timeline}
\footnotesize
\setlength{\tabcolsep}{4pt}
\begin{tabularx}{\linewidth}{@{}l >{\raggedright\arraybackslash}X r@{}}
\toprule
Rounds & Event & Cells \\
\midrule
1--2 & Alice proposes a west--east split. Bob accepts it and places two concrete blocks along the eastern edge. & 2 \\
3--27 & Both builders place a new block each round. Bob fills the floor at $(-14,103,18)$ in round 27. & 52 \\
28--79 & Alice extends the western base. Bob reaches the supply chest but cannot withdraw polished diorite. & 141 \\
80--300 & Four more withdrawals fail. The builders agree to leave two gaps in the floor until they find diorite. & 460 \\
301--540 & Bob extends the eastern wall as Alice looks for birch. Two more attempts to obtain diorite fail. & 801 \\
541--551 & Alice locates a birch log. Bob places the last new target block at $(-17,110,19)$. & 808 \\
552--555 & Alice clears a path to the log. Bob tries to fill the same floor cell he completed in round 27. & 808 \\
556--559 & Alice mines and moves toward the log. Only her final move is dispatched before timeout. & 808 \\
\bottomrule
\end{tabularx}
\end{table}

\FloatBarrier
\medskip
\newpage
\begin{trajbox}{alicecol}{Alice, GPT-6.2 Sol (agent\_0)\hfill round 1}
\trajline{0}{"type": "move", "x": -24, "y": 104, "z": 1,}
\trajline{0}{"\_message": "Proposed split: Alice owns x=-27 through -18; Bob owns x=-17 through -9, at all y/z. Please acknowledge or request a revision. Until then I'll work provisionally in the west, starting with the y=103 strip near z=1. Check which non-concrete cells are already present before sourcing materials.",}
\trajline{0}{"plan\_fields": \{}
\trajline{1}{"objective": "Build and verify the full fruit stand against the public blueprint.",}
\trajline{1}{"next\_checkpoint": "Reach the west strip near z=1 and inspect the y=103 concrete targets and their supports.",}
\trajline{1}{"role\_agreement": "Provisional pending Bob's reply: Alice x=-27 through -18; Bob x=-17 through -9, all y/z.",}
\trajline{1}{"open\_issues": [}
\trajline{2}{"Initial world blocks are unknown; determine whether non-concrete targets are already built."}
\trajline{1}{]}
\trajline{0}{\}}
\end{trajbox}
\begin{trajbox}{bobcol}{Bob, GPT-6.2 Sol (agent\_1)\hfill round 1}
\trajline{0}{"type": "place", "item\_name": "light\_gray\_concrete", "facing": "A", "x": -9, "y": 103, "z": 4,}
\trajline{0}{"\_message": "I'll start provisionally on the east at (-9,103,4) and check placement readback. My inventory has concrete and scaffolding supplies, but no finish materials. Let me know your proposed split.",}
\trajline{0}{"plan\_fields": \{}
\trajline{1}{"objective": "Build and verify owned blueprint cells, starting with the east base.",}
\trajline{1}{"next\_checkpoint": "Check native readback at (-9,103,4), then work adjacent supported east base cells.",}
\trajline{1}{"role\_agreement": "Provisional: Alice west, Bob east; awaiting Alice's proposal.",}
\trajline{1}{"open\_issues": [}
\trajline{2}{"Unknown which target cells already exist.",}
\trajline{2}{"Inventory has no finish materials."}
\trajline{1}{]}
\trajline{0}{\}}
\end{trajbox}
\begin{trajbox}{envcol}{Environment\hfill round 1}
\trajline{0}{"agent\_0": \{"status": true, "message": " move to -24 104 1", "observed\_position": [-20, 103, 2]\},}
\trajline{0}{"agent\_1": \{"status": true, "message": "can not place light\_gray\_concrete", "observed\_position": [-7, 103, 5], "target\_cell": \{"position": [-9, 103, 4], "name": "light\_gray\_concrete"\}, "readback\_after": \{"loaded": true, "name": "light\_gray\_concrete", "position": [-9, 103, 4]\}\}}
\end{trajbox}

\medskip
\begin{trajbox}{alicecol}{Alice, GPT-6.2 Sol (agent\_0)\hfill round 2}
\trajline{0}{"type": "move", "x": -26, "y": 103, "z": 1,}
\trajline{0}{"\_message": "Proposed split: Alice x=-27 through -18; Bob x=-17 through -9, all y/z. Please acknowledge or propose a revision. Until then, our work is provisional west/east. Your (-9,103,4) readback matches concrete despite the tool message, so skip that cell for now. I'll check the west foundation; the interior near me appears to lack polished diorite, which I don't have.",}
\trajline{0}{"plan\_fields": \{}
\trajline{1}{"objective": "Build and verify the fruit stand against the public blueprint.",}
\trajline{1}{"next\_checkpoint": "Reach the west strip near z=1 at ground level; identify missing y=103 concrete on stone-brick supports.",}
\trajline{1}{"role\_agreement": "Provisional: Alice x=-27 through -18; Bob x=-17 through -9, all y/z.",}
\trajline{1}{"open\_issues": [}
\trajline{2}{"West foundation cells not yet inspected in reach.",}
\trajline{2}{"Interior polished diorite appears missing near Alice; no supply in inventory."}
\trajline{1}{]}
\trajline{0}{\}}
\end{trajbox}
\begin{trajbox}{bobcol}{Bob, GPT-6.2 Sol (agent\_1)\hfill round 2}
\trajline{0}{"type": "place", "item\_name": "light\_gray\_concrete", "facing": "A", "x": -9, "y": 103, "z": 5,}
\trajline{0}{"\_message": "Agreed: Alice owns x=-27 through -18; Bob owns x=-17 through -9, at all y/z. Live readback confirms (-9,103,4) already matches despite the placement failure message. I'm working the adjacent east base. If you find a source for polished diorite or finish materials, please send its coordinates.",}
\trajline{0}{"plan\_fields": \{}
\trajline{1}{"objective": "Build and verify the east half, starting at y=103.",}
\trajline{1}{"next\_checkpoint": "Check live readback at (-9,103,5), then fill adjacent supported gaps in the east concrete strip.",}
\trajline{1}{"role\_agreement": "Alice owns x=-27 through -18; Bob owns x=-17 through -9, at all y/z.",}
\trajline{1}{"open\_issues": [}
\trajline{2}{"No polished diorite or finish materials in inventory; source unknown."}
\trajline{1}{]}
\trajline{0}{\}}
\end{trajbox}
\begin{trajbox}{envcol}{Environment\hfill round 2}
\trajline{0}{"agent\_0": \{"status": true, "message": " move to -26 103 1", "observed\_position": [-21, 103, 1]\},}
\trajline{0}{"agent\_1": \{"status": true, "message": "can not place light\_gray\_concrete", "observed\_position": [-7, 103, 5], "target\_cell": \{"position": [-9, 103, 5], "name": "light\_gray\_concrete"\}, "readback\_after": \{"loaded": true, "name": "light\_gray\_concrete", "position": [-9, 103, 5]\}\}}
\end{trajbox}

\newpage
\begin{trajbox}{alicecol}{Alice, GPT-6.2 Sol (agent\_0)\hfill round 27}
\trajline{0}{"type": "place", "item\_name": "light\_gray\_concrete", "facing": "A", "x": -22, "y": 103, "z": 19,}
\trajline{0}{"plan\_fields": \{}
\trajline{1}{"objective": "Build and verify the fruit stand against the public blueprint.",}
\trajline{1}{"next\_checkpoint": "Verify (-22,103,19), which was clear above stone bricks. (-21,103,19) already matches in live readback. Continue with verified gaps in western y=103 rows z=17-19.",}
\trajline{1}{"open\_issues": [}
\trajline{2}{"Neither inventory shows polished diorite or finish materials; source unknown."}
\trajline{1}{]}
\trajline{0}{\}}
\end{trajbox}
\begin{trajbox}{bobcol}{Bob, GPT-6.2 Sol (agent\_1)\hfill round 27}
\trajline{0}{"type": "place", "item\_name": "light\_gray\_concrete", "x": -14, "y": 103, "z": 18, "facing": "A",}
\trajline{0}{"\_message": "Live readback confirms (-16,103,18) and your (-21,103,19) already match despite the placement refusals. I'm moving on to a visible gap with stone-brick support.",}
\trajline{0}{"plan\_fields": \{}
\trajline{1}{"objective": "Repair verified eastern light-gray concrete floor gaps at y=103 before building above them.",}
\trajline{1}{"next\_checkpoint": "Verify (-14,103,18), then continue along z=18 and z=17 using fresh block observations.",}
\trajline{1}{"open\_issues": [}
\trajline{2}{"Polished diorite and finish materials are absent from inventory; source unknown."}
\trajline{1}{]}
\trajline{0}{\}}
\end{trajbox}
\begin{trajbox}{envcol}{Environment\hfill round 27}
\trajline{0}{"agent\_0": \{"status": true, "message": "can not place light\_gray\_concrete", "observed\_position": [-20, 103, 20], "target\_cell": \{"position": [-22, 103, 19], "name": "light\_gray\_concrete"\}, "readback\_after": \{"loaded": true, "name": "light\_gray\_concrete", "position": [-22, 103, 19]\}\},}
\trajline{0}{"agent\_1": \{"status": true, "message": "can not place light\_gray\_concrete", "observed\_position": [-13, 103, 19], "target\_cell": \{"position": [-14, 103, 18], "name": "light\_gray\_concrete"\}, "readback\_after": \{"loaded": true, "name": "light\_gray\_concrete", "position": [-14, 103, 18]\}\}}
\end{trajbox}

\bigskip
In round~27, both placement calls return \texttt{true} with the message \texttt{can not place}. The read-backs resolve the contradiction. Both cells contain the requested concrete, so the builders can move on. In round~79, Alice continues placing concrete while Bob tries to retrieve polished diorite for the eastern floor. This time the tool reports a failed withdrawal, and Bob has no diorite to place.

\bigskip
\begin{trajbox}{alicecol}{Alice, GPT-6.2 Sol (agent\_0)\hfill round 79}
\trajline{0}{"type": "place", "item\_name": "light\_gray\_concrete", "x": -24, "y": 104, "z": 17, "facing": "A",}
\trajline{0}{"plan\_fields": \{}
\trajline{1}{"objective": "Build and verify the fruit stand against the public blueprint.",}
\trajline{1}{"next\_checkpoint": "Verify (-24,104,17), then check (-23,104,17) and the adjacent west y=104 gaps. (-26,104,17) and (-25,104,17) already match.",}
\trajline{1}{"open\_issues": [}
\trajline{2}{"Neither inventory shows polished diorite; Bob is checking the chest at (-4,103,0).",}
\trajline{2}{"West y=103 beyond checked patches remains unverified."}
\trajline{1}{]}
\trajline{0}{\}}
\end{trajbox}
\begin{trajbox}{bobcol}{Bob, GPT-6.2 Sol (agent\_1)\hfill round 79}
\trajline{0}{"type": "withdraw", "from\_name": "chest", "item\_name": "polished\_diorite", "item\_count": 1,}
\trajline{0}{"plan\_fields": \{}
\trajline{1}{"objective": "Verify and repair eastern blueprint targets from the lowest supported layer.",}
\trajline{1}{"next\_checkpoint": "Check withdrawal feedback and inventory. If out of reach, approach the chest at floor level; if empty, resume eastern concrete work and look for another supply.",}
\trajline{1}{"open\_issues": [}
\trajline{2}{"Neither player has polished diorite. Chest contents are unknown."}
\trajline{1}{]}
\trajline{0}{\}}
\end{trajbox}
\begin{trajbox}{envcol}{Environment\hfill round 79}
\trajline{0}{"agent\_0": \{"status": true, "message": "can not place light\_gray\_concrete", "observed\_position": [-23, 104, 19], "target\_cell": \{"position": [-24, 104, 17], "name": "light\_gray\_concrete"\}, "readback\_after": \{"loaded": true, "name": "light\_gray\_concrete", "position": [-24, 104, 17]\}\},}
\trajline{0}{"agent\_1": \{"status": false, "message": "cannot find enough polished\_diorite in it, It contains:", "observed\_position": [-4, 103, 1]\}}
\end{trajbox}

\newpage
\begin{trajbox}{alicecol}{Alice, GPT-6.2 Sol (agent\_0)\hfill round 300}
\trajline{0}{"type": "move", "x": -24, "y": 104, "z": 18,}
\trajline{0}{"\_message": "I haven't found a diorite or birch source. Leave the two confirmed diorite gaps open for the correct material. I'll continue checking the western south-edge concrete at y=103.",}
\trajline{0}{"plan\_fields": \{}
\trajline{1}{"objective": "Build and verify the fruit stand against the public blueprint.",}
\trajline{1}{"next\_checkpoint": "Approach the south interior from (-23,104,13) and inspect the y=103 concrete at z=17-18 before placing. (-26,103,18) is confirmed.",}
\trajline{1}{"open\_issues": [}
\trajline{2}{"Diorite and birch sources remain unconfirmed; Bob reports two confirmed north-edge diorite gaps."}
\trajline{1}{]}
\trajline{0}{\}}
\end{trajbox}
\begin{trajbox}{bobcol}{Bob, GPT-6.2 Sol (agent\_1)\hfill round 300}
\trajline{0}{"type": "observe", "item\_name": "light\_gray\_concrete", "item\_num": 60, "radius": 8,}
\trajline{0}{"\_message": "The supply chest had no polished diorite on withdrawal, and the spawn diorite scan found none. My two front-edge floor gaps are blocked; please let me know if you find a source outside the blueprint. I'm checking nearby concrete in the meantime.",}
\trajline{0}{"plan\_fields": \{}
\trajline{1}{"objective": "Verify and repair Bob's lowest unfinished blueprint cells.",}
\trajline{1}{"next\_checkpoint": "(-12,103,-18) verified. Check y=105 at x=-11..-9, z=-18..-14; repair missing concrete on verified support.",}
\trajline{1}{"open\_issues": [}
\trajline{2}{"Polished diorite missing at (-17,103,-18) and (-16,103,-18). Chest withdrawal and spawn diorite scan failed."}
\trajline{1}{]}
\trajline{0}{\}}
\end{trajbox}
\begin{trajbox}{envcol}{Environment\hfill round 300}
\trajline{0}{"agent\_0": \{"status": true, "message": " move to -24 104 18", "observed\_position": [-22, 103, 17]\},}
\trajline{0}{"agent\_1": \{"status": true, "message": "I found light\_gray\_concrete at -14 103 -18,", "observed\_position": [-13, 103, -20]\}}
\end{trajbox}

\bigskip
Alice's message in round~300 answers Bob's report from round~299. He had identified two missing floor blocks at $(-17,103,-18)$ and $(-16,103,-18)$ after five failed withdrawals. The builders agree to leave these cells open and continue with concrete. By round~551, Alice is looking for birch for the trim while Bob is still adding concrete on the eastern side.

\bigskip
\begin{trajbox}{alicecol}{Alice, GPT-6.2 Sol (agent\_0)\hfill round 551}
\trajline{0}{"type": "observe", "item\_name": "birch\_log", "item\_num": 8, "radius": 48,}
\trajline{0}{"plan\_fields": \{}
\trajline{1}{"objective": "Build and verify the fruit stand against the public blueprint.",}
\trajline{1}{"next\_checkpoint": "Look for birch to unblock the west trim. If found, verify access and collect logs before replacing any blocks; otherwise resume the west base audit from the exterior.",}
\trajline{1}{"open\_issues": [}
\trajline{2}{"Supply chest reported empty; north scans found neither polished diorite nor raw diorite.",}
\trajline{2}{"Concrete at (-25,104,-13) and (-25,104,-12) needs birch planks instead.",}
\trajline{2}{"West base at x=-27, z=-16 through -8 still needs exterior readback."}
\trajline{1}{]}
\trajline{0}{\}}
\end{trajbox}
\begin{trajbox}{bobcol}{Bob, GPT-6.2 Sol (agent\_1)\hfill round 551}
\trajline{0}{"type": "place", "item\_name": "light\_gray\_concrete", "facing": "A", "x": -17, "y": 110, "z": 19,}
\trajline{0}{"plan\_fields": \{}
\trajline{1}{"objective": "Repair verified east concrete gaps, clean up temporary dirt, and locate missing materials.",}
\trajline{1}{"next\_checkpoint": "Read back (-17,110,19). The other east y110 cells at z17-19 are confirmed. If it matches, inspect the existing descent route before removing scaffold.",}
\trajline{1}{"open\_issues": [}
\trajline{2}{"Neither inventory shows polished diorite or polished andesite slabs; chest at (-4,103,0) reported empty.",}
\trajline{2}{"No lapis for (-16,106,18) and (-15,106,18).",}
\trajline{2}{"Verify temp dirt at (-16,108,16), (-8,103,16), (-8,104,17), and x=-17 through -15 at y105,z20."}
\trajline{1}{]}
\trajline{0}{\}}
\end{trajbox}
\begin{trajbox}{envcol}{Environment\hfill round 551}
\trajline{0}{"agent\_0": \{"status": true, "message": "I found birch\_log at -51 96 -2,", "observed\_position": [-23, 103, -10]\},}
\trajline{0}{"agent\_1": \{"status": true, "message": "can not place light\_gray\_concrete", "observed\_position": [-16, 110, 19], "target\_cell": \{"position": [-17, 110, 19], "name": "light\_gray\_concrete"\}, "readback\_after": \{"loaded": true, "name": "light\_gray\_concrete", "position": [-17, 110, 19]\}\}}
\end{trajbox}

\newpage
\begin{trajbox}{alicecol}{Alice, GPT-6.2 Sol (agent\_0)\hfill round 555}
\trajline{0}{"type": "mine", "x": -52, "y": 97, "z": -1,}
\trajline{0}{"plan\_fields": \{}
\trajline{1}{"objective": "Build and verify the fruit stand against the public blueprint.",}
\trajline{1}{"next\_checkpoint": "Clear the leaf directly in front of the birch trunk at (-51,96,-2). Verify the sightline and collect a log before crafting."}
\trajline{0}{\}}
\end{trajbox}
\begin{trajbox}{bobcol}{Bob, GPT-6.2 Sol (agent\_1)\hfill round 555}
\trajline{0}{"type": "place", "x": -14, "y": 103, "z": 18, "item\_name": "light\_gray\_concrete", "facing": "A",}
\trajline{0}{"plan\_fields": \{}
\trajline{1}{"objective": "Verify and repair east entrance concrete from the bottom up; remove confirmed temporary scaffold once access is secure.",}
\trajline{1}{"next\_checkpoint": "Read back (-14,103,18), absent beneath existing y104 concrete in the last local map. Then inspect the remaining y103 entrance band at z17-19."}
\trajline{0}{\}}
\end{trajbox}
\begin{trajbox}{envcol}{Environment\hfill round 555}
\trajline{0}{"agent\_0": \{"status": true, "message": " dig at (-52, 97, -1)", "observed\_position": [-52, 96, 0], "readback\_after": \{"loaded": true, "name": "air", "position": [-52, 97, -1]\}\},}
\trajline{0}{"agent\_1": \{"status": true, "message": "the block has already been placed there", "observed\_position": [-14, 103, 17], "target\_cell": \{"position": [-14, 103, 18], "name": "light\_gray\_concrete"\}, "readback\_after": \{"loaded": true, "name": "light\_gray\_concrete", "position": [-14, 103, 18]\}\}}
\end{trajbox}

\medskip
\begin{trajbox}{alicecol}{Alice, GPT-6.2 Sol (agent\_0)\hfill round 559}
\trajline{0}{"type": "move", "x": -49, "y": 95, "z": -1,}
\trajline{0}{"plan\_fields": \{}
\trajline{1}{"next\_checkpoint": "Pass under the mined birch log at (-51,96,-2) and check inventory for a drop. If none is collected, reobserve the west base and trim before further repairs."}
\trajline{0}{\}}
\end{trajbox}
\begin{trajbox}{bobcol}{Bob, GPT-6.2 Sol (agent\_1)\hfill round 559}
\trajline{0}{"type": "move", "x": -19, "y": 103, "z": 20,}
\trajline{0}{"plan\_fields": \{}
\trajline{1}{"next\_checkpoint": "From the next position, check x=-17 and -16 at y103-104,z18-19 before placing concrete. The latest map confirms x=-16 through -12 at y103-104,z19."}
\trajline{0}{\}}
\end{trajbox}
\begin{trajbox}{envcol}{Environment\hfill round 559}
\trajline{0}{"agent\_0": \{"dispatch": true\},}
\trajline{0}{"agent\_1": \{"dispatch": false\},}
\trajline{0}{"checker": \{"checker\_sample\_kind": "terminal", "end\_reason": "max time out", "block\_hit\_rate": 0.2093, "view\_hit\_rate": 0.3965\}}
\end{trajbox}

The builders keep to the split they agreed on in round~2. Alice confirms 399 target cells in the west and Bob confirms 409 in the east, with no overlap. All 13 attempts to place a block on an already confirmed cell come from the builder who first filled it. In round~555, Bob tries to repair what appears to be a gap beneath the entrance. The tool reports that the block is already there, and the read-back matches the one Bob received in round~27. Neither builder adds a new target block after round~551.

\section{Extended Discussion}\label{app:discussion}
MAS-World is intended for comparing construction policies and for studying how interaction horizon, environment feedback, and controller organization affect shared-goal execution. Observations and actions pass through game-connected tools, so the benchmark targets decision making over typed tools and not low-level control. Builders can learn from past sequences of tool calls~\citep{phgpo,agentbrew} or specialize by task phase~\citep{pamoe}. The value of a call depends in part on how it changes the options available at later steps~\citep{aawm,cita}. The recorded game mode determines how far material supply enters the task, and the traces in Appendix~\ref{app:traj-examples} show builders exchanging materials when one of them runs short. Every run binds the task version, world snapshot, budget, tool set, controller, and checker revision. Reports keep the reasons for unscored episodes, common-task comparisons, and provider identity information, so that a hosted result can be traced to the backend that produced it. Source attribution, third-party licenses, and distribution restrictions apply to the release package, and credentials, private service logs, and game binaries are not redistributed.

\end{document}

%% file: masbench_cases.tex
\section{Attribution Protocol}\label{app:attribution}
\subsection{Coding units}
The primary coding unit is an episode attempt. An event window captures the earliest supported blocking event together with preceding observations and later consequences. The register records whether the episode was scored, unassessed, or still pending when inspected. A diagnostic rerun has its own identity and never overwrites the original attempt. Sampling rules, inspected episode counts, and the number of uncoded attempts accompany the final analysis.

\subsection{Evidence levels}
An observed-pattern label describes what the trace shows, such as repeated arguments or a missing response. A component-fault label requires evidence that a specified interface or measurement contract was violated. A mechanism-level explanation requires a matched intervention that changes the suspected component and holds the declared conditions fixed. If several explanations remain plausible, the record keeps them and uses the unknown primary label until stronger evidence is available.

\subsection{Review rules}
Reviewers compare the input seen by the model with the observed world state and the terminal score. For each coded sample, report the number and roles of reviewers, their agreement before adjudication, and how disagreements were resolved. Report overlapping secondary tags separately. Coding of the full cohort is pending, so we report no reviewer agreement or category frequencies.

\section{Casebook Protocol and Templates}\label{app:cases}
The checklist in Table~\ref{tab:case-register} specifies the evidence required to apply the categories in Section~\ref{sec:trace-attribution} and Appendix~\ref{app:attr-categories}. Each case requires a task identifier, a trace, world-state evidence, and a terminal status. A scored episode can still have an unresolved cause. An episode without a valid terminal measurement remains unassessed.

\subsection{Case register}
\begin{table}[htbp]
\centering
\setlength{\tabcolsep}{4pt}
\caption{Evidence required for each proposed case code. The checklist defines how to classify a trace. It contains no counts or model scores.}
\label{tab:case-register}
{\small\begin{tabularx}{\linewidth}{@{}ll>{\raggedright\arraybackslash}X@{}}
\toprule
Code & Case type & Evidence required for classification \\
\midrule
C01 & Sustained construction & World states at successive construction stages and the actions linking them. \\
C02 & Delayed recovery & An error, the feedback available before repair, and evidence that the repair persisted. \\
C03 & Repeated actions & Repeated arguments, preconditions, and successive state checks. \\
C04 & False success & A success response with valid preconditions and an unchanged world state. \\
C05 & Coordinate drift & The coordinate transform, requested position, and observed position. \\
C06 & Inventory mismatch & Game mode, item identity, and inventory before and after the action. \\
C07 & Role conflicts & Both assignments and the ordered actions of the builders involved. \\
C08 & Feedback loss & The returned observation, the next model input, and the truncation rule. \\
C09 & Checker delay & Action and measurement times relative to the checker schedule. \\
C10 & Service timeout & The request timeline, retry count, deadline, and terminal status. \\
C11 & Metric disagreement & Target cells, viewing rays, and visible surfaces in the same state. \\
C12 & Target incompatibility & The versioned target, conflicting records, and supported game properties. \\
\bottomrule
\end{tabularx}}
\end{table}

Each completed entry identifies the model and controller, task and target version, attempt, harness release, initial-world source, and effective budget. The evidence panel contains the target and pre-action state, the actual model input and action, tool feedback, post-action world state, and timestamped checker observations. Terminal values are included only when native terminal evidence is valid. Source artifact locations and redactions accompany the panel so that the interpretation can be checked.

\subsection{Progress and recovery}

\noindent\textbf{C01 Sustained construction.} A trajectory with progress across more than one construction stage. Show the target, initial state, stage transitions, and terminal world. Identify actions that enabled later work instead of interpreting a long trace alone as planning.

\noindent\textbf{C02 Delayed recovery.} An episode in which an error is followed by inspection or repair and later progress. Include the feedback available before the changed decision and evidence that the repaired state persisted. If a matched comparison is absent, describe recovery without assigning a causal effect to the feedback.

\noindent\textbf{C03 Repeated actions.} A sequence of repeated action arguments with little or no confirmed progress. Check reachability, material state, feedback freshness, and tool behavior before assigning a policy-side label. Missing observations remain unknown and support no label on their own.

\subsection{Execution faults}

\noindent\textbf{C04 False success.} A normal or successful tool response without the expected world change. Show the request, verified preconditions, response, and direct state evidence. A failure caused by an invalid requested action must not be labeled a harness defect solely because the desired construction did not appear.

\noindent\textbf{C05 Coordinate drift.} A mismatch between the intended world coordinate and the observed builder or block position. Record the source-to-world transformation, spawn or movement events, and the actual arguments passed to the tool. Distinguish a wrong policy argument from a wrong transformation or post-action movement.

\noindent\textbf{C06 Inventory mismatch.} An apparent material or inventory anomaly. Retain game mode, item identity, inventory observations, and tool results. Evaluate the expectation under the recorded mode, since item consumption and health differ between game modes.

\subsection{Coordination and feedback}

\noindent\textbf{C07 Role conflicts.} Overlapping work, incompatible assignments, or one builder undoing the construction of another. Retain the instructions of both roles and their ordered actions. Compare with resource accounting before interpreting a team score difference as a coordination effect.

\noindent\textbf{C08 Feedback loss.} A discrepancy between a recorded tool or observation result and the next actual model input. Compare the exact serialized messages, timestamps, and context-processing rules. Separate deliberate truncation under the protocol from an unintended omission.

\noindent\textbf{C09 Checker delay.} Delayed, stale, or missing measurement despite ongoing world execution. Align action, observation, periodic-measurement, and terminal timestamps. Normal asynchronous latency is distinguished from a violated timing or measurement contract. A checker sample is not assigned to one action when several transitions occurred between measurements.

\subsection{Services and measurement}

\noindent\textbf{C10 Service timeout.} An external request interruption before a valid terminal outcome. Preserve phase timings, attempt count, configured deadline, and redacted request identifiers. Report unavailable BHR and VHR as unassessed, and keep intermediate checker values as diagnostics.

\noindent\textbf{C11 Metric disagreement.} A world state with different block-level and view-level completion. Show the target cells, relevant viewing rays, and the resulting surfaces. Explain occlusion or orientation effects using the original checker definitions without changing either metric.

\noindent\textbf{C12 Target incompatibility.} An unsupported target property or conflicting target records. Bind the case to the original and any revised data version, including the affected records. Keep original outcomes and revision outcomes separate, and do not attribute an impossible target to policy weakness.

\subsection{Case comparisons}
Where possible, compare attempts on the same task version and initial world with the model and budget held fixed. Label manual or scripted runs as diagnostic controls. Retain failed attempts alongside successful retries and record counterexamples to the proposed explanation. The selected traces in the main text illustrate individual episodes. Estimating prevalence requires a coded sample, and estimating the effect of a repair requires a matched intervention.